\documentclass[pdflatex,sn-nature]{sn-jnl}%

\usepackage{graphicx}%
\usepackage{multirow}%
\usepackage{amsmath,amssymb,amsfonts}%
\usepackage{amsthm}%
\usepackage{mathrsfs}%
\usepackage[title]{appendix}%
\usepackage[table]{xcolor}
\usepackage{textcomp}%
\usepackage{manyfoot}%
\usepackage{booktabs}%
\usepackage{algorithm}%
\usepackage{algorithmicx}%
\usepackage{algpseudocode}%
\usepackage{listings}%

\usepackage{makecell}
\usepackage[T1]{fontenc}
\usepackage[outline]{contour}%
\usepackage{changepage}

\theoremstyle{thmstyleone}%
\theoremstyle{thmstyletwo}%
\theoremstyle{thmstylethree}%
\usepackage{amsthm,amsmath, amsfonts}
\usepackage[english]{babel}
\usepackage[parfill]{parskip}
\usepackage{afterpage}
\usepackage{framed}
\usepackage{graphicx}
\usepackage[labelfont=bf]{caption}
\usepackage{changepage}
\usepackage{listings}
\usepackage{fancyvrb}
\fvset{fontsize=\normalsize}
\usepackage{color,soul} 
\usepackage[nameinlink]{cleveref}
\usepackage[acronym,nowarn,nohypertypes={acronym,notation}]{glossaries}
\setacronymstyle{long-sc-short}
\usepackage{wrapfig}
\usepackage{mathtools}

\usepackage{mfirstuc}
\usepackage{xspace}
\usepackage{enumitem}
\usepackage{lineno}
\usepackage{caption}
\usepackage{subcaption}
\usepackage{bbm}

\definecolor{mygray}{gray}{0.6}

\newacronym{ehr}{ehr}{electronic health record}

\usepackage{minitoc}

\usepackage{tokcycle}[2021-03-10]

\usepackage{float} 

\definecolor{dgreen}{rgb}{0.0, 0.52, 0.34}

\definecolor{magenta}{rgb}{255.0, 0.0, 255.0}
\definecolor{dmag}{rgb}{0.5, 0.1, 0.4}

\newcommand{\dmag}[1]{#1}
\newcommand{\diff}[1]{{\dmag{#1}}}

\definecolor{todayrevision}{HTML}{1565C0}
\newcommand{\todaychange}[1]{#1}
\newcommand{\revfix}[1]{#1}

\definecolor{markgreen}{rgb}{0.0, 0.5, 0.4}

\newcommand{\codet}{\textsc{CODET}}
\newcommand{\Codet}{\textsc{CODET}}
\newcommand{\cadet}{\textsc{CODET}}
\newcommand{\Cadet}{\textsc{CODET}}

\newcounter{wordcount}
\newcounter{lettercount}
\newcounter{wordlimit}

\newif\ifinword
\newif\ifrunningcount
\newif\ifsummarycount
\def\limitcolor{red}
\makeatletter
\newcommand\addtomacro[2]{\tc@defx#1{#1#2}}
\newcommand\changecolor[1]{\tctestifx{.#1}{}{\addcytoks{\color{#1}{}}%
  \tc@defx\currentcolor{#1}}}
\makeatother
\newcommand\dumpword{%
  \addcytoks[1]{\accumword}%
  \ifinword\stepcounter{wordcount}
    \ifrunningcount\addcytoks[x]{$^{\thewordcount,\thelettercount}$}\fi
    \ifnum\thewordcount=\value{wordlimit}\relax\changecolor{\limitcolor}\fi
  \fi%
  \inwordfalse
  \def\accumword{}}
\newcommand\addletter[1]{%
  \tctestifcatnx A#1{\stepcounter{lettercount}\inwordtrue}{\dumpword}%
  \addtomacro\accumword{#1}}
\xtokcycleenvironment\countem
  {\addletter{##1}}
  {\dumpword\groupedcytoks{\processtoks{##1}\dumpword\expandafter}\expandafter
    \changecolor\expandafter{\currentcolor}}
  {\dumpword\addcytoks{##1}}
  {\dumpword\addcytoks{##1}}
  {\stripgroupingtrue\def\accumword{}\def\currentcolor{.}
    \setcounter{wordcount}{0}\setcounter{lettercount}{0}}
  {\dumpword\ifsummarycount\tcafterenv{%
    \par(Wordcount=\thewordcount, Lettercount=\thelettercount)}\fi}

\newgeometry{margin=1.25in}
\usepackage{capt-of}

\begin{document}

\title[Performant and transportable risk models for CHD]{Performant and transportable risk models for coronary heart disease from EHR data}

\author*[8]{\fnm{Aahlad} \sur{Puli}}\email{aahlad@nyu.edu}
\equalcont{These authors contributed equally to this work.}

\author[1]{\fnm{Shreyas} \sur{Bhave}}
\equalcont{These authors contributed equally to this work.}

\author[6]{\fnm{Mark} \sur{Goldstein}}
\equalcont{These authors contributed equally to this work.}

\author[5]{\fnm{Mert} \sur{Ketenci}}

\author[1,2]{\fnm{Pierre} \sur{Elias}}
\author[3,7]{\fnm{Sumit} \sur{Chopra}}
\author[4]{\fnm{Glenn} \sur{Fishman}}
\author[4]{\fnm{Stuart} \sur{Katz}}
\author[4,9]{\fnm{John} \sur{Dodson}}
\author[9]{\fnm{Yindalon} \sur{Aphinyanaphongs}}
\author[7,9]{\fnm{Hao} \sur{Zhang}}
\author[8]{\fnm{Carmel} \sur{Pe'er}}

\author[1]{\fnm{Shalmali} \sur{Joshi}}
\author[1]{\fnm{Noémie} \sur{Elhadad}}
\author[1]{\fnm{Adler} \sur{Perotte}}
\author*[4,8,9]{\fnm{Rajesh} \sur{Ranganath}}\email{rajeshr@cims.nyu.edu}

\affil[1]{\orgdiv{Department of Biomedical Informatics}, \orgname{Columbia University Irving Medical Center},
\orgaddress{\street{622 W 168th St, PH20}, \city{New York}, \postcode{10032}, \state{New York}, \country{United States}}}

\affil[2]{\orgdiv{Division of Cardiology, Department of Medicine}, \orgname{Columbia University Irving Medical Center},
\orgaddress{\street{630 W 168th St}, \city{New York}, \postcode{10032}, \state{New York}, \country{United States}}}

\affil[3]{\orgdiv{Department of Radiology}, \orgname{NYU Grossman School of Medicine, NYU Langone Health},
\orgaddress{\street{550 First Avenue}, \city{New York}, \postcode{10016}, \state{New York}, \country{United States}}}

\affil[4]{\orgdiv{Leon H. Charney Division of Cardiology, Department of Medicine}, \orgname{NYU Grossman School of Medicine, NYU Langone Health},
\orgaddress{\street{550 First Avenue}, \city{New York}, \postcode{10016}, \state{New York}, \country{United States}}}

\affil[5]{\orgdiv{Department of Computer Science}, \orgname{Columbia University},
\orgaddress{\street{500 W 120th St}, \city{New York}, \postcode{10027}, \state{New York}, \country{United States}}}

\affil[6]{\orgdiv{Center for Computational Mathematics}, \orgname{Flatiron Institute, Simons Foundation},
\orgaddress{\street{162 Fifth Avenue}, \city{New York}, \postcode{10010}, \state{New York}, \country{United States}}}

\affil[7]{\orgdiv{Courant Institute of Mathematical Sciences}, \orgname{New York University},
\orgaddress{\street{251 Mercer St}, \city{New York}, \postcode{10012}, \state{New York}, \country{United States}}}

\affil[8]{\orgdiv{Center for Data Science}, \orgname{New York University},
\orgaddress{\street{60 Fifth Ave}, \city{New York}, \postcode{10011}, \state{New York}, \country{United States}}}

\affil[9]{\orgdiv{Department of Population Health}, \orgname{NYU Grossman School of Medicine, NYU Langone Health},
\orgaddress{\street{180 Madison Ave}, \city{New York}, \postcode{10016}, \state{New York}, \country{United States}}}

\abstract{
Clinical guidelines recommend risk scores to guide preventive care for coronary heart disease (CHD).
The current approach for building risk scores --- which produced widely used ones such as Framingham, PCE, and the recent PREVENT --- relies on experts to impose constraints on the set of inputs to the score and the survival curve that is estimated.
These constraints exclude informative features and may limit performance when the underlying assumptions do not hold.
We introduce \revfix{COronary heart Disease} risk Evaluation with Transformers (\codet{}), a score built by relaxing the expert-imposed constraints.
\codet{} uses an expanded input space with features that are available in the electronic health record (EHR) from typical patient–provider interactions, which avoids additional screening burden.
\codet{} uses deep survival analysis powered by the SetTransformer++ architecture, which relaxes the distributional assumptions made by previous CHD risk scores.
At both a large metropolitan hospital system where \codet{} is trained and a similarly large external system, \codet{} is well-calibrated and consistently outperforms expert-recommended scores at discriminating risk levels, with gains that persist across race, sex, and ethnicity strata.
These results position \codet{} as a viable alternative to existing CHD risk scores, operating without changing clinical workflows.

}


\maketitle

\section{Introduction}\label{sec:intro}
{Coronary heart disease (CHD) is the leading cause of cardiovascular death in the United States, responsible for nearly 350,000 deaths in 2023~\citep{palaniappan20262026}.} 
Guidelines from the American Heart Association (AHA) and the World Health Organization prescribe the use of CHD risk scores to plan preventive treatment~\citep{organization_guidelines_2007,arnett20192019}. 
The current approach to build a CHD risk score involves expert consensus on which inputs to include and expert consensus on how to build models from those inputs (e.g., using the proportional hazards assumption in a survival model~\citep{cox1972regression}).
This widely adopted approach has produced several CHD risk scores, including the Framingham score~\citep{d2001validation,d2008general}, the Pooled Cohort Equations (PCE)~\citep{goff20142013}, and most recently the PREVENT score~\citep{khan2023novel,khan2024development}, which the AHA currently recommends.

Building better risk scores with the current approach hinges on experts agreeing on new choices of inputs or distributional assumptions, which can take decades.
For example, outside the US, the QRISK family of scores
\citep{hippisley-cox_derivation_2007, hippisley-cox_predicting_2008, hippisley2017development, hippisley2024development} have, over the course of 15+ years, broadened the feature space to include comorbidities (e.g. QR3 and QR4 include mental illness), and socioeconomic variables, showing improved prediction.
Experts typically limit the number of features to avoid over-testing and allow for manual input by a care provider, and prefer inputs that associate with CHD regardless of institution.
However, many features that are collected under current practice patterns, such as diagnostic history and prescriptions, associate with CHD~\citep{siscovick1994diuretic,vandvik2012primary,de2018intriguing}.
Using such additional information can produce more accurate risk estimates.
Relying on such information when it is available as a consequence of current practice does not cause over-testing.
Further, modern EHR software enables the computation of a risk score on patient information, obviating the need for manual input.
Finally, models that make strong a priori assumptions like proportional-hazards limit the performance of a risk score.
In this paper, we build an accurate CHD risk score by relaxing expert-driven constraints while avoiding over-testing. 

\textbf{We take a new approach to build the COronary heart Disease risk Evaluation with Transformers (\codet{}) score.}
The approach relaxes the constraints on distributional assumptions and  feature inputs.
While any flexible class of models can power the relaxation of distributional assumptions, \codet{} uses deep survival analysis~\citep{ranganath2016deep, miscouridou2018deep} powered by the SetTransformer++ architecture~\citep{zhang2022set}.
To expand the set of informative features without extra screening, \codet{} ingests thousands of features that are already available in the EHR from typical patient-provider interactions.
Finally, to verify that institution-specific characteristics do not drive performance, we evaluate how well \Cadet{} does when transported to an external institution.
While this approach to building \codet{} is applicable to any health system, the disparities between health systems typically require, and lead to, different scores for different regions (PREVENT for the US, QRISK for the UK etc.).
Accordingly, this paper focuses on the US and scores recommended by the AHA, and shows that \codet{} is performant across two US hospital systems and subpopulations using only the tabular features collected during typical interactions between the patient and the provider.
In more detail:
\begin{itemize}
\item  \codet{} is calibrated and achieves excellent concordance and Brier score, outperforming even the recently established AHA-endorsed PREVENT score~\citep{khan2024development} both at the training site and when transported to an external hospital system.
\item 
\codet{'s} improvements
extend to subpopulations defined by sex and race or ethnicity while also being more equitably distributed than PREVENT, at both hospital systems.
\item The approach to building \codet{} also yields a calibrated and performant risk score when run on data from a second large hospital system, suggesting that the approach drives improvements in risk prediction more than artifacts unique to a particular dataset.
\end{itemize}

\begin{figure}[t]
    \centering
    \includegraphics[width=0.9\linewidth,clip,trim={50 450 60 0}]{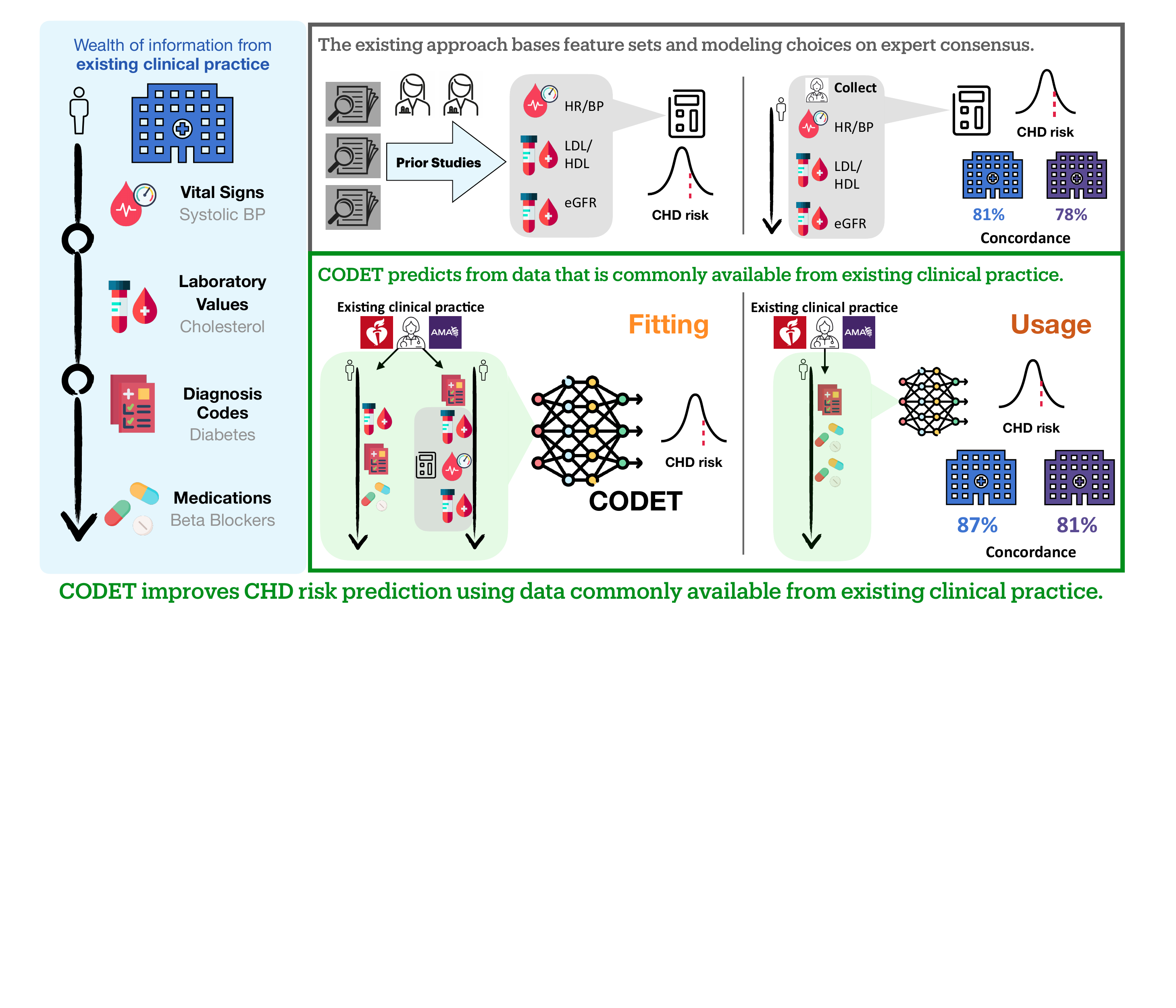}
    \caption{A schematic of the current approach and the approach to building \codet{}. 
}
    \label{fig:main-fig}
\end{figure}

In summary, \textbf{\codet{} relaxes modeling assumptions and removes feature constraints imposed by expert consensus to predict CHD risk well.}
By using flexible deep survival modeling~\citep{ranganath2016deep, lee2018deephit, kvamme2021continuous} and predicting from features that are commonly available from existing clinical practice, \codet{} outperforms the recent AHA-promoted CHD risk score, PREVENT~\cite{khan2024development}.
\Cref{fig:main-fig} illustrates the approach to building \codet{}.

\section{Results}\label{sec:results}

\paragraph{Cohort specification, model training, and evaluation}

Following existing practice, we define the CHD outcome similar to how PREVENT~\citep{khan2023novel,khan2024development} defines coronary heart disease, focusing on ``hard CHD'' events such as myocardial infarction and excluding softer endpoints like angina.
The training cohort comes from EHRs in use at a large academic institution, Columbia University Irving Medical Center (CUIMC), and consists of over 1 million patients and 20 million encounters.
The resulting cohort has an observed prevalence of CHD of approximately $ 2\%$.
\Cref{tab:hardchd_patient} lists the demographic characteristics.

We build the \codet{} risk score for CHD, treating death as a competing event.
While any flexible model could be used for CHD risk prediction, we instantiate \codet{} with a SetTransformer++ model \cite{zhang2022set} that ingests features such as conditions and drugs, and transforms them to parameterize a distribution over times-to-CHD
(details in \cref{sec:methods_models} and \cref{sec:methods_training}).
Conditions, measurements (labs and vitals), and drugs each include hundreds of possible features; as an example, \textit{conditions} include hypertension, hyperlipidemia, and obesity, \textit{labs} include LDL/HDL cholesterol and Bicarbonate, \textit{vitals} include Blood pressure and Heart rate, and \textit{drugs} include Tylenol (acetaminophen) and Lipitor (atorvastatin). 
There are 2507 drug brands, 452 drug ingredients, 669 diagnosis codes, and 54 measurements;~\Cref{appsec:inputs} provides further details.
We consider $8$ combinations of feature categories as inputs to \codet{}: smoking status and demographics (age, ethnicity, race, sex) are always included and we include or exclude the entire category of conditions, measurements (labs and vitals), and drugs.
\Cref{sec:methods_training,sec:methods_evaluation} detail training and model selection.
Rather than the survival likelihood alone, we fit \codet{} with an adaptation of equal learning losses~\citep{yang2025learning,puli2023blame}, which keep the model from fitting some patients early in training and leaving the rest to be fit late (\Cref{appsec:equal_learning}).

We evaluate \codet{} on a heldout test set from CUIMC, and, to ensure it generalizes outside a single hospital's population, also on an external cohort from another large institution, New York University Langone Health (NYULH).
\Cref{tab:hardchd_patient} provides the demographic characteristics at NYULH.
To evaluate how well \codet{} stratifies patient risk, we compute concordance on the entire evaluation cohort and compare it against the recent PREVENT score, which is known to outperform the earlier scores like PCE and Framingham.
As the primary outcome of interest is CHD, we use the PREVENT equations developed for CHD.

For calibration, we compute the calibration slope and, as a metric that incorporates both discrimination and calibration, we evaluate the censoring-adjusted Brier score.
Both calibration slope and Brier score are defined for risk at a particular time horizon.
Most follow-up times at NYULH lie under 10 years ($>99.9\%$) because the HITECH Act~\citep{HITECH2010}, which encouraged EHR adoption, was enacted in 2009.
Therefore, to standardize across institutions, we evaluate \codet{-}predicted risk at 5 years, a time horizon that has been studied in other work on cardiovascular risk~\citep{shaw1998use, pylypchuk2018cardiovascular}.

Following standard practice for risk scores~\citep{d2001validation, wallisch2019external,hua2017validation,khan2023novel,khan2024development}, we recalibrate models internally and externally on heldout validation sets of patients not used in training or evaluation. 
Methods (\cref{sec:methods_data_dataset}) provides more detail about data splitting and the simple recalibration and model selection procedures.

\paragraph{\codet{} discriminates CHD risk better than existing scores.}

\Cref{tab:main_concordance_results_hardchd} reports \codet{'s} and PREVENT's concordance at CUIMC and NYULH.
On the full population, \codet{} attains \todaychange{$87\%$} internally and \todaychange{$81\%$} externally; both are considered excellent (\todaychange{$\geq 80\%$})~\citep{khan2024development}.
On the same patients, the recently established PREVENT score \cite{khan2023novel, khan2024development} achieves \todaychange{$81\%$} (\todaychange{$79.6\%$}, \todaychange{$81.8\%$}) at CUIMC and \todaychange{$78\%$} (\todaychange{$76.5\%$}, \todaychange{$78.1\%$}) at NYULH; at both sites \codet{'s} concordance lies completely outside PREVENT's confidence interval, a statistically significant improvement and, measured as a fraction of the discrimination error PREVENT leaves, \codet{} removes $32\%$ of that error at CUIMC and $14\%$ at NYULH.
Thus, \codet{} outperforms PREVENT at both institutions.

As the cohorts come from real \glspl{ehr}, they include patients close to an MI for whom risk is known to be high.
To focus on patients for whom risk assessment can alter the treatment strategy, we consider the population where time-to-CHD is a year or more away from the point of prediction.
\Cref{tab:main_concordance_results_hardchd}'s lower half reports the resulting censoring-adjusted concordance.
\codet{} attains \todaychange{$85\%$} (\todaychange{$83.7\%$}, \todaychange{$86.3\%$}) internally and \todaychange{$80\%$} (\todaychange{$78.4\%$}, \todaychange{$80.6\%$}) externally, against PREVENT's \todaychange{$79\%$} (\todaychange{$77.5\%$}, \todaychange{$80.2\%$}) at CUIMC and \todaychange{$77\%$} (\todaychange{$76.0\%$}, \todaychange{$78.5\%$}) at NYULH.
\codet{} therefore retains its advantage one year out, removing $13-29\%$ of PREVENT's error.
\begin{table}[ht]
\centering
\footnotesize
\setlength{\tabcolsep}{5pt}
\begin{tabular}{llccc}
\toprule
Population & Site & \Cadet{} & PREVENT & \makecell{Error\\ reduction} \\
\midrule
\multirow{2}{*}{Full population}
  & CUIMC & \textbf{\todaychange{87}} (\todaychange{86.6}, \todaychange{88.1}) & \todaychange{81} (\todaychange{79.6}, \todaychange{81.8}) & $32\%$ \\
  & NYULH & \textbf{\todaychange{81}} (\todaychange{80.1}, \todaychange{81.4}) & \todaychange{78} (\todaychange{76.5}, \todaychange{78.1}) & $14\%$ \\
\cmidrule(lr){1-5}
\multirow{2}{*}{\makecell[l]{Time-to-CHD\\ $>1$ year}}
  & CUIMC & \textbf{\todaychange{85}} (\todaychange{83.7}, \todaychange{86.3}) & \todaychange{79} (\todaychange{77.5}, \todaychange{80.2}) & $29\%$ \\
  & NYULH & \textbf{\todaychange{80}} (\todaychange{78.4}, \todaychange{80.6}) & \todaychange{77} (\todaychange{76.0}, \todaychange{78.5}) & $13\%$ \\
\bottomrule
\end{tabular}
 \caption{\small
    {
\textbf{\Cadet{} discriminates CHD risk better than PREVENT at both institutions, in the full population and one year out}.
Concordance with $95\%$ confidence intervals at $60$ months, at CUIMC and NYULH.
For the full population, concordance is Harrell's; for the population whose time-to-CHD is more than a year away, it is censoring-adjusted (IPCW).
\Cadet{} attains excellent concordance (\todaychange{$\geq 80\%$})~\citep{khan2024development} in every setting and exceeds PREVENT in all four.
The last column reports the reduction in discrimination error relative to PREVENT, computed from the reported percentages: \Cadet{} removes $13$ to $32\%$ of the error PREVENT leaves.
}
\vspace{-10pt}
}
\label{tab:main_concordance_results_hardchd}
\end{table}

\todaychange{\Codet{'s} gains over PREVENT are larger at both institutions and both populations than the gains that PREVENT achieves over PCE: across outcomes and institutions, PREVENT gains $\leq 2\% $ over PCE~\citep{khan2024development,zhou2025prevent,cho2025prevent}, yielding at most a $10\%$ reduction in discrimination error relative to PCE.
}

\paragraph{\codet{} is well-calibrated.}
\begin{wraptable}[13]{r}{0.5\textwidth}
\vspace{-12pt}
\centering
\footnotesize
\setlength{\tabcolsep}{3pt}
\begin{tabular}{llcc}
\toprule
Population & Site & \makecell{Calibration\\ slope} & \makecell{Brier\\ score} \\
\midrule
\multirow{2}{*}{\makecell[l]{Full\\ population}}
  & CUIMC & 1.04 (0.91, 1.16) & .026 (.023, .029) \\
  & NYULH & 1.05 (0.97, 1.14) & .045 (.041, .047) \\
\cmidrule(lr){1-4}
\multirow{2}{*}{\makecell[l]{Time-to-CHD\\ $>1$ year}}
  & CUIMC & 1.05 (0.90, 1.24) & .020 (.017, .022) \\
  & NYULH & 1.10 (0.99, 1.22) & .035 (.032, .037) \\
\bottomrule
\end{tabular}
 \caption{\small
    {
\textbf{\Cadet{} is well-calibrated at both institutions, in the full population and one year out}.
IPCW-adjusted Calibration slope and Brier score with $95\%$ confidence intervals at $60$ months, at CUIMC and NYULH.
A slope of $1$ lies in every confidence interval, and all Brier scores are excellent ($\leq 0.05$)~\citep{nakanishi2021machine}.
}
\vspace{-10pt}
}
\label{tab:main_calibration_results_hardchd}
\end{wraptable}

Concordance measures only how well a score ranks patients; a score that ranks well can still report risks that are systematically too high or too low.
We therefore evaluate calibration in the same two populations with the calibration slope and Brier score defined above.
A risk score is well-calibrated if a slope of 1.0 lies in the confidence interval of the calibration slope.
\Cref{tab:main_calibration_results_hardchd} shows that \codet{} meets this criterion at both institutions and in both populations.
The last column shows that \codet{} achieves excellent Brier scores ($\leq 0.05$ is considered excellent~\citep{nakanishi2021machine}) throughout.

\paragraph{\codet{'s} improvements hold across subpopulations.}
A score can perform well on the entire population while performing poorly on some subpopulations.
To check for such disparities, we compute \codet{'s} concordance on subpopulations defined by sex and race or ethnicity.
\Cref{tab:subpop_cadet} shows the results; we exclude Asian subpopulations in this table due to their small size at CUIMC.
\codet{}'s excellent concordance extends to all subpopulations at CUIMC and some at NYULH; \codet{'s} concordance on the rest  is \todaychange{$>75\%$}, which is considered good~\citep{rodriguez2023external}.
\Cref{tab:subpop_codet_prevent} compares \codet{} and PREVENT on all subpopulations.
Out of the twenty subpopulations that we study internally at CUIMC and externally at NYULH, \codet{} outperforms PREVENT (lies above PREVENT's confidence interval) on 13 and matches it (lies within the interval) on the other 7.
\Cref{tab:subpop_codet_above1year} shows the same when time-to-event is above 1 year.

\begingroup\setlength{\parfillskip}{0pt}\noindent
\begin{minipage}[b]{0.48\textwidth}
\centering
{\small \setlength{\tabcolsep}{5pt}\begin{tabular}{lcc}
\toprule
Subpopulation & CUIMC & NYULH \\
\midrule
    Black (F) & \todaychange{87} (\todaychange{84.7}, \todaychange{90.5}) & \todaychange{77} (\todaychange{74.2}, \todaychange{80.4}) \\
    Black (M) & \todaychange{83} (\todaychange{78.4}, \todaychange{88.4}) & \todaychange{79} (\todaychange{75.4}, \todaychange{81.6}) \\
    White (F) & \todaychange{85} (\todaychange{82.2}, \todaychange{88.0}) & \todaychange{81} (\todaychange{79.9}, \todaychange{82.5}) \\
    White (M) & \todaychange{81} (\todaychange{78.7}, \todaychange{83.9}) & \todaychange{78} (\todaychange{76.5}, \todaychange{79.0}) \\
    Hispanic (F) & \todaychange{88} (\todaychange{85.2}, \todaychange{91.3}) & \todaychange{76} (\todaychange{69.5}, \todaychange{82.4}) \\
    Hispanic (M) & \todaychange{85} (\todaychange{82.5}, \todaychange{87.2}) & \todaychange{81} (\todaychange{70.3}, \todaychange{90.7}) \\
    Non-hisp. (F) & \todaychange{87} (\todaychange{84.3}, \todaychange{90.4}) & \todaychange{79} (\todaychange{76.8}, \todaychange{82.0}) \\
    Non-hisp. (M) & \todaychange{81} (\todaychange{79.1}, \todaychange{83.6}) & \todaychange{79} (\todaychange{76.9}, \todaychange{80.8}) \\
    \bottomrule
\end{tabular}
}
    \captionof{table}{\small \codet{} achieves good concordance (\todaychange{$>75\%$}) in every subpopulation and excellent concordance (\todaychange{$\geq 80\%$}) in 10 of the 16 subgroups: all eight at CUIMC, and White women and Hispanic men at NYULH. Asian subpopulations in the test data are excluded: at CUIMC they carry 7 CHD events.}
\label{tab:subpop_cadet}
\end{minipage}\hfill
\begin{minipage}[b]{0.49\textwidth}
\centering
\includegraphics[width=\textwidth,trim={0 0 0 0},clip]{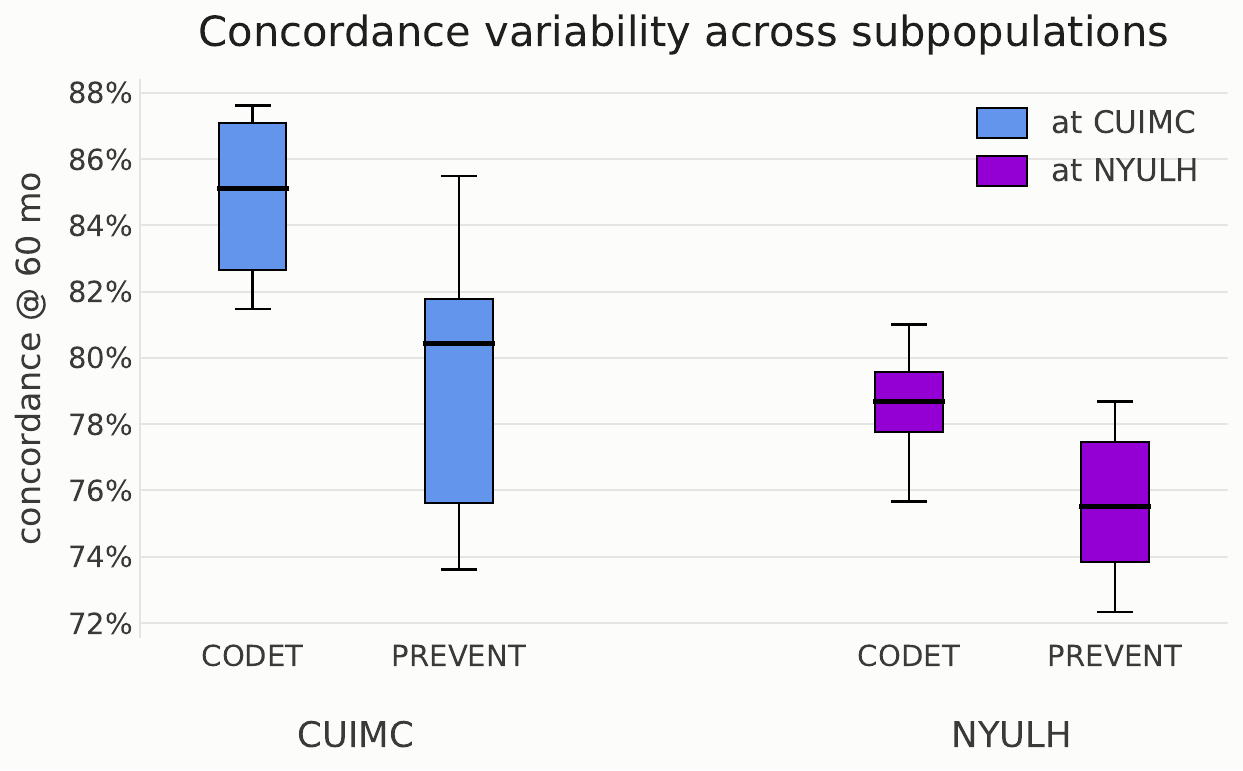}
\captionof{figure}{\small
\Cadet{} is better than PREVENT in aggregate, and \Cadet{} also achieves smaller variation across subpopulations defined by ethnicity, race, and sex.
}    \label{fig:fig_subpop}
\end{minipage}\par\endgroup

To summarize the variation in concordance across subpopulations for \codet{} and PREVENT, we show box and whiskers plots of the concordance over the eight subpopulations each at both CUIMC and NYULH in \cref{fig:fig_subpop}.
We exclude Asian subpopulations due to their size at CUIMC; only 7 events for each sex; we exclude them at NYULH to ensure uniformity.
The inter-quartile range (IQR) is shown by the height of the box.
\Cadet{} is more equitable across subpopulations defined by sex and ethnicity or race. The interquartile range of subpopulation concordance for \Cadet{} is at least $25\%$ smaller than the range for PREVENT: the ranges for \Cadet{} and PREVENT are 4.5 and 6.2 points respectively at CUIMC, and 1.8 and 3.6 points respectively at NYULH.

Thus, not only does \codet{} perform better than PREVENT at both locations, it performs more equitably than PREVENT across subpopulations.

\paragraph{Which feature categories are important for performance?}
\begin{wrapfigure}[14]{r}{0.4\textwidth}
    \centering
\vspace{-23pt}
    \includegraphics[width=0.35\textwidth]{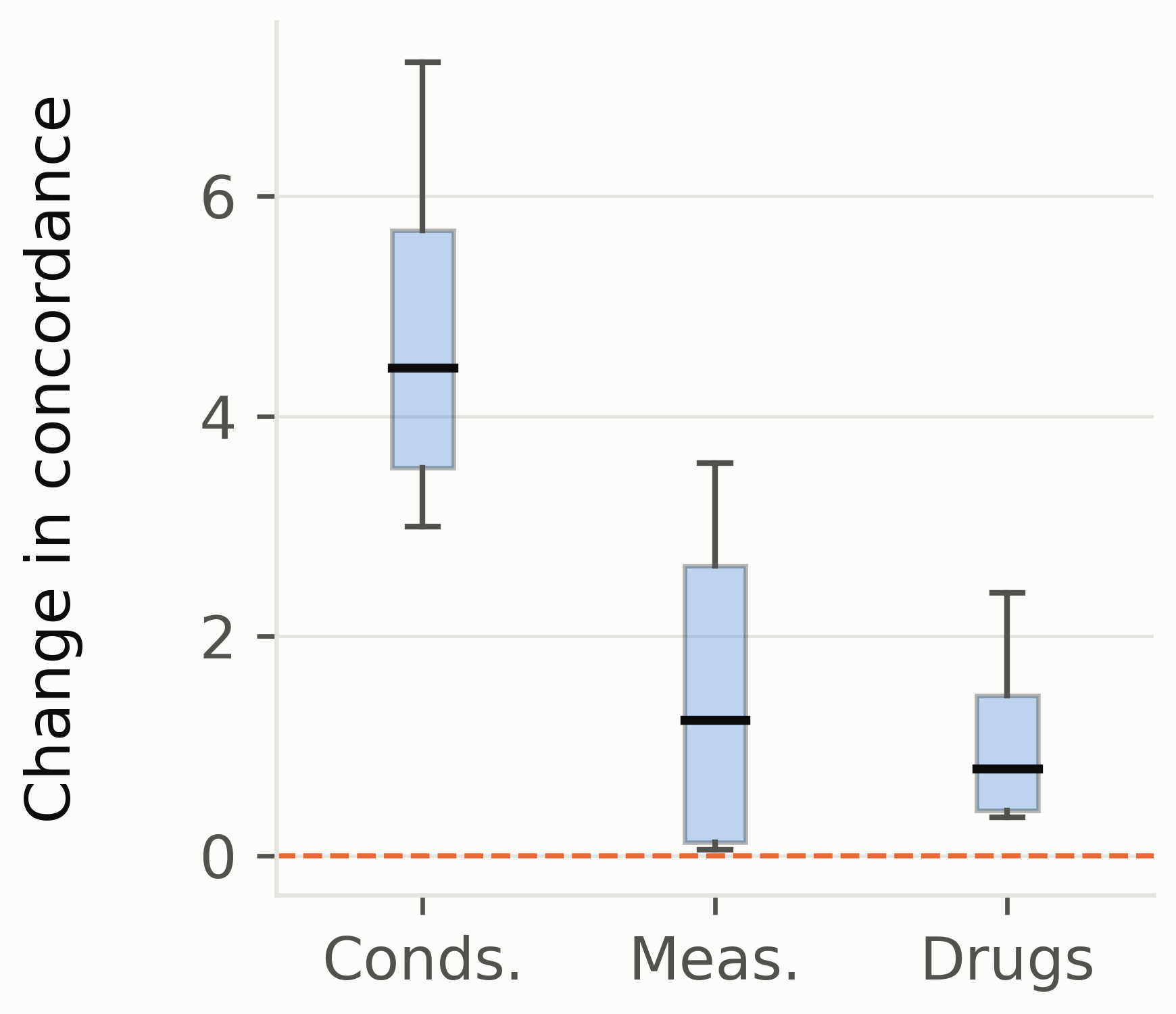}
\caption{
\small
Condition features contribute most to improvements at both institutions, with a median of more than 4 points.
   }
  \label{fig:fig_features}
\end{wrapfigure}
We look at concordance to highlight which feature categories, when included, gave the largest improvement.
For each category, internally and externally, we compare the concordances achieved by the models built with and without the feature category, for each combination of the remaining categories; this provides 4 differences per category per institution.
\Cref{fig:fig_features} provides the box-and-whisker plots of these differences in concordance averaged over the two institutions.
Including diagnostic history (conditions) most improves the concordance averaged over the internal and external institutions: the median improvement (across feature combinations) in concordance when including conditions is more than 4 points.

\paragraph{Which conditions inform CHD risk?}

Seeing that conditions constitute features important for internal and external performance, we find the individual condition codes that predict CHD risk in patients whose risk is a priori highly uncertain.
To focus on such patients, we restrict to ages with the most uncertain risk ($30-65$) and those without a poor cardiovascular history (e.g. atherosclerosis).
We aim to identify a small set of individual conditions that can retain the predictive performance of the full diagnostic history without exhaustive subset search.
{To evaluate condition subsets, we train a surrogate \codet{} model on random subsets of conditions.
We greedily select $20$ candidate conditions on the training data and re-rank these candidates on the test data to mitigate bias from training and selection on the same data.
From these, we report the top conditions whose concordance matches the surrogate's all-condition concordance to the nearest percentage point.}
\Cref{sec:impfeats} details the full procedure. 

\Cref{tab:interp_top10} reports the resulting eleven conditions and the risk scores, if any, that rely on each, citing published evidence associating each condition that no risk score uses with CHD.
Six are inputs included in existing scores.
The remaining five are nonetheless associated with CHD.
In some cases, prevention guidelines already carry them as risk enhancers (e.g. chronic inflammation from Asthma) applied \emph{after} the score is obtained.
The broader literature reports coronary or cardiovascular associations for these five conditions and discusses potential underlying mechanisms. Evidence relevant to cardiomegaly comes from studies of \revfix{left ventricular hypertrophy and hypertension-mediated cardiac remodeling}, and chronic hypertension predicts future CHD~\revfix{\citep{levy1990lvmass,mancia2023esh,mcevoy2024esc,monticone2018aldo}}. 
Asthma is associated with higher CHD risk, with systemic inflammation and medication-related effects proposed as mechanisms~\citep{tattersall2015asthma,iribarren2012asthma,jiang2025asthma}. Hospitalization for pneumonia is associated with higher subsequent cardiovascular risk, including coronary events, with inflammatory and procoagulant responses proposed as contributing mechanisms~\citep{corrales2015pneumonia,corrales2013lancet}. 
Acute kidney injury is associated with elevated long-term MI and coronary-event risk~\citep{odutayo2017aki,veltkamp2026aki}, with severe episodes associated with elevated MI risk for years after kidney function recovers~\citep{wu2014aki}; cardiorenal interactions suggest biological explanations for these associations~\citep{rangaswami2019crs}. 
Alcohol abuse is associated with increased MI risk~\citep{whitman2017alcohol}, with hypertension, oxidative stress, and myocardial injury discussed as the cardiovascular mechanisms~\citep{piano2017alcohol}.
These eleven conditions together yield a concordance of \todaychange{$76\%$}, compared with PREVENT's \todaychange{$71\%$}, \revfix{in this exploratory post-selection analysis on the population with high a priori uncertainty in risk (note that the final re-ranking and cutoff were chosen on the same evaluation set; the main \codet{} evaluations in \Cref{tab:main_concordance_results_hardchd} do not use this subset selection)}.

{
\small
\begin{table}[ht]
\centering
\small
\begin{tabular*}{\linewidth}{@{\extracolsep{\fill}}ll@{}}
\toprule
\textbf{Condition} & \textbf{Risk scores, or reported association if none} \\
\midrule
Essential hypertension & PCE~\citep{goff20142013}, QRISK3/4~\citep{hippisley2017development,hippisley2024development}, PREVENT~\citep{khan2024development} \\

Type 2 diabetes without complication & PCE~\citep{goff20142013}, QRISK3/4~\citep{hippisley2017development,hippisley2024development}, PREVENT~\citep{khan2024development} \\

Secondary hypertension & PCE~\citep{goff20142013}, QRISK3/4~\citep{hippisley2017development,hippisley2024development}, PREVENT~\citep{khan2024development} \\

Asthma & \citep{iribarren2012asthma,tattersall2015asthma,jiang2025asthma} \\

Type 1 diabetes without complication & QRISK3/4~\citep{hippisley2017development,hippisley2024development}, Steno T1~\citep{vistisen2016steno} \\

Cardiomegaly & \revfix{\citep{levy1990lvmass,mancia2023esh,mcevoy2024esc,monticone2018aldo}} \\

Cardiac arrhythmia (e.g., AF) & QRISK3/4~\citep{hippisley2017development,hippisley2024development} \\

Acute renal failure syndrome & \citep{odutayo2017aki,wu2014aki,veltkamp2026aki} \\

Infective pneumonia & \citep{corrales2015pneumonia,corrales2013lancet} \\

Chronic obstructive lung disease & QRISK4~\citep{hippisley2024development} \\

Alcohol abuse & \citep{whitman2017alcohol,piano2017alcohol} \\
\bottomrule
\end{tabular*}
\caption{\diff{
The conditions that together match the concordance of using all conditions \todaychange{to the nearest percentage point}, and the CHD risk scores that include each.
Five of the eleven appear in no risk score; for these, we cite published evidence associating them with CHD.
}}
\label{tab:interp_top10}
\end{table}
}

\paragraph{The clinical impact of using \codet{}}

To assess how \codet{}'s performance translates into clinical impact, we focus on ten-year CHD risk \revfix{(\Cref{tab:conc-10-year} reports ten-year concordance at both institutions)} to align with PREVENT's use in informing preventive treatment decisions and match its alert rate at the borderline risk threshold, $3\%$.
In the cohort from earlier where risk is a priori uncertain, \codet{'s} threshold was selected on the validation set to approximately match the fraction flagged by PREVENT at a $3\%$ ten-year risk threshold, yielding a \codet{} threshold of $5.85\%$.
We evaluate \codet{}'s performance at this threshold in terms of sensitivity, specificity, positive and negative predictive values, and the risk among patients flagged only by each model.
All metrics were computed with IPCW correction.
All intervals are paired-bootstrap $95\%$ confidence intervals.

Compared to PREVENT, \codet{} increased sensitivity from $26.5\%$ to $38.9\%$ (difference $12.4$, $6.4$--$19.0$), positive predictive value from $10.1\%$ to $15.0\%$ (difference $4.9$, $2.6$--$7.5$), and negative predictive value from $97.5\%$ to $97.9\%$ (difference $0.4$, $0.2$--$0.7$).
Specificity was similar ($93.0\%$ vs.\ $92.5\%$; difference $0.5$, $-0.4$--$1.5$).
Patients flagged only by \codet{} had a ten-year event risk of $12.3\%$, compared with $4.2\%$ among those flagged only by PREVENT (risk ratio $2.91$, $1.85$--$4.93$).
Reducing false negatives is important as heart attacks can cause lasting disability or death and \codet{} classified $1.9\%$ as low risk despite a subsequent hard CHD event, compared with $2.3\%$ for PREVENT. This is a reduction of $0.4$ percentage points ($0.20$--$0.62$) corresponding to nearly $4$ fewer missed events per $1{,}000$ patients.

\paragraph{Replicating \codet{} at NYULH}

To ensure that the success of \codet{} is not specific to one training location, we repeat model training at NYULH and treat CUIMC as the external institution. This training produces the \codet{-}NYULH score.
The findings for the \codet{-}NYULH score
are qualitatively the same as those for the \codet{}(-CUIMC)
score. 
The \codet{-}NYULH score is well calibrated, achieves excellent concordance and Brier score, and outperforms PREVENT at both locations.
\codet{-}NYULH also matches (lies within PREVENT's confidence interval) or outperforms PREVENT on all 20 subpopulations.
\Cref{appsec:replication} provides the results for \codet{-}NYULH: discrimination and calibration in \cref{tab:main_concordance_results_full_replication}, the same when time-to-CHD is more than a year away in \cref{tab:main_concordance_results_hardchd_above1year+replication,tab:subpop_codetnyulh_above1year}, subpopulations in \cref{tab:subpop_codetnyulh,fig:fig_subpop_codetnyulh}, and feature categories in \cref{fig:fig_features_replication}.

\paragraph{\Codet{} for total cardiovascular disease risk}
\diff{
We chose CHD as the primary focus because it is the leading cause of cardiovascular death in the US and often serves as a precursor to other subtypes of cardiovascular disease (CVD) such as stroke and heart failure.
Due to overlapping treatment strategies for CHD and other cardiovascular diseases, PREVENT also provides a risk score for the composite total CVD outcome.
We therefore also build a \codet{} score for the total CVD outcome; \Cref{appsec:totalcvd} defines the total CVD outcome and reports discrimination and calibration results for \codet{-totalCVD}. \Codet{-totalCVD} is calibrated and achieves excellent concordance at both institutions on the full population, regardless of the training institution, reducing discrimination error relative to PREVENT by at least $14\%$ on the full population (and $9$--$24\%$ one year out).
}

\section{Discussion}\label{sec:discussion}

The \codet{} risk score excels at discriminating patients by CHD risk and is well-calibrated at two hospital systems (CUIMC, NYULH) that serve diverse populations of millions of patients.
It outperforms even recently established, expert-recommended scores such as PREVENT~\citep{khan2023novel,khan2024development}, reducing discrimination error by at least $13\%$ relatively.
Further, \codet{'s} performance extends more equitably than PREVENT to subpopulations defined by sex and race or ethnicity.

\glsreset{ehr}

\paragraph{\codet{} does not require extra screening.}

Prior to \codet{}, practitioners favored small feature sets due to fear of overscreening. 
\Glspl{ehr} routinely accumulate much more information about patients than the few lab tests, vitals, conditions, and drugs used by existing scores.
\codet{} uses this information that is available in the \gls{ehr} as the output of current typical clinical practice, and therefore does not require any extra screening.
Among the available forms of information in the \gls{ehr}, the patient's diagnostic history drives \codet{'s} performance.
This may be unsurprising since CHD is associated with many diagnoses that are not considered in current risk scores: 
the informative features we find through interpretation, such as asthma, {drive physiological phenomena that can lead to CHD~\citep{iribarren2004_asthma_chd}.}
More broadly, diagnoses may also provide proxies for factors like activity and lifestyle choices that inform cardiovascular disease risk~\citep{pitsavos2006diet,semmler2021diet}.

\paragraph{Flexible models do not limit the shape of the survival curve.}

Many existing scores, such as PREVENT, PCE, and Framingham, are built by fitting a Cox Proportional Hazards model. 
Cox models, even those with neural transforms of the inputs \citep{katzman2018deepsurv}, make a particular assumption about the survival function.
This assumption may not hold in the data.
For example, the cumulative incidence functions for CHD-related deaths for males can be higher than those for females at one point in time, but lower at another~\citep{juutilainen2004gender}, violating the proportional hazards assumption that the hazard ranks are constant across time. This break in the proportionality constraint often results in ad-hoc fixes in existing risk scores, such as sex-specific survival curves~\citep{khan2023novel, khan2024development}.
Such modeling constraints require model builders to reason about their validity and lead to ad-hoc choices that can make risk models perform worse than they would without the constraints. 
To avoid reasoning about where assumptions like proportional hazards hold, one should fit flexible survival models~\citep{ranganath2016deep, lee2018deephit, haider2020effective, goldstein2020x, han2021inverse, kvamme2021continuous, hu2024development}, like those with which \codet{} was built.

\paragraph{Understanding the impact of adopting \codet{}}

\diff{
At the matched alert burden studied in~\cref{sec:results}, \codet{} flags more of the patients who go on to have a CHD event than PREVENT does, and misclassifies fewer of them as low risk.
To understand which patients \codet{} classifies better, we contrast two groups: \codet{}-only, which is the group that \codet{} flags as borderline or worse risk but PREVENT does not, and PREVENT-only, which is the group that PREVENT flags but \codet{} does not.
The unflagged group consists of patients that neither \codet{} nor PREVENT flags as borderline or worse risk.
Relative to \codet{}-only, \textit{PREVENT-only patients are older ($61$ vs. $53$ years)}. 
Further, PREVENT-only patients are far more often smokers ($59\%$ vs. $22\%$) and diabetic ($26\%$ vs. $13\%$), and have higher systolic BP ($130$ vs. $124$~mmHg).
This finding suggests that \codet{} recognizes risk profiles that PREVENT misses because the latter fails to capture risk beyond what is encoded in the expert-curated risk factors.
Further, Black patients make up $15\%$ of \codet{}-only but $9\%$ of PREVENT-only and $9\%$ of the unflagged patients, and Hispanic patients make up $26\%$ against $12\%$ and $16\%$ respectively; white patients sit at parity across \codet{}-only, PREVENT-only, and unflagged patients ($33\%$, $37\%$, $34\%$).
Thus, \codet{} helps identify high-risk patients from younger populations, and in demographic groups that are often underrepresented or overlooked.

Finally, the three conditions most over-represented in \codet{}-only patients are chronic obstructive pulmonary disease (COPD) ($5.4\%$ vs. $0.6\%$; $8.8\times$), alcohol abuse ($8.2\%$ vs. $1.0\%$; $8.5\times$), and infective pneumonia ($6.8\%$ vs. $0.9\%$; $7.8\times$).
COPD shares many of the common risk factors of CHD, and alcohol abuse and infective pneumonia are associated with increased risk for cardiovascular disease~\citep{whitman2017alcohol,piano2017alcohol,corrales2015pneumonia,corrales2013lancet} as discussed in \cref{sec:results}.
}

{\small

\begin{table}
\centering
\begin{tabular}{ c | c | c | c}
\toprule
 Resource & \makecell{What does \\ transportability convey?} & \makecell{Train and/or \\ recalibrate} & \makecell{How to \\ pick models? } \\ 
\midrule
 High & \makecell{Increases confidence \\  about future \\  generalization}   
        & \makecell{Train internally}
        & \makecell{aggregation of internal \\ and external performance}     
        \\  
\midrule
 Med & \makecell{Ensures externally-trained \\ models perform internally} 
        &  \makecell{Recalibrate \\ external models}
        & \makecell{aggregation of internal \\ and external performance}   
        \\
\midrule
 Low & \makecell{Increases confidence that \\ externally-trained models \\ perform internally} 
        & \makecell{-}
        & \makecell{aggregation over \\ external performance}        
        \\
\bottomrule
\end{tabular}
\caption{Guidance on building or adapting risk scores based on whether the hospital has enough human and computational resources to train models from scratch (high), or only recalibrate (medium), or neither (low).
The recalibration step adjusts risk estimates to be calibrated on new populations.}
\label{tab:model-selection}
\end{table}
}

\paragraph{Which risk model should you use at your institution?}
We discuss how risk models should be built or adapted to a new institution with the guidance categorized based on the available resources.

Institutions that can train their own models should adopt the approach to building \codet{} and train a variety of CHD models with various feature sets to obtain one with good internal performance~\citep{youssef2023external}. 
However, because of population changes over time, all model deployment is model transport.
Transport across many institutions can increase the confidence that the model will transport into the future at each institution.
Such checking is important for conditions like CHD where validation-after-deployment requires labels that arrive years after predictions were made.
The results in~\Cref{tab:main_concordance_results_hardchd} come from selecting models on internal concordance alone.
Where external validation data is available, aggregations of internal and external performance (average, minimum, or average rank) help retain high internal performance while maintaining transportability.
Transporting models makes use of recalibration~\citep{d2001validation, wallisch2019external,hua2017validation,khan2023novel,khan2024development}.
Repeating such recalibration periodically after deployment should be beneficial.
\todaychange{
This recommendation departs from the current practice which focuses on standardization after extensive external validation.
External validation alone is insufficient to ensure calibration in every health system; for example, in an evaluation of PREVENT across four US health systems, calibration varied substantially, with underestimation of observed ASCVD incidence in three systems~\citep{cho2025prevent}.
Institution-specific adjustments can re-establish calibration.
}

Institutions that cannot train from scratch can only use externally-trained models. Those institutions that can fit simple linear models should recalibrate based on the logits or representation of a publicly available (external) \codet{} risk model. Like in the case of institutions that can train models, the final risk score model should be chosen based on an aggregation of internal and external performances. In our study, such a selection from externally-trained models would yield a concordance of \todaychange{$81\%$} at NYULH and \todaychange{$84\%$} at CUIMC, both still excellent and better than existing risk scores.
For any remaining institution that cannot do any training, we suggest choosing the existing \codet{} score model with the highest aggregated performance across external sites. 
In our results, the external-only selection produces the same best model as the minimum of the internal and external concordances.
A summary for choosing risk models is given in~\Cref{tab:model-selection}.

\paragraph{Limitations} 

\textit{EHR data and long-term risk.}
As the HITECH Act~\citep{HITECH2010} to accelerate EHR adoption was enacted in 2009, not all hospitals have large-scale EHR to estimate 10 year risk yet (e.g. at NYU <0.1\% of the events occurred after 10 years). 
Consequently, we focused \revfix{our primary evaluation} on risk over 5 years, which has also been studied
in other work on cardiovascular risk
\citep{shaw1998use, pylypchuk2018cardiovascular}. 
We find however that \codet{} performs well on 10 year risk in the limited data;~\Cref{tab:conc-10-year} reports the results.
Over the coming years, EHR data at a growing number of institutions will be able to support building longer-horizon risk models.

\textit{Data Standardization.}
Standardizing data across institutions with 
the  Observational Medical Outcomes Partnership (OMOP) Common Data Model (CDM) \cite{stang_advancing_2010} was important for this work. 
This standardization of large observational health datasets enables the evaluation and improvement of risk score transportability at a larger scale. Such standardization may not always be easy. For this work, the standardization was made possible by the usage of common enterprise EHR databases at both hospitals, OMOP documentation, and open-source example scripts available online for translating those databases into the OMOP format.

\textit{Multimodal and temporal information.}
In addition to the inputs that \codet{} ingests, \glspl{ehr} consist of imaging features like chest X-rays, functional signals like ECGs, times of the diagnoses, prescribed duration of drugs, and the evolution of labs and vitals.
Even if standardized correctly, predicting from multimodal or temporal information requires care because the presence or timestamp of a feature can be predictive due to non-physiological factors like admission department or insurance~\citep{phelan2017illustrating,ramachandranpillai2024fairness}.
Even without this information, \codet{} achieves excellent discrimination, outperforming scores like PREVENT.
Utilizing the additional information from the rest of the health record in building \codet{} and the appropriate data and training adjustments can only yield better risk models.

\textit{Prospective vs. retrospective evaluations.}
A model performing well on an external hospital increases confidence that the model can perform well on the future populations. 
However, this robustness is not sufficient to ensure that using the model improves health outcomes.
Evaluating directly for positive health effects, like with any risk score or change in practice, requires a randomized controlled trial where the outcomes due to using a new model are compared to the outcomes of using the old model or not using a risk score at all.
Producing better outcomes may require improving model design to be able to account for treatments when estimating risk  \citep{van2024algorithms,joshi2025ai,wald2025time}.

\textit{Evaluating on a diverse population.}
One potential limitation is that the two hospitals in the study are located in the same geographic area. However, this area is one of the most racially and socioeconomically diverse in the country~\citep{nydiv}, and the two hospitals serve distinct segments of this population. The primary site for CUIMC is located in a community with a predominantly Hispanic population, lower median household income, and a higher proportion of uninsured individuals compared to the primary site for NYULH~(links to \href{https://www.acp.cuimc.columbia.edu/our-neighbors/demographics-health-data}{CUIMC statistics} and \href{https://nyulangone.org/files/community-report.pdf}{NYULH statistics}).

\paragraph{\codet{} supports modeling for better risk-based treatments.} 
In summary, \codet{} estimates CHD risk better than a recently established risk score, both within the hospital system it was trained at and when transported externally, while being more equitable across subpopulations than PREVENT.
The approach to build \codet{} is to train flexible models on features that are available from standard patient-provider interactions, and validate these models externally.
This approach can form a basis for building more complex models such as those that make predictions under different interventions and other conditions or for other outcomes.

\section{Methods}\label{sec:methods}

\subsection{Standardized Data using OMOP}

To harmonize data between CUIMC and NYULH, we use a standardized version of the data using the Observational Medical Outcomes Partnership (OMOP) common data model \cite{stang_advancing_2010}.
We extract data for labs, vitals, drugs (ingredients and brands), conditions, smoking status, and demographics including sex, ethnicity, race, and age.
We standardize conditions using the SNOMED-CT terminology, labs using the LOINC terminology, and drugs using the RxNorm vocabulary. 
The standardization of the NYULH data to the OMOP format enables external validation, the selection of features that are not too rarely measured across both hospitals, and also the replication of the \codet{} study at NYULH.
With the data in a common format, training and evaluation at both sites were seamlessly executed, also using python scripts that were shared between the institutions.

\subsection{Phenotype. 
\label{sec:methods_data_phenotype}}
Current practice focuses on the ``hard CHD'' outcome, which is defined as different kinds of myocardial infarction, and excludes endpoints such as angina due to the latter's subjective origins~\citep{goff20142013,gorenoi2015overview,lin2018nontraditional,curry2018screening}.

Risk scores such as PREVENT provide separate equations for specific outcomes (like CHD) and composite outcomes (such as the combination of CHD, stroke, and heart failure).
The preventive actions that follow from these two risks overlap, but not completely.
We focus primarily on CHD because it is the leading cause of cardiovascular death in the US~\citep{palaniappan20262026} and often serves as a precursor to other subtypes like stroke and heart failure~\citep{kannel1983manifestations,fox2001coronary}, and because PREVENT publishes a CHD-specific equation, which makes for a direct comparison.
\Cref{appsec:totalcvd} reports \codet{} trained on the composite total CVD outcome, where the same conclusions of performance hold.

\diff{
\begin{wraptable}[17]{r}{0.45\textwidth}
\vspace{-12pt}
\centering
\small
\begin{tabular}{l|p{0.25\textwidth}}
\toprule
Vocabulary & Codes \\
\midrule
\multicolumn{2}{l}{\textit{Acute myocardial infarction}} \\
\midrule
ICD-9-CM & \texttt{410} and subcodes \\
ICD-10-CM & \texttt{I21} and subcodes \\
\midrule
\multicolumn{2}{l}{\textit{Subsequent myocardial infarction}} \\
\midrule
ICD-10-CM & \texttt{I22.0}, \texttt{I22.1}\\
\bottomrule
\end{tabular}
\caption{\diff{ICD codes defining the CHD outcome. 
A code listed without qualification matches itself and any code extending it. These are the source codes, which follow PREVENT's definition; the phenotype then maps each to its OMOP standard concept, adds every SNOMED-CT descendant, and adds the source codes back in.}}
\label{tab:phen_chd_codes}
\vspace{-10pt}
\end{wraptable}

In this work, CHD is defined based on the definition provided by PREVENT~\cite{khan2023novel, khan2024development}: acute myocardial infarction (ICD 9 prefix: 410 and ICD 10CM prefix I21) and subsequent myocardial infarction (ICD 10CM prefix: I22).
Building on the standardization using OMOP, we define the phenotype based on OMOP standard concepts rather than on the billed codes directly.
The source set is the myocardial-infarction code families named above: ICD-9-CM \texttt{410} with all of its fourth- and fifth-digit subcodes (\texttt{410.0} through \texttt{410.92}), and ICD-10-CM \texttt{I21} with its subcodes, together with \texttt{I22.0} and \texttt{I22.1}.
We expand this set in three steps to include patients that were tagged with MI diagnoses in OMOP data.
First, to work with the standardized OMOP concepts, we map each ICD code to its standard concept with the \textit{Maps to} relationship in OMOP's \textit{Concept Relationship} table.
Second, to ensure we tag all relevant myocardial infarction events recorded at varying levels of granularity, we add every SNOMED-CT descendant of those concepts using OMOP's \textit{Concept Ancestor} table.
Third, we add the source codes themselves back in, so that a record carrying one of them is an event even when it has no standard mapping.
A patient is considered to have CHD at the earliest condition record whose concept lies in the resulting set; the date of this record is used to define the time-to-event.
In addition to PREVENT's ICD definition, the target we define includes the first record of old myocardial infarction (ICD-9-CM \texttt{412}, ICD-10-CM \texttt{I25.2}), reflecting the first diagnosis of either acute or chronic ischaemic heart disease.
Including old MI mitigates bias against patients that are likely to have an MI event that is not recorded in the EHR~\citep{kannel1984unrecognized,zhang2016silentmi,lin2018outofsystem}.
\Cref{tab:phen_chd_codes} lists the source codes defining the CHD outcome.

\Cref{appsec:totalcvd} gives the total CVD outcome definition and results.
}

\subsection{Events and times to event
\label{sec:methods_data_events}}

We treat CHD as the primary outcome and non-CHD death as a competing event.
Time-to-CHD is the duration between the visit from which the patient is considered at risk and the first CHD event.
If a patient is known to have died without a CHD event, we extract the time of the death.
If neither CHD nor death is observed, the patient trajectory is treated as being censored at the time of the last visit to the hospital system.
The number of months between each visit and the CHD, death, or censoring time becomes the time-to-event label.
We record the indicators for CHD, death, and censoring, required to model survival.

\subsection{Cohort Definition 
\label{sec:methods_data_cohort}}

We define a broad adult cohort including data from inpatient, outpatient and emergency room visits from the EHR system.
First, while screening guidelines in the US suggest focusing on middle-aged adults (>30), risk scores in other countries, like QRISK 4~\citep{hippisley2024development}, predict on young adults (>18) and find that risk has thus far been underestimated in this subpopulation.
Further, poor cardiovascular health at a young age informs high CVD risk later in life~\citep{guo2025cardiovascular}.
{
Second, many patients, such as those that come in for outpatient visits, may only have a single contact with the health system.
A single contact may not result in the patient's record collecting inputs relevant to CHD; e.g. PREVENT cannot be computed without HbA1c and eGFR measurements and these inputs are not recorded by default.
Additional visits increase the likelihood of collecting inputs relevant to CHD.
Based on these two facts, we set the following inclusion criteria: (1) patients must be above 18 and (2) patients are required to have at least 5 distinct months of data recorded (not necessarily consecutive).
Finally, the minimum time-to-event is 1 month.
\Cref{appsec:cohort} details the cohort, with patient statistics in \Cref{tab:hardchd_patient}, visit statistics in \Cref{tab:hardchd_dataset} (one patient can contribute several visits).
}

\subsection{Dataset Construction
\label{sec:methods_data_dataset}}

For each patient, we extract data from the entire health record until the time of the first CHD event, death, or censoring time.
Data is aggregated at the month level, with each distinct (patient, month) interaction becoming a single data point with a different time-to-event label.
For labs and vital signs, we take the mean value across all observations within the month. 
For conditions (diagnoses), each month's feature is the aggregate set of all of the patient's diagnoses up to and including that month.
For drugs, like labs and vital signs, we use only the current month: the set of drug codes present within that month, because it is difficult to record the entire history of the duration that the patient was on the drug.

\textit{Train, Validation, and Test splits.} We use a split of 90\% training, 5\% validation and 5\% test data across patients such that the same patient does not appear in multiple splits. 
Moreover, we construct the validation and test sets to be independently distributed, in the sense  of only including one visit per patient to avoid disproportionate representation of patients with many visits.

\subsection{Model Architecture \label{sec:methods_models}}

\begin{figure}[t]
    \centering
    \includegraphics[width=0.9\linewidth,clip,trim={200 500 400 300}]{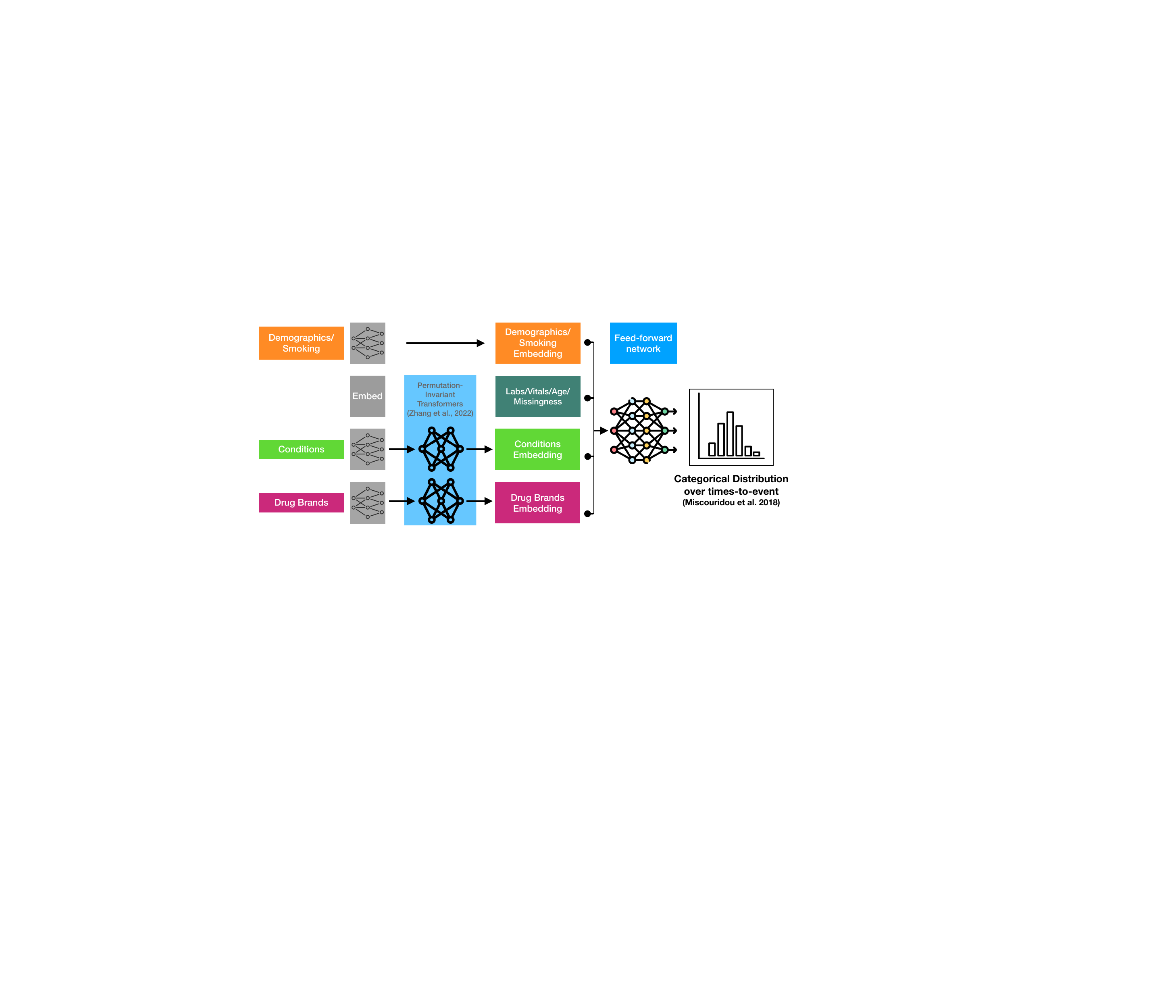}
    \caption{\codet{'s} model architecture.
    }
    \label{fig:model-arch}
\end{figure}

The model first creates \textit{embeddings} (numerical representations of categorical features) for drugs, conditions, 
race, ethnicity, sex, and smoking status.
We use the permutation-invariant transformer, SetTransformer++ \cite{zhang2022set}, to model the 
relationship between time-to-event and the sets of conditions and drugs at each month.
Then, the resulting set embeddings, the remaining non-set embeddings (race, ethnicity, sex and smoking status) and remaining numerical features
(labs, vitals, and age)
are combined and transformed through a neural network
to parameterize a time-to-event categorical distribution
\cite{cox1972regression,yu2011learning,miscouridou2018deep,lee2018deephit},
where each category represents a small time interval (several months, exact bins listed in \Cref{appsec:model_opt}). This choice  makes no assumptions on the 
shape of  the survival distribution because any shape can be approximated by a categorical with enough bins, and the number of bins can be increased when more data becomes available 
\cite{miscouridou2018deep, lee2018deephit}.
See \Cref{fig:model-arch}.

\subsection{Model Training}\label{sec:methods_training}

We model the data with survival analysis, which is the standard approach for time-to-event data in the presence of censoring \cite{uno2011c}. 
We assume \textit{right-censoring}, meaning the true time-to-event is greater than the observed time for censored patients.
Informally, the survival likelihood function maximizes the probability mass in the time-bin that contains the time for a CHD event or death, and maximizes the aggregate probability mass over the time-bins that lie after the censoring time for censored patients.
\Cref{appsec:train-and-metrics} provides formal details.

Maximizing this likelihood alone has a known failure mode.
Models fit this way are biased towards rapidly separating the correct time-bin from the rest, which drives the loss on some patients close to zero early in training.
Those patients then contribute little to subsequent gradient steps, so the patients that remain are fit late and are more prone to overfitting noise, a phenomenon called \emph{unequal learning}~\citep{yang2025learning}.
We therefore train \codet{} with an adaptation of the E1 loss~\citep{yang2025learning} rather than with the standard survival likelihood.
E1 adds a penalty that keeps the correct time-bin from separating too far from the rest, so that patients are learned at more equal rates.
We adapt it to survival by applying the penalty to patients whose event time is observed and leaving the contribution of censored patients, for whom no single time-bin is correct, unchanged.
\Cref{appsec:equal_learning} gives the loss.
Early stopping is used by assessing performance on a heldout validation set to prevent overfitting. See \Cref{appsec:model_opt} for how time is categorized and hyperparameter details.

During training, to ensure that the model learns from diverse temporal contexts within each patient's medical history, we let it predict the time-to-event from all baseline visits for each patient, by drawing randomly from the set of available visits for each patient repeatedly for each batch.

\subsection{Evaluation \label{sec:methods_evaluation}}

\paragraph{Model selection and recalibration.} 

We train candidate \codet{} scores for the CHD outcome with $8$ different combinations of feature sets: demographics (age, race, ethnicity, sex) and smoking status are always included and conditions, drugs, and measurements may be included or excluded.
We use a held-out internal (at the training institution) validation set to early stop based on the Negative Log Likelihood (NLL).
To select between the models that use different feature sets, we pick the model that achieves the largest concordance on the internal validation set.

Evaluating predictions from every available visit per patient can over-emphasize patients with many visits, potentially biasing the performance metrics. To mitigate this, we randomly select one visit per patient as the baseline during evaluation once in constructing the validation and the test set.

We evaluate \codet{'s} 5-year risk score.
Following standard practice for risk scores~\citep{d2001validation, wallisch2019external,hua2017validation,khan2023novel,khan2024development}, we recalibrate models on heldout patients in the validation set
(not used in training or testing).
As scores like PREVENT rely on the Cox Proportional Hazards model, they refit the baseline hazard alone on different populations.
Moving away from the restrictive proportional hazards constraint, we parameterize the survival distribution as a categorical model over binned times-to-event; i.e. the model does not decompose into a product where one term can be fit on the data independently of the other.
Instead, we refit the last linear layer (that parameterizes the survival distribution) with the rest of the model frozen, to maximize the survival log-likelihood on the heldout validation data.
This recalibration step maximizes the survival log-likelihood alone, without the equal-learning penalty used during training, and is computed on one randomly chosen event per patient.
Refitting the final linear layer is a common element in the methodology for deep learning~\citep{shaikovski2025prism2,steinberg2023motor,huo2024time,ding2025multimodal}.

We compute the various metrics described below, across the whole test set, on the subset of the data where the time-to-event is above 1 year, and in key subpopulations defined by race, ethnicity, and sex (e.g. Asian females and Black males) to assess if performance concentrates on one.
To compute \codet{'s} 5-year risk given that the time-to-event is above 1 year, we compute 5-year risk $p(T \leq 5 \mid X)$ and $p(T \leq 1 \mid X)$ and use them to compute $p(T \leq 5 \mid X, T> 1)$.

\paragraph{Metrics.} 
We evaluate \codet{}'s ability to discriminate risk levels with Concordance (also called C-index), calibration with the Calibration slope, and compute the Brier score as a combined measure of discrimination and calibration. \todaychange{We report concordance as a percentage ($100\times C$), with point estimates rounded to the nearest percentage point and confidence intervals retaining their original precision; absolute differences are expressed in percentage points.}
Estimating Brier score, calibration curves, and concordance when time-to-CHD is above 1 year, in an unbiased way requires correcting for censoring.
We correct for censoring with the inverse-weighted technique, which weights each sample by the reciprocal of the probability of not being censored by that point.
We estimate this probability with a censoring model trained at the institution where evaluation is being done.
Exact details about the metrics are given in~\cref{appsec:train-and-metrics}.
For all metrics, we compute the $95\%$ confidence interval over 100 samples.

\subsection{Finding predictive condition features}\label{sec:impfeats}

To find condition features that most inform CHD risk, we focus on a population with high uncertainty in CHD risk.
Specifically, we filter the cohort to remove adults that 
\begin{enumerate}
	\item are outside the age range where absolute CHD risk is a priori uncertain (30-65)~\citep{d2001validation,goff20142013,jaeger2022predicted}
	\item have poor cardiovascular health, i.e. those with coronary atherosclerosis, prior cardiovascular symptoms, stroke, and heart failure.
\end{enumerate}

We additionally exclude generic condition codes such as ``Disorder of X'', ``Finding of Y'', and ``State Finding'' to reduce noise in the interpretations.

Selecting informative features requires a model that predicts from subsets of features.
For this, we train a \codet{} model, called a surrogate, to predict CHD from subsets of conditions: the same training procedure as the main \codet{}, but each condition feature for each datapoint has a $50\%$ chance of being masked~\citep{jethani2021have,puli2024explanations}.
To prevent the model from using the information about conditions that may be available from the labs and vitals, this \codet{} model only predicts from demographic features, smoking status, and subsets of conditions.
{We greedily select conditions in two stages.
First, on the training data, we start with no conditions and repeatedly add the condition that most improves concordance given those already selected, yielding $20$ candidates.
To mitigate double dipping from using the same data to train the surrogate and select conditions, we repeat greedy selection among these candidates on the test data, restarting with no conditions.
We retain the smallest prefix of the resulting ranking whose concordance matches that of the surrogate using all conditions, to the nearest percentage point, yielding eleven conditions\revfix{; because this re-ranking and cutoff use the test data, the resulting subset concordance is reported as an exploratory summary rather than an independent test estimate}.}
\Cref{appsec:surrogate} gives details about the surrogate training and the greedy selection.

\bmhead{Ethics approval}
\revfix{This retrospective study was conducted under Institutional Review Board (IRB) approvals at both Columbia University Irving Medical Center (CUIMC) and New York University Langone Health (NYULH).}

\bmhead{Data availability}
\revfix{The electronic health record data from CUIMC and NYULH used in this study are not publicly available due to patient privacy and institutional data governance restrictions.}

\bmhead{Code availability}
\revfix{The trained models and institutional data-processing code are not publicly released as part of this submission.}

\bmhead{Competing interests}
\revfix{The authors declare no competing interests.}

\bmhead{Acknowledgements}
This work was partly supported by the NIH/NHLBI Award R01HL148248. Aahlad Puli was additionally supported in part by the Apple Scholars in AI/ML PhD Fellowship.

\bibliography{sn-bibliography}

\begin{thebibliography}{10}
\expandafter\ifx\csname url\endcsname\relax
  \def\url#1{\burl{#1}}\fi
\expandafter\ifx\csname urlprefix\endcsname\relax\def\urlprefix{URL }\fi
\providecommand{\bibinfo}[2]{#2}
\providecommand{\eprint}[2][]{\url{#2}}
\providecommand{\doi}[1]{\url{https://doi.org/#1}}
\bibcommenthead

\bibitem{palaniappan20262026}
\bibinfo{author}{Palaniappan, L.~P.} \emph{et~al.}
\newblock \bibinfo{title}{2026 heart disease and stroke statistics: a report of
  {US} and global data from the {American Heart Association}}.
\newblock \emph{\bibinfo{journal}{Circulation}} \textbf{\bibinfo{volume}{153}},
  \bibinfo{pages}{e275--e906} (\bibinfo{year}{2026}).

\bibitem{organization_guidelines_2007}
\bibinfo{author}{{World Health Organization}}.
\newblock \emph{\bibinfo{title}{Guidelines for assessment and management of
  cardiovascular risk}}  (\bibinfo{publisher}{World Health Organization},
  \bibinfo{address}{Geneva}, \bibinfo{year}{2007}).

\bibitem{arnett20192019}
\bibinfo{author}{Arnett, D.~K.} \emph{et~al.}
\newblock \bibinfo{title}{2019 {ACC/AHA} guideline on the primary prevention of
  cardiovascular disease: a report of the {American College of
  Cardiology/American Heart Association} task force on clinical practice
  guidelines}.
\newblock \emph{\bibinfo{journal}{Circulation}} \textbf{\bibinfo{volume}{140}},
  \bibinfo{pages}{e596--e646} (\bibinfo{year}{2019}).

\bibitem{cox1972regression}
\bibinfo{author}{Cox, D.~R.}
\newblock \bibinfo{title}{Regression models and life-tables}.
\newblock \emph{\bibinfo{journal}{Journal of the Royal Statistical Society:
  Series B (Methodological)}} \textbf{\bibinfo{volume}{34}},
  \bibinfo{pages}{187--202} (\bibinfo{year}{1972}).

\bibitem{d2001validation}
\bibinfo{author}{D'Agostino, R.~B.} \emph{et~al.}
\newblock \bibinfo{title}{Validation of the {Framingham} coronary heart disease
  prediction scores: results of a multiple ethnic groups investigation}.
\newblock \emph{\bibinfo{journal}{JAMA}} \textbf{\bibinfo{volume}{286}},
  \bibinfo{pages}{180--187} (\bibinfo{year}{2001}).

\bibitem{d2008general}
\bibinfo{author}{D’Agostino~Sr, R.~B.} \emph{et~al.}
\newblock \bibinfo{title}{General cardiovascular risk profile for use in
  primary care: the framingham heart study}.
\newblock \emph{\bibinfo{journal}{Circulation}} \textbf{\bibinfo{volume}{117}},
  \bibinfo{pages}{743--753} (\bibinfo{year}{2008}).

\bibitem{goff20142013}
\bibinfo{author}{Goff~Jr, D.~C.} \emph{et~al.}
\newblock \bibinfo{title}{2013 {ACC/AHA} guideline on the assessment of
  cardiovascular risk: a report of the {American College of Cardiology/American
  Heart Association} task force on practice guidelines}.
\newblock \emph{\bibinfo{journal}{Circulation}} \textbf{\bibinfo{volume}{129}},
  \bibinfo{pages}{S49--S73} (\bibinfo{year}{2014}).

\bibitem{khan2023novel}
\bibinfo{author}{Khan, S.~S.} \emph{et~al.}
\newblock \bibinfo{title}{Novel prediction equations for absolute risk
  assessment of total cardiovascular disease incorporating
  cardiovascular-kidney-metabolic health: a scientific statement from the
  {American Heart Association}}.
\newblock \emph{\bibinfo{journal}{Circulation}} \textbf{\bibinfo{volume}{148}},
  \bibinfo{pages}{1982--2004} (\bibinfo{year}{2023}).

\bibitem{khan2024development}
\bibinfo{author}{Khan, S.~S.} \emph{et~al.}
\newblock \bibinfo{title}{Development and validation of the {American Heart
  Association}'s {PREVENT} equations}.
\newblock \emph{\bibinfo{journal}{Circulation}} \textbf{\bibinfo{volume}{149}},
  \bibinfo{pages}{430--449} (\bibinfo{year}{2024}).

\bibitem{hippisley-cox_derivation_2007}
\bibinfo{author}{Hippisley-Cox, J.} \emph{et~al.}
\newblock \bibinfo{title}{Derivation and validation of {QRISK}, a new
  cardiovascular disease risk score for the united kingdom: prospective open
  cohort study}.
\newblock \emph{\bibinfo{journal}{BMJ}} \textbf{\bibinfo{volume}{335}},
  \bibinfo{pages}{136} (\bibinfo{year}{2007}).

\bibitem{hippisley-cox_predicting_2008}
\bibinfo{author}{Hippisley-Cox, J.} \emph{et~al.}
\newblock \bibinfo{title}{Predicting cardiovascular risk in england and wales:
  prospective derivation and validation of {QRISK}2}.
\newblock \emph{\bibinfo{journal}{BMJ}} \textbf{\bibinfo{volume}{336}},
  \bibinfo{pages}{1475--1482} (\bibinfo{year}{2008}).

\bibitem{hippisley2017development}
\bibinfo{author}{Hippisley-Cox, J.}, \bibinfo{author}{Coupland, C.} \&
  \bibinfo{author}{Brindle, P.}
\newblock \bibinfo{title}{Development and validation of {QRISK3} risk
  prediction algorithms to estimate future risk of cardiovascular disease:
  prospective cohort study}.
\newblock \emph{\bibinfo{journal}{BMJ}} \textbf{\bibinfo{volume}{357}}
  (\bibinfo{year}{2017}).

\bibitem{hippisley2024development}
\bibinfo{author}{Hippisley-Cox, J.} \emph{et~al.}
\newblock \bibinfo{title}{Development and validation of a new algorithm for
  improved cardiovascular risk prediction}.
\newblock \emph{\bibinfo{journal}{Nature Medicine}}
  \textbf{\bibinfo{volume}{30}}, \bibinfo{pages}{1440--1447}
  (\bibinfo{year}{2024}).

\bibitem{siscovick1994diuretic}
\bibinfo{author}{Siscovick, D.~S.} \emph{et~al.}
\newblock \bibinfo{title}{Diuretic therapy for hypertension and the risk of
  primary cardiac arrest}.
\newblock \emph{\bibinfo{journal}{New England Journal of Medicine}}
  \textbf{\bibinfo{volume}{330}}, \bibinfo{pages}{1852--1857}
  (\bibinfo{year}{1994}).

\bibitem{vandvik2012primary}
\bibinfo{author}{Vandvik, P.~O.} \emph{et~al.}
\newblock \bibinfo{title}{Primary and secondary prevention of cardiovascular
  disease: antithrombotic therapy and prevention of thrombosis: American
  college of chest physicians evidence-based clinical practice guidelines}.
\newblock \emph{\bibinfo{journal}{Chest}} \textbf{\bibinfo{volume}{141}},
  \bibinfo{pages}{e637S--e668S} (\bibinfo{year}{2012}).

\bibitem{de2018intriguing}
\bibinfo{author}{De~Hert, M.}, \bibinfo{author}{Detraux, J.} \&
  \bibinfo{author}{Vancampfort, D.}
\newblock \bibinfo{title}{The intriguing relationship between coronary heart
  disease and mental disorders}.
\newblock \emph{\bibinfo{journal}{Dialogues in clinical neuroscience}}
  \textbf{\bibinfo{volume}{20}}, \bibinfo{pages}{31--40}
  (\bibinfo{year}{2018}).

\bibitem{ranganath2016deep}
\bibinfo{author}{Ranganath, R.}, \bibinfo{author}{Perotte, A.},
  \bibinfo{author}{Elhadad, N.} \& \bibinfo{author}{Blei, D.}
\newblock \emph{\bibinfo{title}{Deep survival analysis}}.
\newblock \emph{\bibinfo{booktitle}{Machine Learning for Healthcare
  Conference}}, \bibinfo{pages}{101--114} (\bibinfo{organization}{PMLR},
  \bibinfo{year}{2016}).

\bibitem{miscouridou2018deep}
\bibinfo{author}{Miscouridou, X.}, \bibinfo{author}{Perotte, A.},
  \bibinfo{author}{Elhadad, N.} \& \bibinfo{author}{Ranganath, R.}
\newblock \emph{\bibinfo{title}{Deep survival analysis: Nonparametrics and
  missingness}}.
\newblock \emph{\bibinfo{booktitle}{Machine Learning for Healthcare
  Conference}}, \bibinfo{pages}{244--256} (\bibinfo{organization}{PMLR},
  \bibinfo{year}{2018}).

\bibitem{zhang2022set}
\bibinfo{author}{Zhang, L.}, \bibinfo{author}{Tozzo, V.},
  \bibinfo{author}{Higgins, J.} \& \bibinfo{author}{Ranganath, R.}
\newblock \emph{\bibinfo{title}{Set norm and equivariant skip connections:
  Putting the deep in deep sets}}.
\newblock \emph{\bibinfo{booktitle}{International Conference on Machine
  Learning}}, \bibinfo{pages}{26559--26574} (\bibinfo{organization}{PMLR},
  \bibinfo{year}{2022}).

\bibitem{lee2018deephit}
\bibinfo{author}{Lee, C.}, \bibinfo{author}{Zame, W.}, \bibinfo{author}{Yoon,
  J.} \& \bibinfo{author}{Van Der~Schaar, M.}
\newblock \emph{\bibinfo{title}{Deephit: A deep learning approach to survival
  analysis with competing risks}}.
\newblock \emph{\bibinfo{booktitle}{Proceedings of the AAAI conference on
  artificial intelligence}}, Vol.~\bibinfo{volume}{32} (\bibinfo{year}{2018}).

\bibitem{kvamme2021continuous}
\bibinfo{author}{Kvamme, H.} \& \bibinfo{author}{Borgan, {\O}.}
\newblock \bibinfo{title}{Continuous and discrete-time survival prediction with
  neural networks}.
\newblock \emph{\bibinfo{journal}{Lifetime data analysis}}
  \textbf{\bibinfo{volume}{27}}, \bibinfo{pages}{710--736}
  (\bibinfo{year}{2021}).

\bibitem{yang2025learning}
\bibinfo{author}{Yang, W.}, \bibinfo{author}{Puli, A.~M.} \&
  \bibinfo{author}{Ranganath, R.}
\newblock \emph{\bibinfo{title}{Learning is not a race: Improving retrieval in
  language models via equal learning}}.
\newblock \emph{\bibinfo{booktitle}{Findings of the Association for
  Computational Linguistics: EMNLP 2025}}, \bibinfo{pages}{23200--23211}
  (\bibinfo{publisher}{Association for Computational Linguistics},
  \bibinfo{address}{Suzhou, China}, \bibinfo{year}{2025}).

\bibitem{puli2023blame}
\bibinfo{author}{Puli, A.}, \bibinfo{author}{Zhang, L.}, \bibinfo{author}{Wald,
  Y.} \& \bibinfo{author}{Ranganath, R.}
\newblock \emph{\bibinfo{title}{Don't blame dataset shift! shortcut learning
  due to gradients and cross entropy}}.
\newblock \emph{\bibinfo{booktitle}{Advances in Neural Information Processing
  Systems}}, Vol.~\bibinfo{volume}{36} (\bibinfo{year}{2023}).

\bibitem{HITECH2010}
\bibinfo{author}{{United States Congress}}.
\newblock \bibinfo{title}{Health information technology for economic and
  clinical health ({HITECH}) act, title {XIII} of division {A} and title {IV}
  of division {B} of the {American Recovery and Reinvestment Act} of 2009}
  (\bibinfo{year}{2009}).
\newblock
  \urlprefix\url{https://www.hhs.gov/hipaa/for-professionals/special-topics/hitech-act-enforcement-interim-final-rule/index.html}.
\newblock \bibinfo{note}{Public Law 111-5, 123 Stat. 226}.

\bibitem{shaw1998use}
\bibinfo{author}{Shaw, L.~J.} \emph{et~al.}
\newblock \bibinfo{title}{Use of a prognostic treadmill score in identifying
  diagnostic coronary disease subgroups}.
\newblock \emph{\bibinfo{journal}{Circulation}} \textbf{\bibinfo{volume}{98}},
  \bibinfo{pages}{1622--1630} (\bibinfo{year}{1998}).

\bibitem{pylypchuk2018cardiovascular}
\bibinfo{author}{Pylypchuk, R.} \emph{et~al.}
\newblock \bibinfo{title}{Cardiovascular disease risk prediction equations in
  400 000 primary care patients in new zealand: a derivation and validation
  study}.
\newblock \emph{\bibinfo{journal}{The Lancet}} \textbf{\bibinfo{volume}{391}},
  \bibinfo{pages}{1897--1907} (\bibinfo{year}{2018}).

\bibitem{wallisch2019external}
\bibinfo{author}{Wallisch, C.} \emph{et~al.}
\newblock \bibinfo{title}{External validation of two framingham cardiovascular
  risk equations and the pooled cohort equations: a nationwide registry
  analysis}.
\newblock \emph{\bibinfo{journal}{International journal of cardiology}}
  \textbf{\bibinfo{volume}{283}}, \bibinfo{pages}{165--170}
  (\bibinfo{year}{2019}).

\bibitem{hua2017validation}
\bibinfo{author}{Hua, X.} \emph{et~al.}
\newblock \bibinfo{title}{Validation and recalibration of the framingham
  cardiovascular disease risk models in an australian indigenous cohort}.
\newblock \emph{\bibinfo{journal}{European journal of preventive cardiology}}
  \textbf{\bibinfo{volume}{24}}, \bibinfo{pages}{1660--1669}
  (\bibinfo{year}{2017}).

\bibitem{zhou2025prevent}
\bibinfo{author}{Zhou, H.} \emph{et~al.}
\newblock \bibinfo{title}{Evaluation and comparison of the {PREVENT} and pooled
  cohort equations for 10-year atherosclerotic cardiovascular risk prediction}.
\newblock \emph{\bibinfo{journal}{Journal of the American Heart Association}}
  \textbf{\bibinfo{volume}{14}}, \bibinfo{pages}{e039454}
  (\bibinfo{year}{2025}).

\bibitem{cho2025prevent}
\bibinfo{author}{Cho, S. M.~J.} \emph{et~al.}
\newblock \bibinfo{title}{{AHA PREVENT} equations and cardiovascular disease
  risk in diverse health care populations}.
\newblock \emph{\bibinfo{journal}{Journal of the American College of
  Cardiology}} \textbf{\bibinfo{volume}{86}}, \bibinfo{pages}{181--192}
  (\bibinfo{year}{2025}).

\bibitem{nakanishi2021machine}
\bibinfo{author}{Nakanishi, R.} \emph{et~al.}
\newblock \bibinfo{title}{Machine learning adds to clinical and {CAC}
  assessments in predicting 10-year {CHD} and {CVD} deaths}.
\newblock \emph{\bibinfo{journal}{Cardiovascular Imaging}}
  \textbf{\bibinfo{volume}{14}}, \bibinfo{pages}{615--625}
  (\bibinfo{year}{2021}).

\bibitem{rodriguez2023external}
\bibinfo{author}{Rodriguez-Ariza, C.~D.} \emph{et~al.}
\newblock \bibinfo{title}{External validation of the {ACC/AHA ASCVD} risk score
  in a {Colombian} population cohort}.
\newblock \emph{\bibinfo{journal}{Scientific Reports}}
  \textbf{\bibinfo{volume}{13}}, \bibinfo{pages}{6139} (\bibinfo{year}{2023}).

\bibitem{levy1990lvmass}
\bibinfo{author}{Levy, D.}, \bibinfo{author}{Garrison, R.~J.},
  \bibinfo{author}{Savage, D.~D.}, \bibinfo{author}{Kannel, W.~B.} \&
  \bibinfo{author}{Castelli, W.~P.}
\newblock \bibinfo{title}{Prognostic implications of echocardiographically
  determined left ventricular mass in the framingham heart study}.
\newblock \emph{\bibinfo{journal}{New England Journal of Medicine}}
  \textbf{\bibinfo{volume}{322}}, \bibinfo{pages}{1561--1566}
  (\bibinfo{year}{1990}).
\newblock \urlprefix\url{http://dx.doi.org/10.1056/NEJM199005313222203}.

\bibitem{mancia2023esh}
\bibinfo{author}{Mancia, G.} \emph{et~al.}
\newblock \bibinfo{title}{2023 {ESH} guidelines for the management of arterial
  hypertension the task force for the management of arterial hypertension of
  the {European Society of Hypertension}: Endorsed by the {International
  Society of Hypertension (ISH)} and the {European Renal Association (ERA)}}.
\newblock \emph{\bibinfo{journal}{Journal of Hypertension}}
  \textbf{\bibinfo{volume}{41}}, \bibinfo{pages}{1874--2071}
  (\bibinfo{year}{2023}).
\newblock \urlprefix\url{http://dx.doi.org/10.1097/HJH.0000000000003480}.

\bibitem{mcevoy2024esc}
\bibinfo{author}{McEvoy, J.~W.} \emph{et~al.}
\newblock \bibinfo{title}{2024 {ESC} guidelines for the management of elevated
  blood pressure and hypertension}.
\newblock \emph{\bibinfo{journal}{European Heart Journal}}
  \textbf{\bibinfo{volume}{45}}, \bibinfo{pages}{3912--4018}
  (\bibinfo{year}{2024}).
\newblock \urlprefix\url{http://dx.doi.org/10.1093/eurheartj/ehae178}.

\bibitem{monticone2018aldo}
\bibinfo{author}{Monticone, S.} \emph{et~al.}
\newblock \bibinfo{title}{Cardiovascular events and target organ damage in
  primary aldosteronism compared with essential hypertension: a systematic
  review and meta-analysis}.
\newblock \emph{\bibinfo{journal}{The Lancet Diabetes \& Endocrinology}}
  \textbf{\bibinfo{volume}{6}}, \bibinfo{pages}{41--50} (\bibinfo{year}{2018}).
\newblock \urlprefix\url{http://dx.doi.org/10.1016/S2213-8587(17)30319-4}.

\bibitem{tattersall2015asthma}
\bibinfo{author}{Tattersall, M.~C.} \emph{et~al.}
\newblock \bibinfo{title}{Asthma predicts cardiovascular disease events: The
  multi-ethnic study of atherosclerosis}.
\newblock \emph{\bibinfo{journal}{Arteriosclerosis, Thrombosis, and Vascular
  Biology}} \textbf{\bibinfo{volume}{35}}, \bibinfo{pages}{1520--1525}
  (\bibinfo{year}{2015}).
\newblock \urlprefix\url{http://dx.doi.org/10.1161/ATVBAHA.115.305452}.

\bibitem{iribarren2012asthma}
\bibinfo{author}{Iribarren, C.}, \bibinfo{author}{Tolstykh, I.~V.},
  \bibinfo{author}{Miller, M.~K.}, \bibinfo{author}{Sobel, E.} \&
  \bibinfo{author}{Eisner, M.~D.}
\newblock \bibinfo{title}{Adult asthma and risk of coronary heart disease,
  cerebrovascular disease, and heart failure: A prospective study of 2 matched
  cohorts}.
\newblock \emph{\bibinfo{journal}{American Journal of Epidemiology}}
  \textbf{\bibinfo{volume}{176}}, \bibinfo{pages}{1014--1024}
  (\bibinfo{year}{2012}).
\newblock \urlprefix\url{http://dx.doi.org/10.1093/aje/kws181}.

\bibitem{jiang2025asthma}
\bibinfo{author}{Jiang, Y.} \emph{et~al.}
\newblock \bibinfo{title}{Asthma and the risk of cardiovascular diseases and
  mortality: a meta-analysis of cohort studies}.
\newblock \emph{\bibinfo{journal}{Therapeutic Advances in Respiratory Disease}}
  \textbf{\bibinfo{volume}{19}} (\bibinfo{year}{2025}).
\newblock \urlprefix\url{http://dx.doi.org/10.1177/17534666251333965}.

\bibitem{corrales2015pneumonia}
\bibinfo{author}{Corrales-Medina, V.~F.} \emph{et~al.}
\newblock \bibinfo{title}{Association between hospitalization for pneumonia and
  subsequent risk of cardiovascular disease}.
\newblock \emph{\bibinfo{journal}{JAMA}} \textbf{\bibinfo{volume}{313}},
  \bibinfo{pages}{264} (\bibinfo{year}{2015}).
\newblock \urlprefix\url{http://dx.doi.org/10.1001/jama.2014.18229}.

\bibitem{corrales2013lancet}
\bibinfo{author}{Corrales-Medina, V.~F.}, \bibinfo{author}{Musher, D.~M.},
  \bibinfo{author}{Shachkina, S.} \& \bibinfo{author}{Chirinos, J.~A.}
\newblock \bibinfo{title}{Acute pneumonia and the cardiovascular system}.
\newblock \emph{\bibinfo{journal}{The Lancet}} \textbf{\bibinfo{volume}{381}},
  \bibinfo{pages}{496--505} (\bibinfo{year}{2013}).
\newblock \urlprefix\url{http://dx.doi.org/10.1016/S0140-6736(12)61266-5}.

\bibitem{odutayo2017aki}
\bibinfo{author}{Odutayo, A.} \emph{et~al.}
\newblock \bibinfo{title}{{AKI} and long-term risk for cardiovascular events
  and mortality}.
\newblock \emph{\bibinfo{journal}{Journal of the American Society of
  Nephrology}} \textbf{\bibinfo{volume}{28}}, \bibinfo{pages}{377--387}
  (\bibinfo{year}{2017}).
\newblock \urlprefix\url{http://dx.doi.org/10.1681/ASN.2016010105}.

\bibitem{veltkamp2026aki}
\bibinfo{author}{Veltkamp, D. M.~J.} \emph{et~al.}
\newblock \bibinfo{title}{Long-term risks of major adverse cardiovascular
  events after acute kidney injury: a systematic review and meta-analysis}.
\newblock \emph{\bibinfo{journal}{Clinical Kidney Journal}}
  \textbf{\bibinfo{volume}{19}} (\bibinfo{year}{2026}).
\newblock \urlprefix\url{http://dx.doi.org/10.1093/ckj/sfag145}.

\bibitem{wu2014aki}
\bibinfo{author}{Wu, V.-C.} \emph{et~al.}
\newblock \bibinfo{title}{Long-term risk of coronary events after {AKI}}.
\newblock \emph{\bibinfo{journal}{Journal of the American Society of
  Nephrology}} \textbf{\bibinfo{volume}{25}}, \bibinfo{pages}{595--605}
  (\bibinfo{year}{2014}).
\newblock \urlprefix\url{http://dx.doi.org/10.1681/ASN.2013060610}.

\bibitem{rangaswami2019crs}
\bibinfo{author}{Rangaswami, J.} \emph{et~al.}
\newblock \bibinfo{title}{Cardiorenal syndrome: Classification,
  pathophysiology, diagnosis, and treatment strategies: A scientific statement
  from the american heart association}.
\newblock \emph{\bibinfo{journal}{Circulation}} \textbf{\bibinfo{volume}{139}},
  \bibinfo{pages}{e840--e878} (\bibinfo{year}{2019}).
\newblock \urlprefix\url{http://dx.doi.org/10.1161/CIR.0000000000000664}.

\bibitem{whitman2017alcohol}
\bibinfo{author}{Whitman, I.~R.} \emph{et~al.}
\newblock \bibinfo{title}{Alcohol abuse and cardiac disease}.
\newblock \emph{\bibinfo{journal}{Journal of the American College of
  Cardiology}} \textbf{\bibinfo{volume}{69}}, \bibinfo{pages}{13--24}
  (\bibinfo{year}{2017}).
\newblock \urlprefix\url{http://dx.doi.org/10.1016/j.jacc.2016.10.048}.

\bibitem{piano2017alcohol}
\bibinfo{author}{Piano, M.~R.}
\newblock \bibinfo{title}{Alcohol's effects on the cardiovascular system}.
\newblock \emph{\bibinfo{journal}{Alcohol Research: Current Reviews}}
  \textbf{\bibinfo{volume}{38}}, \bibinfo{pages}{219--241}
  (\bibinfo{year}{2017}).
\newblock \urlprefix\url{http://dx.doi.org/10.35946/arcr.v38.2.06}.

\bibitem{vistisen2016steno}
\bibinfo{author}{Vistisen, D.} \emph{et~al.}
\newblock \bibinfo{title}{Prediction of first cardiovascular disease event in
  type 1 diabetes mellitus: The steno type 1 risk engine}.
\newblock \emph{\bibinfo{journal}{Circulation}} \textbf{\bibinfo{volume}{133}},
  \bibinfo{pages}{1058--1066} (\bibinfo{year}{2016}).
\newblock \urlprefix\url{http://dx.doi.org/10.1161/CIRCULATIONAHA.115.018844}.

\bibitem{iribarren2004_asthma_chd}
\bibinfo{author}{Iribarren, C.}, \bibinfo{author}{Tolstykh, I.~V.} \&
  \bibinfo{author}{Eisner, M.~D.}
\newblock \bibinfo{title}{Are patients with asthma at increased risk of
  coronary heart disease?}
\newblock \emph{\bibinfo{journal}{International Journal of Epidemiology}}
  \textbf{\bibinfo{volume}{33}}, \bibinfo{pages}{743--748}
  (\bibinfo{year}{2004}).

\bibitem{pitsavos2006diet}
\bibinfo{author}{Pitsavos, C.}, \bibinfo{author}{Panagiotakos, D.},
  \bibinfo{author}{Weinem, M.} \& \bibinfo{author}{Stefanadis, C.}
\newblock \bibinfo{title}{Diet, exercise and the metabolic syndrome}.
\newblock \emph{\bibinfo{journal}{The Review of Diabetic Studies}}
  \textbf{\bibinfo{volume}{3}}, \bibinfo{pages}{118} (\bibinfo{year}{2006}).

\bibitem{semmler2021diet}
\bibinfo{author}{Semmler, G.}, \bibinfo{author}{Datz, C.},
  \bibinfo{author}{Reiberger, T.} \& \bibinfo{author}{Trauner, M.}
\newblock \bibinfo{title}{Diet and exercise in {NAFLD/NASH}: beyond the
  obvious}.
\newblock \emph{\bibinfo{journal}{Liver International}}
  \textbf{\bibinfo{volume}{41}}, \bibinfo{pages}{2249--2268}
  (\bibinfo{year}{2021}).

\bibitem{katzman2018deepsurv}
\bibinfo{author}{Katzman, J.~L.} \emph{et~al.}
\newblock \bibinfo{title}{Deepsurv: personalized treatment recommender system
  using a cox proportional hazards deep neural network}.
\newblock \emph{\bibinfo{journal}{BMC medical research methodology}}
  \textbf{\bibinfo{volume}{18}}, \bibinfo{pages}{1--12} (\bibinfo{year}{2018}).

\bibitem{juutilainen2004gender}
\bibinfo{author}{Juutilainen, A.} \emph{et~al.}
\newblock \bibinfo{title}{Gender difference in the impact of type 2 diabetes on
  coronary heart disease risk}.
\newblock \emph{\bibinfo{journal}{Diabetes care}}
  \textbf{\bibinfo{volume}{27}}, \bibinfo{pages}{2898--2904}
  (\bibinfo{year}{2004}).

\bibitem{haider2020effective}
\bibinfo{author}{Haider, H.}, \bibinfo{author}{Hoehn, B.},
  \bibinfo{author}{Davis, S.} \& \bibinfo{author}{Greiner, R.}
\newblock \bibinfo{title}{Effective ways to build and evaluate individual
  survival distributions}.
\newblock \emph{\bibinfo{journal}{Journal of Machine Learning Research}}
  \textbf{\bibinfo{volume}{21}}, \bibinfo{pages}{1--63} (\bibinfo{year}{2020}).

\bibitem{goldstein2020x}
\bibinfo{author}{Goldstein, M.}, \bibinfo{author}{Han, X.},
  \bibinfo{author}{Puli, A.}, \bibinfo{author}{Perotte, A.} \&
  \bibinfo{author}{Ranganath, R.}
\newblock \bibinfo{title}{X-cal: Explicit calibration for survival analysis}.
\newblock \emph{\bibinfo{journal}{Advances in neural information processing
  systems}} \textbf{\bibinfo{volume}{33}}, \bibinfo{pages}{18296--18307}
  (\bibinfo{year}{2020}).

\bibitem{han2021inverse}
\bibinfo{author}{Han, X.} \emph{et~al.}
\newblock \bibinfo{title}{Inverse-weighted survival games}.
\newblock \emph{\bibinfo{journal}{Advances in neural information processing
  systems}} \textbf{\bibinfo{volume}{34}}, \bibinfo{pages}{2160--2172}
  (\bibinfo{year}{2021}).

\bibitem{hu2024development}
\bibinfo{author}{Hu, Y.} \emph{et~al.}
\newblock \bibinfo{title}{Development and external validation of a dynamic risk
  score for early prediction of cardiogenic shock in cardiac intensive care
  units using machine learning}.
\newblock \emph{\bibinfo{journal}{European Heart Journal: Acute Cardiovascular
  Care}} \bibinfo{pages}{zuae037} (\bibinfo{year}{2024}).

\bibitem{youssef2023external}
\bibinfo{author}{Youssef, A.} \emph{et~al.}
\newblock \bibinfo{title}{External validation of {AI} models in health should
  be replaced with recurring local validation}.
\newblock \emph{\bibinfo{journal}{Nature Medicine}}
  \textbf{\bibinfo{volume}{29}}, \bibinfo{pages}{2686--2687}
  (\bibinfo{year}{2023}).

\bibitem{stang_advancing_2010}
\bibinfo{author}{Stang, P.~E.} \emph{et~al.}
\newblock \bibinfo{title}{Advancing the science for active surveillance:
  Rationale and design for the observational medical outcomes partnership}.
\newblock \emph{\bibinfo{journal}{Annals of Internal Medicine}}
  \textbf{\bibinfo{volume}{153}}, \bibinfo{pages}{600--606}
  (\bibinfo{year}{2010}).
\newblock
  \urlprefix\url{https://www.acpjournals.org/doi/full/10.7326/0003-4819-153-9-201011020-00010}.

\bibitem{phelan2017illustrating}
\bibinfo{author}{Phelan, M.}, \bibinfo{author}{Bhavsar, N.~A.} \&
  \bibinfo{author}{Goldstein, B.~A.}
\newblock \bibinfo{title}{Illustrating informed presence bias in electronic
  health records data: how patient interactions with a health system can impact
  inference}.
\newblock \emph{\bibinfo{journal}{EGEMs}} \textbf{\bibinfo{volume}{5}},
  \bibinfo{pages}{22} (\bibinfo{year}{2017}).

\bibitem{ramachandranpillai2024fairness}
\bibinfo{author}{Ramachandranpillai, R.}, \bibinfo{author}{Sampath, K.},
  \bibinfo{author}{Mohammad, A.} \& \bibinfo{author}{Alikhani, M.}
\newblock \bibinfo{title}{Fairness at every intersection: Uncovering and
  mitigating intersectional biases in multimodal clinical predictions}.
\newblock \emph{\bibinfo{journal}{arXiv preprint arXiv:2412.00606}}
  (\bibinfo{year}{2024}).

\bibitem{van2024algorithms}
\bibinfo{author}{van Amsterdam, W.~A.}, \bibinfo{author}{de~Jong, P.~A.},
  \bibinfo{author}{Verhoeff, J.~J.}, \bibinfo{author}{Leiner, T.} \&
  \bibinfo{author}{Ranganath, R.}
\newblock \bibinfo{title}{From algorithms to action: improving patient care
  requires causality}.
\newblock \emph{\bibinfo{journal}{BMC Medical Informatics and Decision Making}}
  \textbf{\bibinfo{volume}{24}}, \bibinfo{pages}{111} (\bibinfo{year}{2024}).

\bibitem{joshi2025ai}
\bibinfo{author}{Joshi, S.} \emph{et~al.}
\newblock \bibinfo{title}{{AI} as an intervention: improving clinical outcomes
  relies on a causal approach to {AI} development and validation}.
\newblock \emph{\bibinfo{journal}{Journal of the American Medical Informatics
  Association}} \bibinfo{pages}{ocae301} (\bibinfo{year}{2025}).

\bibitem{wald2025time}
\bibinfo{author}{Wald, Y.}, \bibinfo{author}{Goldstein, M.},
  \bibinfo{author}{Efroni, Y.}, \bibinfo{author}{van Amsterdam, W.~A.} \&
  \bibinfo{author}{Ranganath, R.}
\newblock \bibinfo{title}{Time after time: Deep-q effect estimation for
  interventions on when and what to do}.
\newblock \emph{\bibinfo{journal}{arXiv preprint arXiv:2503.15890}}
  (\bibinfo{year}{2025}).

\bibitem{nydiv}
\bibinfo{author}{{Office of the New York State Comptroller}}.
\newblock \bibinfo{title}{{NYC}'s shifting population: The latest statistics}
  (\bibinfo{year}{2023}).
\newblock
  \urlprefix\url{https://www.osc.ny.gov/files/reports/osdc/pdf/report-15-2024.pdf}.

\bibitem{gorenoi2015overview}
\bibinfo{author}{Gorenoi, V.} \& \bibinfo{author}{Hagen, A.}
\newblock \bibinfo{title}{Overview of risk-estimation tools for primary
  prevention of cardiovascular diseases in european populations}.
\newblock \emph{\bibinfo{journal}{Central European journal of public health}}
  \textbf{\bibinfo{volume}{23}}, \bibinfo{pages}{91} (\bibinfo{year}{2015}).

\bibitem{lin2018nontraditional}
\bibinfo{author}{Lin, J.~S.} \emph{et~al.}
\newblock \bibinfo{title}{Nontraditional risk factors in cardiovascular disease
  risk assessment: A systematic evidence report for the {US} preventive
  services task force}.
\newblock \bibinfo{type}{Tech. Rep.}, \bibinfo{institution}{Agency for
  Healthcare Research and Quality (US)} (\bibinfo{year}{2018}).

\bibitem{curry2018screening}
\bibinfo{author}{Curry, S.~J.} \emph{et~al.}
\newblock \bibinfo{title}{Screening for cardiovascular disease risk with
  electrocardiography: {US} preventive services task force recommendation
  statement}.
\newblock \emph{\bibinfo{journal}{JAMA}} \textbf{\bibinfo{volume}{319}},
  \bibinfo{pages}{2308--2314} (\bibinfo{year}{2018}).

\bibitem{kannel1983manifestations}
\bibinfo{author}{Kannel, W.~B.}, \bibinfo{author}{Wolf, P.~A.} \&
  \bibinfo{author}{Verter, J.}
\newblock \bibinfo{title}{Manifestations of coronary disease predisposing to
  stroke: the {Framingham} study}.
\newblock \emph{\bibinfo{journal}{JAMA}} \textbf{\bibinfo{volume}{250}},
  \bibinfo{pages}{2942--2946} (\bibinfo{year}{1983}).

\bibitem{fox2001coronary}
\bibinfo{author}{Fox, K.} \emph{et~al.}
\newblock \bibinfo{title}{Coronary artery disease as the cause of incident
  heart failure in the population}.
\newblock \emph{\bibinfo{journal}{European heart journal}}
  \textbf{\bibinfo{volume}{22}}, \bibinfo{pages}{228--236}
  (\bibinfo{year}{2001}).

\bibitem{kannel1984unrecognized}
\bibinfo{author}{Kannel, W.~B.} \& \bibinfo{author}{Abbott, R.~D.}
\newblock \bibinfo{title}{Incidence and prognosis of unrecognized myocardial
  infarction: An update on the {Framingham} study}.
\newblock \emph{\bibinfo{journal}{New England Journal of Medicine}}
  \textbf{\bibinfo{volume}{311}}, \bibinfo{pages}{1144--1147}
  (\bibinfo{year}{1984}).
\newblock \urlprefix\url{http://dx.doi.org/10.1056/NEJM198411013111802}.

\bibitem{zhang2016silentmi}
\bibinfo{author}{Zhang, Z.-M.} \emph{et~al.}
\newblock \bibinfo{title}{Race and sex differences in the incidence and
  prognostic significance of silent myocardial infarction in the
  {Atherosclerosis Risk in Communities (ARIC)} study}.
\newblock \emph{\bibinfo{journal}{Circulation}} \textbf{\bibinfo{volume}{133}},
  \bibinfo{pages}{2141--2148} (\bibinfo{year}{2016}).
\newblock \urlprefix\url{http://dx.doi.org/10.1161/CIRCULATIONAHA.115.021177}.

\bibitem{lin2018outofsystem}
\bibinfo{author}{Lin, K.~J.} \emph{et~al.}
\newblock \bibinfo{title}{Out-of-system care and recording of patient
  characteristics critical for comparative effectiveness research}.
\newblock \emph{\bibinfo{journal}{Epidemiology}} \textbf{\bibinfo{volume}{29}},
  \bibinfo{pages}{356--363} (\bibinfo{year}{2018}).
\newblock \urlprefix\url{http://dx.doi.org/10.1097/EDE.0000000000000794}.

\bibitem{guo2025cardiovascular}
\bibinfo{author}{Guo, J.~W.} \emph{et~al.}
\newblock \bibinfo{title}{Cardiovascular health changes in young adults and
  risk of later-life cardiovascular disease}.
\newblock \emph{\bibinfo{journal}{JAMA Network Open}}
  \textbf{\bibinfo{volume}{8}}, \bibinfo{pages}{e2535573}
  (\bibinfo{year}{2025}).

\bibitem{yu2011learning}
\bibinfo{author}{Yu, C.-N.}, \bibinfo{author}{Greiner, R.},
  \bibinfo{author}{Lin, H.-C.} \& \bibinfo{author}{Baracos, V.}
\newblock \bibinfo{title}{Learning patient-specific cancer survival
  distributions as a sequence of dependent regressors}.
\newblock \emph{\bibinfo{journal}{Advances in neural information processing
  systems}} \textbf{\bibinfo{volume}{24}} (\bibinfo{year}{2011}).

\bibitem{uno2011c}
\bibinfo{author}{Uno, H.}, \bibinfo{author}{Cai, T.}, \bibinfo{author}{Pencina,
  M.~J.}, \bibinfo{author}{D'Agostino, R.~B.} \& \bibinfo{author}{Wei, L.-J.}
\newblock \bibinfo{title}{On the c-statistics for evaluating overall adequacy
  of risk prediction procedures with censored survival data}.
\newblock \emph{\bibinfo{journal}{Statistics in medicine}}
  \textbf{\bibinfo{volume}{30}}, \bibinfo{pages}{1105--1117}
  (\bibinfo{year}{2011}).

\bibitem{shaikovski2025prism2}
\bibinfo{author}{Shaikovski, G.} \emph{et~al.}
\newblock \bibinfo{title}{{PRISM2}: Unlocking multi-modal general pathology
  {AI} with clinical dialogue}.
\newblock \emph{\bibinfo{journal}{arXiv preprint arXiv:2506.13063}}
  (\bibinfo{year}{2025}).

\bibitem{steinberg2023motor}
\bibinfo{author}{Steinberg, E.}, \bibinfo{author}{Fries, J.},
  \bibinfo{author}{Xu, Y.} \& \bibinfo{author}{Shah, N.}
\newblock \bibinfo{title}{Motor: A time-to-event foundation model for
  structured medical records}.
\newblock \emph{\bibinfo{journal}{arXiv preprint arXiv:2301.03150}}
  (\bibinfo{year}{2023}).

\bibitem{huo2024time}
\bibinfo{author}{Huo, Z.} \emph{et~al.}
\newblock \bibinfo{title}{Time-to-event pretraining for {3D} medical imaging}.
\newblock \emph{\bibinfo{journal}{arXiv preprint arXiv:2411.09361}}
  (\bibinfo{year}{2024}).

\bibitem{ding2025multimodal}
\bibinfo{author}{Ding, T.} \emph{et~al.}
\newblock \bibinfo{title}{A multimodal whole-slide foundation model for
  pathology}.
\newblock \emph{\bibinfo{journal}{Nature Medicine}} \bibinfo{pages}{1--13}
  (\bibinfo{year}{2025}).

\bibitem{jaeger2022predicted}
\bibinfo{author}{Jaeger, B.~C.} \emph{et~al.}
\newblock \bibinfo{title}{Predicted cardiovascular risk for united states
  adults with diabetes, chronic kidney disease, and at least 65 years of age}.
\newblock \emph{\bibinfo{journal}{Journal of hypertension}}
  \textbf{\bibinfo{volume}{40}}, \bibinfo{pages}{94--101}
  (\bibinfo{year}{2022}).

\bibitem{jethani2021have}
\bibinfo{author}{Jethani, N.}, \bibinfo{author}{Sudarshan, M.},
  \bibinfo{author}{Aphinyanaphongs, Y.} \& \bibinfo{author}{Ranganath, R.}
\newblock \emph{\bibinfo{title}{Have we learned to explain?: How
  interpretability methods can learn to encode predictions in their
  interpretations.}}
\newblock \emph{\bibinfo{booktitle}{International Conference on Artificial
  Intelligence and Statistics}}, \bibinfo{pages}{1459--1467}
  (\bibinfo{organization}{PMLR}, \bibinfo{year}{2021}).

\bibitem{puli2024explanations}
\bibinfo{author}{Puli, A.}, \bibinfo{author}{Nguyen, N.} \&
  \bibinfo{author}{Ranganath, R.}
\newblock \bibinfo{title}{Explanations that reveal all through the definition
  of encoding}.
\newblock \emph{\bibinfo{journal}{Advances in Neural Information Processing
  Systems}} \textbf{\bibinfo{volume}{37}}, \bibinfo{pages}{99965--100006}
  (\bibinfo{year}{2024}).

\bibitem{brown2013data}
\bibinfo{author}{Brown, J.~S.}, \bibinfo{author}{Kahn, M.} \&
  \bibinfo{author}{Toh, S.}
\newblock \bibinfo{title}{Data quality assessment for comparative effectiveness
  research in distributed data networks}.
\newblock \emph{\bibinfo{journal}{Medical care}} \textbf{\bibinfo{volume}{51}},
  \bibinfo{pages}{S22--S29} (\bibinfo{year}{2013}).

\bibitem{weiskopf2013methods}
\bibinfo{author}{Weiskopf, N.~G.} \& \bibinfo{author}{Weng, C.}
\newblock \bibinfo{title}{Methods and dimensions of electronic health record
  data quality assessment: enabling reuse for clinical research}.
\newblock \emph{\bibinfo{journal}{Journal of the American Medical Informatics
  Association}} \textbf{\bibinfo{volume}{20}}, \bibinfo{pages}{144--151}
  (\bibinfo{year}{2013}).

\bibitem{kahn2016harmonized}
\bibinfo{author}{Kahn, M.~G.} \emph{et~al.}
\newblock \bibinfo{title}{A harmonized data quality assessment terminology and
  framework for the secondary use of electronic health record data}.
\newblock \emph{\bibinfo{journal}{EGEMs}} \textbf{\bibinfo{volume}{4}}
  (\bibinfo{year}{2016}).

\bibitem{estiri2019clustering}
\bibinfo{author}{Estiri, H.}, \bibinfo{author}{Klann, J.~G.} \&
  \bibinfo{author}{Murphy, S.~N.}
\newblock \bibinfo{title}{A clustering approach for detecting implausible
  observation values in electronic health records data}.
\newblock \emph{\bibinfo{journal}{BMC medical informatics and decision making}}
  \textbf{\bibinfo{volume}{19}}, \bibinfo{pages}{1--16} (\bibinfo{year}{2019}).

\bibitem{andersen2012statistical}
\bibinfo{author}{Andersen, P.~K.}, \bibinfo{author}{Borgan, O.},
  \bibinfo{author}{Gill, R.~D.} \& \bibinfo{author}{Keiding, N.}
\newblock \emph{\bibinfo{title}{Statistical models based on counting
  processes}}  (\bibinfo{publisher}{Springer Science \& Business Media},
  \bibinfo{year}{2012}).

\bibitem{lloyd2010cardiovascular}
\bibinfo{author}{Lloyd-Jones, D.~M.}
\newblock \bibinfo{title}{Cardiovascular risk prediction: basic concepts,
  current status, and future directions}.
\newblock \emph{\bibinfo{journal}{Circulation}} \textbf{\bibinfo{volume}{121}},
  \bibinfo{pages}{1768--1777} (\bibinfo{year}{2010}).

\bibitem{gerds2006consistent}
\bibinfo{author}{Gerds, T.~A.} \& \bibinfo{author}{Schumacher, M.}
\newblock \bibinfo{title}{Consistent estimation of the expected brier score in
  general survival models with right-censored event times}.
\newblock \emph{\bibinfo{journal}{Biometrical Journal}}
  \textbf{\bibinfo{volume}{48}}, \bibinfo{pages}{1029--1040}
  (\bibinfo{year}{2006}).

\bibitem{van2022validation}
\bibinfo{author}{Van~Geloven, N.} \emph{et~al.}
\newblock \bibinfo{title}{Validation of prediction models in the presence of
  competing risks: a guide through modern methods}.
\newblock \emph{\bibinfo{journal}{BMJ}} \textbf{\bibinfo{volume}{377}}
  (\bibinfo{year}{2022}).

\bibitem{robins1993information}
\bibinfo{author}{Robins, J.~M.} \emph{et~al.}
\newblock \emph{\bibinfo{title}{Information recovery and bias adjustment in
  proportional hazards regression analysis of randomized trials using surrogate
  markers}}.
\newblock \emph{\bibinfo{booktitle}{Proceedings of the Biopharmaceutical
  Section, American Statistical Association}}, Vol.~\bibinfo{volume}{24},
  \bibinfo{pages}{3} (\bibinfo{organization}{San Francisco, CA},
  \bibinfo{year}{1993}).

\bibitem{dong2020inverse}
\bibinfo{author}{Dong, G.} \emph{et~al.}
\newblock \bibinfo{title}{The inverse-probability-of-censoring weighting
  ({IPCW}) adjusted win ratio statistic: An unbiased estimator in the presence
  of independent censoring}.
\newblock \emph{\bibinfo{journal}{Journal of biopharmaceutical statistics}}
  \textbf{\bibinfo{volume}{30}}, \bibinfo{pages}{882--899}
  (\bibinfo{year}{2020}).

\end{thebibliography}

\newpage
\begin{appendices}
\part{Appendix}
\section{Additional Figures and Tables \label{appsec:additional_results}}

\subsection{\codet{} vs. PREVENT on subpopulations}

\begin{table}[ht]
\centering
\begin{tabular}{l|cc|cc}
\toprule
Subpopulation & \codet{} & PREVENT & \codet{} & PREVENT \\
 & @CUIMC & @CUIMC & @NYULH & @NYULH \\
\midrule
Asian (F) & \todaychange{98} & \todaychange{94} (\todaychange{89.3}, \todaychange{100.0}) & \todaychange{82} & \todaychange{78} (\todaychange{74.0}, \todaychange{82.6}) \\
Asian (M) & \todaychange{78} & \todaychange{76} (\todaychange{63.6}, \todaychange{96.0}) & \todaychange{85} & \todaychange{80} (\todaychange{75.0}, \todaychange{84.8}) \\
Black (F) & \todaychange{87} & \todaychange{80} (\todaychange{75.9}, \todaychange{84.9}) & \todaychange{77} & \todaychange{72} (\todaychange{68.8}, \todaychange{75.8}) \\
Black (M) & \todaychange{83} & \todaychange{74} (\todaychange{69.0}, \todaychange{79.5}) & \todaychange{79} & \todaychange{74} (\todaychange{71.2}, \todaychange{78.3}) \\
White (F) & \todaychange{85} & \todaychange{82} (\todaychange{79.0}, \todaychange{84.7}) & \todaychange{81} & \todaychange{79} (\todaychange{77.4}, \todaychange{80.3}) \\
White (M) & \todaychange{81} & \todaychange{76} (\todaychange{72.2}, \todaychange{78.0}) & \todaychange{78} & \todaychange{76} (\todaychange{74.5}, \todaychange{76.8}) \\
Hispanic (F) & \todaychange{88} & \todaychange{85} (\todaychange{83.0}, \todaychange{88.9}) & \todaychange{76} & \todaychange{73} (\todaychange{62.4}, \todaychange{81.4}) \\
Hispanic (M) & \todaychange{85} & \todaychange{82} (\todaychange{79.1}, \todaychange{84.2}) & \todaychange{81} & \todaychange{79} (\todaychange{71.3}, \todaychange{87.0}) \\
Non-Hispanic (F) & \todaychange{87} & \todaychange{81} (\todaychange{77.7}, \todaychange{82.8}) & \todaychange{79} & \todaychange{77} (\todaychange{74.7}, \todaychange{79.1}) \\
Non-Hispanic (M) & \todaychange{81} & \todaychange{75} (\todaychange{72.7}, \todaychange{78.0}) & \todaychange{79} & \todaychange{75} (\todaychange{73.4}, \todaychange{77.7}) \\
\bottomrule
\end{tabular}
\caption{\todaychange{Concordance values and intervals are expressed as percentages.} \codet{} achieves good (\todaychange{$>75\%$}) concordance in all 20 subpopulations and excellent (\todaychange{$\geq 80\%$}) in 13. It outperforms PREVENT (lies above PREVENT's confidence interval) in 13 subpopulations and matches it (lies within the interval) in the other 7.}
\label{tab:subpop_codet_prevent}
\end{table}

\begin{table}[ht]
\centering
\small
\begin{tabular}{l|cc|cc}
\toprule
Subpopulation & \codet{} & PREVENT & \codet{} & PREVENT \\
 & @CUIMC & @CUIMC & @NYULH & @NYULH \\
\midrule
Asian (F) & - & - (-, -) & \todaychange{84} & \todaychange{81} (\todaychange{73.3}, \todaychange{86.9}) \\
Asian (M) & - & - (-, -) & \todaychange{87} & \todaychange{81} (\todaychange{75.0}, \todaychange{87.5}) \\
Black (F) & \todaychange{83} & \todaychange{78} (\todaychange{71.4}, \todaychange{85.0}) & \todaychange{71} & \todaychange{69} (\todaychange{63.1}, \todaychange{75.5}) \\
Black (M) & \todaychange{78} & \todaychange{67} (\todaychange{57.9}, \todaychange{73.2}) & \todaychange{73} & \todaychange{73} (\todaychange{67.3}, \todaychange{78.4}) \\
White (F) & \todaychange{85} & \todaychange{81} (\todaychange{78.8}, \todaychange{85.0}) & \todaychange{80} & \todaychange{78} (\todaychange{75.9}, \todaychange{80.3}) \\
White (M) & \todaychange{77} & \todaychange{72} (\todaychange{66.8}, \todaychange{78.4}) & \todaychange{77} & \todaychange{76} (\todaychange{73.4}, \todaychange{77.7}) \\
Hispanic (F) & \todaychange{89} & \todaychange{87} (\todaychange{83.3}, \todaychange{90.0}) & \todaychange{77} & \todaychange{76} (\todaychange{66.7}, \todaychange{84.6}) \\
Hispanic (M) & \todaychange{77} & \todaychange{76} (\todaychange{72.0}, \todaychange{80.1}) & \todaychange{83} & \todaychange{84} (\todaychange{78.5}, \todaychange{93.3}) \\
Non-Hispanic (F) & \todaychange{85} & \todaychange{80} (\todaychange{76.2}, \todaychange{84.0}) & \todaychange{80} & \todaychange{80} (\todaychange{76.8}, \todaychange{82.7}) \\
Non-Hispanic (M) & \todaychange{73} & \todaychange{68} (\todaychange{62.0}, \todaychange{73.5}) & \todaychange{78} & \todaychange{77} (\todaychange{73.6}, \todaychange{80.1}) \\
\bottomrule
\end{tabular}
\caption{\todaychange{Concordance values and intervals are expressed as percentages.} \textsc{Codet} censoring-adjusted (IPCW) concordance at 60 months by subpopulation when time-to-CHD is above 1 year. \Codet{} matches or outperforms PREVENT in all 18 subpopulations where PREVENT's interval is estimable (outperforming in 2). Concordance is omitted for Asian men and women at CUIMC: with so few events each beyond 1 year, some bootstrap samples contain no comparable pairs.}
\label{tab:subpop_codet_above1year}
\end{table}
\Cref{tab:subpop_codet_above1year} shows \codet{'s} concordance on various subpopulations given that time-to-CHD is more than a year.
Concordance is good (\todaychange{$>75\%$}) in 15 of the 18 reported subpopulations and excellent (\todaychange{$\geq 80\%$}) in 9, and \codet{} matches (lies within PREVENT's confidence interval) or outperforms PREVENT in every subpopulation where PREVENT's interval is estimable.
We omit the Asian subpopulations at CUIMC because there were so few events beyond 1 year that some bootstrap resamples contained no comparable pairs.

\subsection{Feature inclusion curve for the most informative conditions}\label{appsec:interp}
\begin{figure}[ht]
    \centering
    \includegraphics[width=0.8\linewidth]{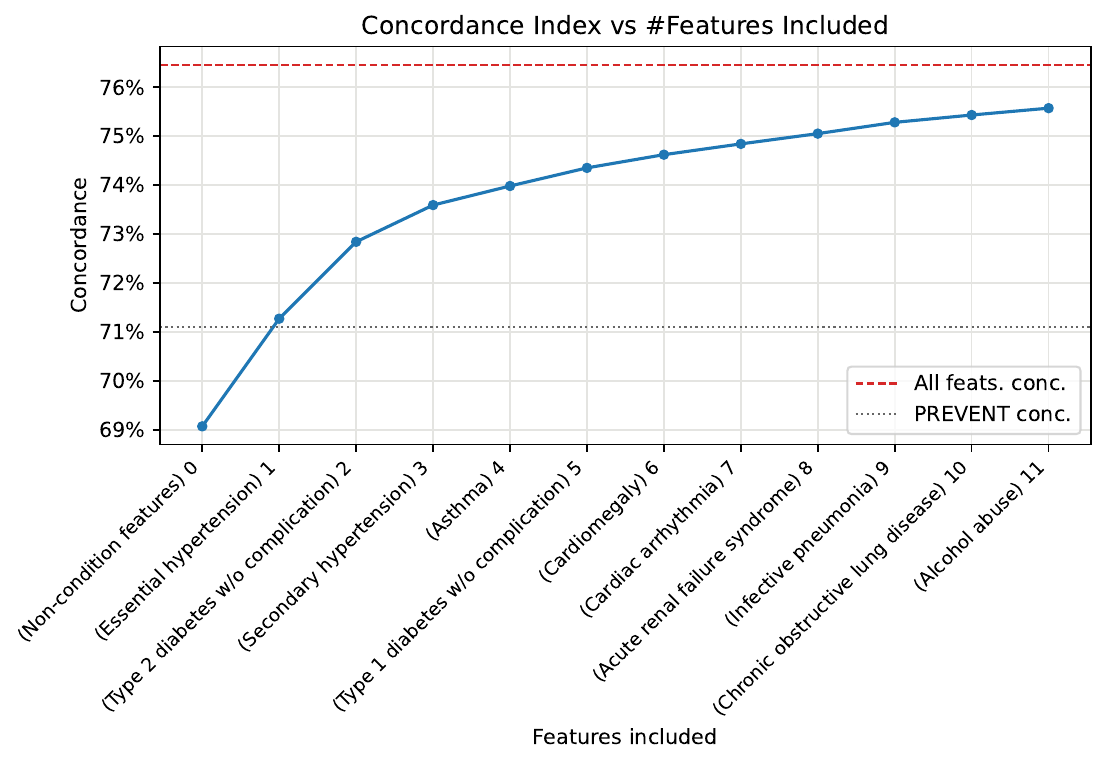}
    \caption{\small\diff{Inclusion curve showing the increase in test concordance achieved by including the eleven most informative conditions one by one, in the order that greedy selection adds them; each tick reports the condition added at that step. The dashed line marks the concordance achieved using all conditions, and the dotted line PREVENT's concordance on the same population. Non-condition features are indicators of demographics and smoking status.}}
    \label{fig:incl}
\end{figure}

\diff{
With the \codet{} model trained on subsets of conditions, demographics, and smoking indicators, \cref{fig:incl} shows how concordance evolves as the condition features from~\cref{tab:interp_top10} are included one by one, in the order that greedy selection adds them.
On the population filtered to patients with uncertain risk as defined in \cref{sec:impfeats}, the eleven conditions together yield a concordance that matches the concordance using all conditions (\todaychange{$76\%$}) \todaychange{to the nearest percentage point}, against the \todaychange{$69.1\%$} attained using no conditions at all; PREVENT achieves \todaychange{$71\%$} on the same population.
}

\begin{table}[ht]
\centering
\begin{tabular}{l|c|c}
\toprule
Model
                &  CUIMC 
                &  NYULH
                            \\ \midrule
\Codet{} & \todaychange{87} (\todaychange{86.3}, \todaychange{88.1}) & \todaychange{81} (\todaychange{79.8}, \todaychange{81.2}) \\
\Codet{-}NYULH & \todaychange{84} (\todaychange{82.6}, \todaychange{84.7}) & \todaychange{83} (\todaychange{82.3}, \todaychange{83.7}) \\
PREVENT & \todaychange{81} (\todaychange{79.6}, \todaychange{81.8}) & \todaychange{78} (\todaychange{76.5}, \todaychange{78.1}) \\
 \bottomrule
\end{tabular}	
    \caption{\todaychange{Concordance values and intervals are expressed as percentages.} Concordance of \codet{}'s 10-year CHD risk compared to PREVENT at both institutions. \Codet{} outperforms PREVENT at both institutions, by $6$ points at CUIMC and $3$ at NYULH.}
\label{tab:conc-10-year}
\end{table}
\subsection{Ten-year CHD risk}\label{appsec:tenyear}
\Cref{tab:conc-10-year} reports the concordance of both \codet{} models at a $10$-year horizon, at the internal and the external institution.
Every concordance is excellent (\todaychange{$\geq 80\%$}), and both models outperform PREVENT at both institutions.

\section{Replication at NYULH: the \codet{-}NYULH score}\label{appsec:replication}

This section collects every CHD result for \codet{-}NYULH, the score obtained by repeating the entire study with NYULH as the training institution and CUIMC as the external one.

\subsection{Discrimination and calibration}\label{appsec:replication_main}
\Cref{tab:main_concordance_results_full_replication} shows that \codet{-}NYULH achieves excellent concordance, is well-calibrated, and excels at Brier score.

\subsection{Time-to-CHD above one year}\label{appsec:replication_above1year}

\Cref{tab:main_concordance_results_hardchd_above1year+replication} reports \codet{-}NYULH's discrimination and calibration in the population whose time-to-CHD is more than a year away, the counterpart of \cref{tab:main_concordance_results_full_replication}, showing that \codet{-}NYULH maintains good to excellent concordance.
\Cref{tab:subpop_codetnyulh_above1year} breaks the same population down by subpopulation and shows that \codet{-}NYULH matches (lies within PREVENT's confidence interval) or outperforms PREVENT in every subpopulation where PREVENT's interval is estimable.

\subsection{Subpopulations}\label{appsec:replication_subpop}
\begin{figure}[t]
\centering
\includegraphics[width=0.5\textwidth,trim={0 0 0 0},clip]{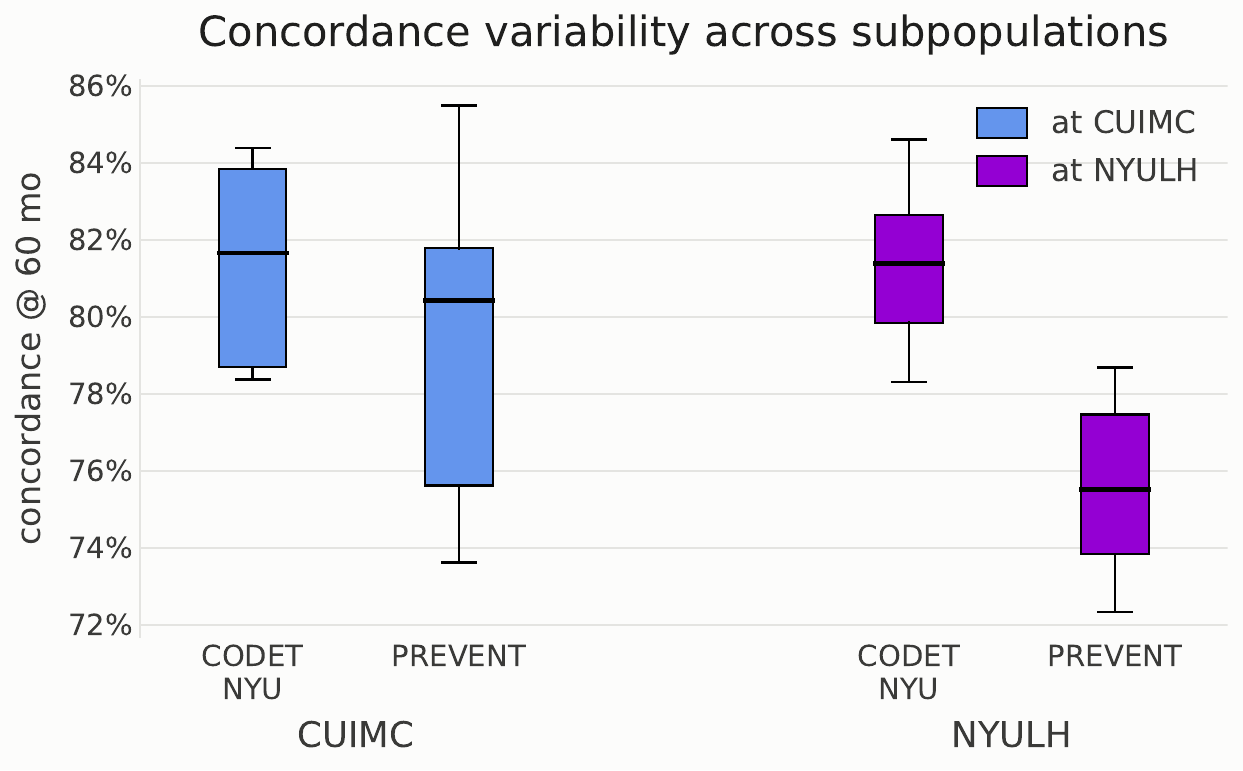}
\caption{\small
\Cadet{-NYULH} is more equitable across subpopulations defined by sex and ethnicity or race. The interquartile range of subpopulation concordance for \Cadet{-NYULH} is at least $15\%$ smaller than the range for PREVENT: the ranges for \Cadet{-NYULH} and PREVENT are 5.2 and 6.2 points, respectively, at CUIMC, and 2.8 and 3.6 points, respectively, at NYULH.
}    \label{fig:fig_subpop_codetnyulh}
\end{figure}

We report \codet{-}NYULH's concordance on different subpopulations in~\cref{tab:subpop_codetnyulh}, showing that \codet{-}NYULH achieves good concordance (\todaychange{$>75\%$}) in 19 of the 20 subpopulations, all but Asian men at CUIMC, and excellent concordance (\todaychange{$\geq 80\%$}) in 14.
Further, \codet{-}NYULH matches (lies within PREVENT's confidence interval) or outperforms PREVENT on all 20 subpopulations.
\Cref{fig:fig_subpop_codetnyulh} demonstrates that \codet{-}NYULH is more equitable than PREVENT across subpopulations.

\subsection{Feature categories}\label{appsec:replication_features}
\begin{figure}[ht]
    \centering
    \includegraphics[width=0.5\linewidth]{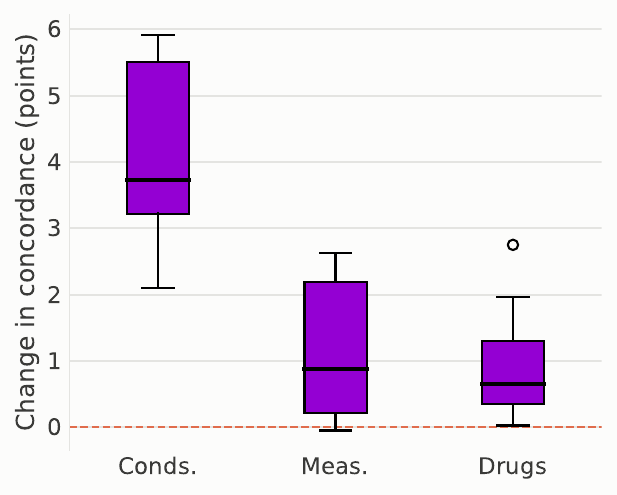}
    \caption{
\textbf{With \cadet{-}NYULH, condition features contribute most to model improvements at both institutions.} For each feature category, the box-and-whisker plot displays concordance differences (in percentage points) between models built with and without that category, across all combinations of the remaining categories and both sites.
    Including conditions produces the largest gain at both institutions, with a median improvement of nearly 4 points of concordance compared to less than 1 point for measurements and drugs.
   } \label{fig:fig_features_replication}
  \end{figure}

We repeat the feature category inclusion study at NYULH and report the change in concordance due to including each feature category in~\Cref{fig:fig_features_replication}: similar to training at CUIMC, including conditions improves both internal and external concordance the most at NYULH.

\begin{table}[ht]
\centering
\footnotesize
\setlength{\tabcolsep}{4pt}
\begin{tabular}{llccc}
\toprule
Site & Model & \todaychange{Concordance (\%)} & Cal.\ slope & Brier score \\
\midrule
\multirow{2}{*}{CUIMC}
  & \Cadet{}-NYULH & \textbf{\todaychange{84}} (\todaychange{82.8}, \todaychange{84.9}) & 0.88 (0.76, 1.02) & .023 (.021, .025) \\
  & PREVENT        & \todaychange{81} (\todaychange{79.6}, \todaychange{81.8})          & --                & --                \\
\cmidrule(lr){1-5}
\multirow{2}{*}{NYULH}
  & \Cadet{}-NYULH & \textbf{\todaychange{83}} (\todaychange{82.4}, \todaychange{83.8}) & 0.99 (0.91, 1.07) & .042 (.039, .044) \\
  & PREVENT        & \todaychange{78} (\todaychange{76.5}, \todaychange{78.1})          & --                & --                \\
\bottomrule
\end{tabular}
 \caption{\todaychange{Concordance values and intervals are expressed as percentages.} \small
    {
\textbf{\Cadet{}-NYULH's and PREVENT's discrimination and calibration at $60$ months, with $95\%$ confidence intervals, at CUIMC and NYULH}.
Training \codet{} at NYULH instead of CUIMC reproduces the result of \cref{tab:main_concordance_results_hardchd}: excellent concordance (\todaychange{$\geq 80\%$}) at both sites, higher than PREVENT, with a calibration slope whose confidence interval contains $1$ and a Brier score $\leq 0.05$.
Brier score is undefined for PREVENT (--) because it reports absolute risk only at $10$ and $30$ years.
}
\vspace{-10pt}
}
\label{tab:main_concordance_results_full_replication}
\end{table}

\begin{table}[ht]
\centering
\footnotesize
\setlength{\tabcolsep}{4pt}
\begin{tabular}{llccc}
\toprule
Site & Model & IPCW \todaychange{concordance (\%)} & Cal.\ slope & IPCW-Brier score \\
\midrule
\multirow{2}{*}{CUIMC}
  & \Cadet{}-NYULH & \textbf{\todaychange{80}} (\todaychange{77.5}, \todaychange{82.1}) & 0.88 (0.74, 1.04) & .017 (.015, .019) \\
  & PREVENT        & \todaychange{79} (\todaychange{77.5}, \todaychange{80.2})          & --                & --                \\
\cmidrule(lr){1-5}
\multirow{2}{*}{NYULH}
  & \Cadet{}-NYULH & \textbf{\todaychange{82}} (\todaychange{80.4}, \todaychange{82.6}) & 1.04 (0.93, 1.12) & .033 (.030, .035) \\
  & PREVENT        & \todaychange{77} (\todaychange{76.0}, \todaychange{78.5})          & --                & --                \\
\bottomrule
\end{tabular}
\caption{\todaychange{Concordance values and intervals are expressed as percentages.} \small
    {
\textbf{\Cadet{}-NYULH's and PREVENT's discrimination and calibration at $60$ months, with $95\%$ confidence intervals, at CUIMC and NYULH when time-to-CHD is $>1$ year}.
\Cadet{}-NYULH remains well-calibrated with excellent Brier scores and matches or exceeds PREVENT's concordance at both sites, though at CUIMC --- the external site for this model --- the two confidence intervals overlap.
Brier score is undefined for PREVENT (--) because it reports absolute risk only at $10$ and $30$ years.
}
\vspace{-15pt}
}
\label{tab:main_concordance_results_hardchd_above1year+replication}
\end{table}

\begin{table}[ht]
\centering
\begin{tabular}{l | c c | c c}
\toprule
Subpopulation & \codet{-}NYULH & PREVENT & \codet{-}NYULH & PREVENT \\
 & @CUIMC & @CUIMC & @NYULH & @NYULH \\
\midrule
Asian (F) & \todaychange{93} & \todaychange{94} (\todaychange{89.3}, \todaychange{100.0}) & \todaychange{85} & \todaychange{78} (\todaychange{74.0}, \todaychange{82.6}) \\
Asian (M) & \todaychange{72} & \todaychange{76} (\todaychange{63.6}, \todaychange{96.0}) & \todaychange{84} & \todaychange{80} (\todaychange{75.0}, \todaychange{84.8}) \\
Black (F) & \todaychange{82} & \todaychange{80} (\todaychange{75.9}, \todaychange{84.9}) & \todaychange{82} & \todaychange{72} (\todaychange{68.8}, \todaychange{75.8}) \\
Black (M) & \todaychange{79} & \todaychange{74} (\todaychange{69.0}, \todaychange{79.5}) & \todaychange{82} & \todaychange{74} (\todaychange{71.2}, \todaychange{78.3}) \\
White (F) & \todaychange{84} & \todaychange{82} (\todaychange{79.0}, \todaychange{84.7}) & \todaychange{83} & \todaychange{79} (\todaychange{77.4}, \todaychange{80.3}) \\
White (M) & \todaychange{78} & \todaychange{76} (\todaychange{72.2}, \todaychange{78.0}) & \todaychange{80} & \todaychange{76} (\todaychange{74.5}, \todaychange{76.8}) \\
Hispanic (F) & \todaychange{84} & \todaychange{85} (\todaychange{83.0}, \todaychange{88.9}) & \todaychange{78} & \todaychange{73} (\todaychange{62.4}, \todaychange{81.4}) \\
Hispanic (M) & \todaychange{82} & \todaychange{82} (\todaychange{79.1}, \todaychange{84.2}) & \todaychange{85} & \todaychange{79} (\todaychange{71.3}, \todaychange{87.0}) \\
Non-Hispanic (F) & \todaychange{84} & \todaychange{81} (\todaychange{77.7}, \todaychange{82.8}) & \todaychange{81} & \todaychange{77} (\todaychange{74.7}, \todaychange{79.1}) \\
Non-Hispanic (M) & \todaychange{78} & \todaychange{75} (\todaychange{72.7}, \todaychange{78.0}) & \todaychange{79} & \todaychange{75} (\todaychange{73.4}, \todaychange{77.7}) \\
\bottomrule
\end{tabular}
\caption{\todaychange{Concordance values and intervals are expressed as percentages.} \small \codet{}-NYULH achieves good concordance (\todaychange{$>75\%$}) in 19 of the 20 subpopulations, all but Asian men at CUIMC, excellent (\todaychange{$\geq 80\%$}) in 14, and matches or outperforms PREVENT in all 20 (outperforming in 8).}
\label{tab:subpop_codetnyulh}
\end{table}\hspace{15pt}

\begin{table}[t]
\centering
\begin{tabular}{l | c c | c c}
\toprule
Subpopulation & \codet{-}NYULH & PREVENT & \codet{-}NYULH & PREVENT \\
 & @CUIMC & @CUIMC & @NYULH & @NYULH \\
\midrule
Asian (F) & - & - (-, -) & \todaychange{85} & \todaychange{81} (\todaychange{73.3}, \todaychange{86.9}) \\
Asian (M) & - & - (-, -) & \todaychange{87} & \todaychange{81} (\todaychange{75.0}, \todaychange{87.5}) \\
Black (F) & \todaychange{75} & \todaychange{78} (\todaychange{71.4}, \todaychange{85.0}) & \todaychange{77} & \todaychange{69} (\todaychange{63.1}, \todaychange{75.5}) \\
Black (M) & \todaychange{71} & \todaychange{67} (\todaychange{57.9}, \todaychange{73.2}) & \todaychange{78} & \todaychange{73} (\todaychange{67.3}, \todaychange{78.4}) \\
White (F) & \todaychange{83} & \todaychange{81} (\todaychange{78.8}, \todaychange{85.0}) & \todaychange{82} & \todaychange{78} (\todaychange{75.9}, \todaychange{80.3}) \\
White (M) & \todaychange{73} & \todaychange{72} (\todaychange{66.8}, \todaychange{78.4}) & \todaychange{79} & \todaychange{76} (\todaychange{73.4}, \todaychange{77.7}) \\
Hispanic (F) & \todaychange{84} & \todaychange{87} (\todaychange{83.3}, \todaychange{90.0}) & \todaychange{76} & \todaychange{76} (\todaychange{66.7}, \todaychange{84.6}) \\
Hispanic (M) & \todaychange{73} & \todaychange{76} (\todaychange{72.0}, \todaychange{80.1}) & \todaychange{85} & \todaychange{84} (\todaychange{78.5}, \todaychange{93.3}) \\
Non-Hispanic (F) & \todaychange{83} & \todaychange{80} (\todaychange{76.2}, \todaychange{84.0}) & \todaychange{83} & \todaychange{80} (\todaychange{76.8}, \todaychange{82.7}) \\
Non-Hispanic (M) & \todaychange{68} & \todaychange{68} (\todaychange{62.0}, \todaychange{73.5}) & \todaychange{79} & \todaychange{77} (\todaychange{73.6}, \todaychange{80.1}) \\
\bottomrule
\end{tabular}
\caption{\todaychange{Concordance values and intervals are expressed as percentages.} \textsc{Codet}-NYULH (NYU-trained) censoring-adjusted (IPCW) concordance at 60 months by subpopulation when time-to-CHD is above 1 year, at both hospitals, against PREVENT. \textsc{Codet}-NYULH achieves good concordance (\todaychange{$>75\%$}) in 13 of the 18 reported subpopulations and excellent (\todaychange{$\geq 80\%$}) in 8, and matches or outperforms PREVENT in all 18 subpopulations where PREVENT's interval is estimable (outperforming in 4). Performance is omitted for Asian men and women at CUIMC: with so few events beyond one year, some bootstrap samples contain no comparable pairs, so \emph{neither} \textsc{Codet} nor PREVENT is estimable in those cells.}
\label{tab:subpop_codetnyulh_above1year}
\end{table}

\clearpage
\section{The total CVD outcome}\label{appsec:totalcvd}
\diff{
The main text focuses on CHD because it is the leading cause of cardiovascular death in the US, because it often causes the other subtypes, and because PREVENT publishes a CHD-specific equation to compare against (\Cref{sec:methods_data_phenotype}).
PREVENT~\citep{khan2024development} also provides an equation for total CVD, the composite of CHD, stroke, and heart failure, whose preventive actions overlap with those for CHD, but not completely.
Here we repeat the study with total CVD as the outcome: we train a \codet{} model on the composite endpoint at each institution, evaluate both models at CUIMC and at NYULH, and compare them against PREVENT's total CVD equation.
Training, model selection, and evaluation follow the protocol used for CHD (\Cref{sec:methods_models,sec:methods_training,sec:methods_evaluation}); only the outcome definition changes.
The event is now whichever of the CHD, stroke, and heart failure codes happens first in a patient's record; the event time is the time of this earliest record carrying any of them.
The censored population is patients with no qualifying record in any of the three arms, with the time of censoring being the last recorded visit in the patient's record.

\diff{

The CHD arm is the same as the CHD outcome from the main paper. The stroke and heart failure arms are matched on the billed ICD code recorded with the condition, listed in \Cref{tab:phen_stroke_hf_codes}.
For stroke, only the fifth-digit \texttt{1} variants of ICD-9-CM \texttt{433} and \texttt{434} are events, so an arterial occlusion coded \textit{without} infarction is not one; subarachnoid haemorrhage (ICD-9-CM \texttt{430}, ICD-10-CM \texttt{I60}) is not included.
Each arm additionally takes one standard concept directly, without expansion: \textit{cerebral infarction} for stroke and \textit{congestive heart failure} for heart failure for the small fraction ($<1\%$) of cases where the ICD code is not recorded.

\begin{table}[ht]
\centering
\begin{tabular}{l|p{0.62\textwidth}}
\toprule
Vocabulary & Codes \\
\midrule
\multicolumn{2}{l}{\textit{Stroke}} \\
\midrule
ICD-9-CM & \texttt{431} and its subcodes (intracerebral haemorrhage); \texttt{432} and its subcodes (other and unspecified intracranial haemorrhage); \texttt{433.01}, \texttt{433.11}, \texttt{433.21}, \texttt{433.31}, \texttt{433.81}, \texttt{433.91} (precerebral artery occlusion with infarction); \texttt{434.01}, \texttt{434.11}, \texttt{434.91} (cerebral artery occlusion, thrombosis, or embolism with infarction) \\
ICD-10-CM & \texttt{I61} (intracerebral haemorrhage), \texttt{I62} (other non-traumatic intracranial haemorrhage), \texttt{I63} (cerebral infarction), and their subcodes \\
\midrule
\multicolumn{2}{l}{\textit{Heart failure}} \\
\midrule
ICD-9-CM & \texttt{428} and its subcodes (heart failure); \texttt{402.01}, \texttt{402.11}, \texttt{402.91} (hypertensive heart disease with heart failure); \texttt{404.01}, \texttt{404.03}, \texttt{404.11}, \texttt{404.13}, \texttt{404.91}, \texttt{404.93} (hypertensive heart and chronic kidney disease with heart failure) \\
ICD-10-CM & \texttt{I50} (heart failure); \texttt{I11.0} (hypertensive heart disease with heart failure); \texttt{I13.0} and \texttt{I13.2} (hypertensive heart and chronic kidney disease with heart failure), and their subcodes \\
\bottomrule
\end{tabular}
\caption{\diff{ICD codes defining the stroke and heart failure arms of the total CVD outcome. A code listed without qualification matches itself and any code extending it.}}
\label{tab:phen_stroke_hf_codes}
\end{table}
}

\subsection{Results}

As with CHD, \codet{} discriminates total CVD risk better than PREVENT at both institutions and is well-calibrated.
\Cref{tab:totalcvd_concordance} reports concordance and \Cref{tab:totalcvd_calibration} reports calibration slope and Brier score, all at $60$ months, in the full population and in the population whose time-to-CVD is more than a year away.

\begin{table}[ht]
\centering
\footnotesize
\setlength{\tabcolsep}{5pt}
\begin{tabular}{llccccc}
\toprule
 & & \multicolumn{3}{c}{\todaychange{Concordance (\%)}} & \multicolumn{2}{c}{Error reduction} \\
\cmidrule(lr){3-5}\cmidrule(lr){6-7}
Population & Site & \Cadet{} & \Cadet{-}NYULH & PREVENT & \Cadet{} & \Cadet{-}NYULH \\
\midrule
\multirow{2}{*}{Full population}
  & CUIMC & \textbf{\todaychange{85}} (\todaychange{84.1}, \todaychange{85.2}) & \textbf{\todaychange{81}} (\todaychange{80.1}, \todaychange{81.5}) & \todaychange{75} (\todaychange{74.0}, \todaychange{75.6}) & $40\%$ & $24\%$ \\
  & NYULH & \textbf{\todaychange{81}} (\todaychange{80.4}, \todaychange{81.4}) & \textbf{\todaychange{83}} (\todaychange{82.4}, \todaychange{83.4}) & \todaychange{78} (\todaychange{77.1}, \todaychange{78.2}) & $14\%$ & $23\%$ \\
\cmidrule(lr){1-7}
\multirow{2}{*}{\makecell[l]{Time-to-CVD\\ $>1$ year}}
  & CUIMC & \textbf{\todaychange{81}} (\todaychange{80.3}, \todaychange{82.8}) & \textbf{\todaychange{79}} (\todaychange{77.6}, \todaychange{79.6}) & \todaychange{75} (\todaychange{73.4}, \todaychange{76.2}) & $24\%$ & $16\%$ \\
  & NYULH & \textbf{\todaychange{80}} (\todaychange{78.9}, \todaychange{80.5}) & \textbf{\todaychange{81}} (\todaychange{80.6}, \todaychange{82.1}) & \todaychange{78} (\todaychange{76.8}, \todaychange{78.7}) & $9\%$ & $14\%$ \\
\bottomrule
\end{tabular}
 \caption{\todaychange{Concordance values and intervals are expressed as percentages.} \small
    {
\textbf{\Cadet{} discriminates total CVD risk better than PREVENT at both institutions}.
Concordance with $95\%$ confidence intervals at $60$ months for the composite outcome of CHD, stroke, and heart failure.
\Cadet{} is trained at CUIMC and \Cadet{-}NYULH at NYULH; each is evaluated at both institutions, and PREVENT is evaluated with its total CVD equation~\citep{khan2024development} on the same patients.
For the full population, concordance is Harrell's; for the population whose time-to-CVD is more than a year away, it is censoring-adjusted (IPCW) for \Cadet{} and PREVENT alike.
Both models exceed PREVENT in all eight comparisons, and in every one the two confidence intervals are disjoint.
The last two columns report the reduction in discrimination error, $(C_{\text{\Cadet{}}} - C_{\text{PREVENT}}) / (1 - C_{\text{PREVENT}})$, computed from the reported percentages: the two models remove $9$ to $40\%$ of the error PREVENT leaves.
}
\vspace{-10pt}
}
\label{tab:totalcvd_concordance}
\end{table}

In the full population, both \codet{} models attain excellent concordance (\todaychange{$\geq 80\%$}) at both institutions and exceed PREVENT in all four comparisons, by $3$ to $10$ points.
One year out, where concordance is censoring-adjusted (IPCW) for \codet{} and PREVENT alike, both models again exceed PREVENT at both institutions, by $2$ to $6$ points.
Across all eight comparisons the gap over PREVENT ranges from $2$ to $10$ points, and in every one \codet{'s} concordance lies completely outside PREVENT's confidence interval, a statistically significant improvement.

\begin{table}[ht]
\centering
\footnotesize
\setlength{\tabcolsep}{5pt}
\begin{tabular}{llcccc}
\toprule
 & & \multicolumn{2}{c}{Calibration slope} & \multicolumn{2}{c}{Brier score} \\
\cmidrule(lr){3-4}\cmidrule(lr){5-6}
Population & Site & \Cadet{} & \Cadet{-}NYULH & \Cadet{} & \Cadet{-}NYULH \\
\midrule
\multirow{2}{*}{Full population}
  & CUIMC & 0.97 (0.92, 1.02) & 0.95 (0.89, 1.00) & .048 (.045, .050) & .050 (.047, .052) \\
  & NYULH & 1.07 (0.98, 1.12) & 0.98 (0.92, 1.03) & .067 (.065, .070) & .063 (.060, .066) \\
\cmidrule(lr){1-6}
\multirow{2}{*}{\makecell[l]{Time-to-CVD\\ $>1$ year}}
  & CUIMC & 0.99 (0.92, 1.07) & 0.95 (0.87, 1.03) & .035 (.033, .037) & .036 (.034, .038) \\
  & NYULH & 1.08 (1.00, 1.15) & 1.00 (0.94, 1.04) & .051 (.048, .054) & .049 (.046, .051) \\
\bottomrule
\end{tabular}
 \caption{\small
    {
\textbf{\Cadet{} is well-calibrated for total CVD at both institutions, in the full population and one year out}.
IPCW-corrected Calibration slope and Brier score with $95\%$ confidence intervals at $60$ months for the composite outcome of CHD, stroke, and heart failure, for \Cadet{} (trained at CUIMC) and \Cadet{-}NYULH (trained at NYULH).
The eight confidence intervals for slope cover $1$.
}
\vspace{-10pt}
}
\label{tab:totalcvd_calibration}
\end{table}

A slope of $1$ lies in all the eight calibration-slope confidence intervals.
The Brier scores range from $.035$ to $.067$.

\begin{table}[ht]
\centering
\begin{tabular}{l|c|c}
\toprule
Model & CUIMC & NYULH \\
\midrule
\textsc{Codet} & \todaychange{84} (\todaychange{83.8}, \todaychange{84.9}) & \todaychange{81} (\todaychange{80.3}, \todaychange{81.3}) \\
\textsc{Codet}-NYULH & \todaychange{81} (\todaychange{80.0}, \todaychange{81.3}) & \todaychange{83} (\todaychange{82.3}, \todaychange{83.3}) \\
\midrule
PREVENT & \todaychange{75} (\todaychange{74.0}, \todaychange{75.6}) & \todaychange{78} (\todaychange{77.1}, \todaychange{78.2}) \\
\bottomrule
\end{tabular}
\caption{\todaychange{Concordance values and intervals are expressed as percentages.} Concordance of \textsc{Codet}'s 10-year total-CVD risk. For each model, \codet{} trained at CUIMC and \codet{-}NYULH trained at NYULH, we report the metric at the internal and the external institution, against PREVENT evaluated with its total CVD equation~\citep{khan2024development} on the same patients, ranked by its published $10$-year risk, which is the single ranking it provides. Every \codet{} concordance is excellent (\todaychange{$\geq 80\%$}), and both models exceed PREVENT at both institutions with disjoint confidence intervals.}
\label{tab:codet_conc10yr_totalcvd}
\end{table}
\Cref{tab:codet_conc10yr_totalcvd} reports the concordance of both \codet{} models at a $10$-year horizon for total CVD, at the internal and the external institution.}

\section{Additional Cohort Information}\label{appsec:cohort}

We report patient statistics in \Cref{tab:hardchd_patient} and data statistics (month-level visits rather than patients) in \Cref{tab:hardchd_dataset} for the CHD cohort, and the corresponding patient and data statistics for the total CVD cohort in \Cref{tab:totalcvd_patient} and \Cref{tab:totalcvd_dataset}.
Lab and vital clipping ranges are reported in \Cref{tab:clipping_ranges}.

\subsection{\codet{} inputs.}\label{appsec:inputs}

Starting with a list of relevant lab measurements and vital signs, and all possible conditions and drugs, we focus on features with nonzero occurrence at both institutions and keep the feature if its frequency (percentage of patients) is above a certain threshold at either hospital (1\% for diagnosis codes, 0.5\% for drugs ordered, 1\% for labs/vitals).
For drugs, we also compare counts at different levels of the RxNorm hierarchy and finally included two levels: ingredients and brands. 
The final feature set consists of 452 drug ingredients, 2507 drug brands, 49 lab measurements, 5 vital sign measurements, 669 conditions, age, race, sex, ethnicity, and smoking status. 
We describe this in more detail for each category.

\textit{Demographics and smoking status.} 
We include age as a numerical feature
and manually map \textit{smoking status, race, sex and ethnicity} to specific categories.  \Cref{tab:demo_encoding} displays smoking status and demographic mappings, which are reproduced here:
    \begin{itemize}
            \item Race mapping to (White, Black or African American, Asian, Native Hawaiian or Other Pacific Islander, American Native American / Indian or Alaska Native, Polynesian, Other Pacific Islander, Unknown, or No Matching Concept)

            \item Ethnicity mapping to (Not Hispanic or Latino, Hispanic or Latino, No Matching Concept, or Unknown) 
            
            \item Sex mapping to Male, Female, No Matching Concept, or Unknown. 

            \item Smoking status mapping to  (non-smoker, light smoker, moderate smoker, heavy smoker, ex-smoker, and unknown smoking status). 
    \end{itemize}

\textit{Measurements}. We include 49 lab tests listed in \Cref{tab:lab_tests} and 5 vitals listed in \Cref{tab:vital_signs}. To handle missing labs and vitals, we introduce missingness indicators for whether measurements
are observed or imputed in that month \cite{miscouridou2018deep}, and include the indicators as features to models. 
For the imputed value of the missing feature, we use last-one-carry-forward imputation 
which uses past information as the current information for a lab or vital when it is not measured but previously observed. For any values that remain missing (never measured)
we use the population median. To mitigate the influence of outliers due to potential data entry issues in the measurements,
we clip them to standard clinically observable (i.e. possible) ranges \cite{brown2013data, weiskopf2013methods, kahn2016harmonized, estiri2019clustering}
(\Cref{tab:clipping_ranges}).

\textit{Conditions and Drugs.} As mentioned, we include 452 drug ingredients, 2507 drug brands, and 669 conditions. The 25 most frequent conditions are listed in \Cref{tab:conditions_list}, and the 11 most frequent drug brands at NYULH, each with a distinct ingredient, in \Cref{tab:drugs_list}.

We give details about the smoking categories in 
\Cref{tab:smoking_encoding},
about demographics in
\Cref{tab:demo_encoding},
about labs in
\Cref{tab:lab_tests},
about vitals in
\Cref{tab:vital_signs},
about conditions in 
\Cref{tab:conditions_list},
and about drugs in 
\Cref{tab:drugs_list}.

\begin{table}[t]
\centering
\caption{\textbf{CHD Cohort Patient Characteristics.} Demographic characteristics of all patients and positive CHD cases in the CUIMC and NYULH cohorts. Patients are split 90\%/5\%/5\% into training, validation, and test sets, with validation and test sets consisting of one random visit per patient. Age at cohort entry is reported as mean $\pm$ SD.}
\label{tab:hardchd_patient}
\begin{tabular}{r ll ll}
\toprule
 & \multicolumn{2}{c}{CUIMC} & \multicolumn{2}{c}{NYULH} \\
\cmidrule(lr){2-3}\cmidrule(lr){4-5}
 & All & Positive Cases & All & Positive Cases \\
\midrule
\# Patients & 1,317,748 & 26,858 & 2,068,153 & 67,283 \\
\# CHD Events & 26,858 (2.0\%) & -- & 67,283 (3.3\%) & -- \\
\midrule
Race & & & & \\
\shortstack[r]{Unknown/\\Missing} & 715,488 (54.3\%) & 13,960 (52.0\%) & 479,397 (23.2\%) & 9,263 (13.8\%) \\
White & 442,985 (33.6\%) & 9,331 (34.7\%) & 1,218,782 (58.9\%) & 46,188 (68.6\%) \\
Black & 111,654 (8.5\%) & 3,067 (11.4\%) & 229,368 (11.1\%) & 8,187 (12.2\%) \\
Asian & 31,184 (2.4\%) & 291 (1.1\%) & 126,250 (6.1\%) & 3,222 (4.8\%) \\
\shortstack[r]{Native American/\\Pacific Islander} & 16,437 (1.2\%) & 209 (0.8\%) & 14,356 (0.7\%) & 423 (0.6\%) \\
\midrule
Ethnicity & & & & \\
\shortstack[r]{Unknown/\\Missing} & 676,572 (51.3\%) & 11,821 (44.0\%) & 1,795,314 (86.8\%) & 50,745 (75.4\%) \\
\shortstack[r]{Not Hispanic\\or Latino} & 427,033 (32.4\%) & 8,537 (31.8\%) & 246,042 (11.9\%) & 15,259 (22.7\%) \\
\shortstack[r]{Hispanic\\or Latino} & 214,143 (16.3\%) & 6,500 (24.2\%) & 26,797 (1.3\%) & 1,279 (1.9\%) \\
\midrule
Sex & & & & \\
Female & 838,330 (63.6\%) & 13,193 (49.1\%) & 1,254,425 (60.7\%) & 32,183 (47.8\%) \\
Male & 479,068 (36.4\%) & 13,657 (50.8\%) & 812,982 (39.3\%) & 35,091 (52.2\%) \\
\shortstack[r]{Unknown/\\Missing} & 350 (0.0\%) & 8 (0.0\%) & 746 (0.0\%) & 9 (0.0\%) \\
\midrule
Age (years) & 44.6 $\pm$ 18.8 & 58.1 $\pm$ 16.1 & 50.4 $\pm$ 18.3 & 66.0 $\pm$ 14.2 \\
\midrule
Age Groups & & & & \\
{[18, 30)} & 372,750 (28.3\%) & 1,602 (6.0\%) & 360,062 (17.4\%) & 1,219 (1.8\%) \\
{[30, 40)} & 243,527 (18.5\%) & 2,319 (8.6\%) & 307,753 (14.9\%) & 2,199 (3.3\%) \\
{[40, 50)} & 193,722 (14.7\%) & 3,973 (14.8\%) & 319,013 (15.4\%) & 5,305 (7.9\%) \\
{[50, 60)} & 190,290 (14.4\%) & 5,638 (21.0\%) & 392,413 (19.0\%) & 11,857 (17.6\%) \\
{[60, 70)} & 168,656 (12.8\%) & 6,655 (24.8\%) & 365,348 (17.7\%) & 18,501 (27.5\%) \\
{[70, 80)} & 105,066 (8.0\%) & 4,693 (17.5\%) & 220,976 (10.7\%) & 17,210 (25.6\%) \\
80+ & 43,737 (3.3\%) & 1,978 (7.4\%) & 102,588 (5.0\%) & 10,992 (16.3\%) \\
\bottomrule
\end{tabular}
\end{table}

\begin{table}[t]
\centering
\caption{\textbf{CHD Cohort Dataset Characteristics.} Demographic characteristics across all month-level data points (patient visits) and data points belonging to patients who subsequently experience a CHD event (positive cases). Patients are split 90\%/5\%/5\% into training, validation, and test sets, with validation and test sets consisting of one random visit per patient. Age at visit is reported as mean $\pm$ SD.}
\label{tab:hardchd_dataset}
\begin{tabular}{r ll ll}
\toprule
 & \multicolumn{2}{c}{CUIMC} & \multicolumn{2}{c}{NYULH} \\
\cmidrule(lr){2-3}\cmidrule(lr){4-5}
 & All & Positive Cases & All & Positive Cases \\
\midrule
\# Data Points & 20,706,865 & 777,756 & 36,219,878 & 1,589,180 \\
\# Positive Data Points & 777,756 (3.8\%) & -- & 1,589,180 (4.4\%) & -- \\
\midrule
Race & & & & \\
\shortstack[r]{Unknown/\\Missing} & 9,998,378 (48.3\%) & 436,143 (56.1\%) & 6,786,030 (18.7\%) & 188,392 (11.9\%) \\
White & 7,973,380 (38.5\%) & 232,319 (29.9\%) & 23,266,101 (64.2\%) & 1,145,440 (72.1\%) \\
Black & 2,075,903 (10.0\%) & 95,020 (12.2\%) & 3,985,703 (11.0\%) & 180,552 (11.4\%) \\
Asian & 480,684 (2.3\%) & 8,512 (1.1\%) & 1,954,051 (5.4\%) & 66,403 (4.2\%) \\
\shortstack[r]{Native American/\\Pacific Islander} & 178,520 (0.9\%) & 5,762 (0.7\%) & 227,993 (0.6\%) & 8,393 (0.5\%) \\
\midrule
Ethnicity & & & & \\
\shortstack[r]{Unknown/\\Missing} & 7,925,127 (38.3\%) & 298,089 (38.3\%) & 29,072,569 (80.3\%) & 1,088,651 (68.5\%) \\
\shortstack[r]{Not Hispanic\\or Latino} & 7,926,440 (38.3\%) & 217,584 (28.0\%) & 6,482,216 (17.9\%) & 463,293 (29.2\%) \\
\shortstack[r]{Hispanic\\or Latino} & 4,855,298 (23.4\%) & 262,083 (33.7\%) & 665,093 (1.8\%) & 37,236 (2.3\%) \\
\midrule
Sex & & & & \\
Female & 14,001,903 (67.6\%) & 454,610 (58.5\%) & 22,389,623 (61.8\%) & 805,376 (50.7\%) \\
Male & 6,701,094 (32.4\%) & 322,932 (41.5\%) & 13,819,962 (38.2\%) & 783,602 (49.3\%) \\
\shortstack[r]{Unknown/\\Missing} & 3,868 (0.0\%) & 214 (0.0\%) & 10,293 (0.0\%) & 202 (0.0\%) \\
\midrule
Age (years) & 53.1 $\pm$ 19.0 & 64.4 $\pm$ 15.2 & 57.2 $\pm$ 17.8 & 70.0 $\pm$ 13.5 \\
\midrule
Age Groups & & & & \\
{[18, 30)} & 2,900,578 (14.0\%) & 17,658 (2.3\%) & 3,203,622 (8.8\%) & 15,617 (1.0\%) \\
{[30, 40)} & 3,245,283 (15.7\%) & 37,366 (4.8\%) & 4,132,580 (11.4\%) & 31,403 (2.0\%) \\
{[40, 50)} & 2,991,943 (14.4\%) & 80,320 (10.3\%) & 4,726,379 (13.0\%) & 77,091 (4.9\%) \\
{[50, 60)} & 3,416,479 (16.5\%) & 144,359 (18.6\%) & 6,778,706 (18.7\%) & 211,653 (13.3\%) \\
{[60, 70)} & 3,598,016 (17.4\%) & 193,021 (24.8\%) & 7,868,076 (21.7\%) & 397,981 (25.0\%) \\
{[70, 80)} & 2,908,132 (14.0\%) & 184,756 (23.8\%) & 6,137,170 (16.9\%) & 468,825 (29.5\%) \\
80+ & 1,646,434 (8.0\%) & 120,276 (15.5\%) & 3,373,345 (9.3\%) & 386,610 (24.3\%) \\
\bottomrule
\end{tabular}
\end{table}

\begin{table}[t]
\centering
\caption{\textbf{Total CVD Cohort Patient Characteristics.} Demographic characteristics of all patients and positive total CVD cases in the CUIMC and NYULH cohorts. Patients are split 90\%/5\%/5\% into training, validation, and test sets, with validation and test sets consisting of one random visit per patient. Age at cohort entry is reported as mean $\pm$ SD.}
\label{tab:totalcvd_patient}
\begin{tabular}{r ll ll}
\toprule
 & \multicolumn{2}{c}{CUIMC} & \multicolumn{2}{c}{NYULH} \\
\cmidrule(lr){2-3}\cmidrule(lr){4-5}
 & All & Positive Cases & All & Positive Cases \\
\midrule
\# Patients & 1,230,680 & 79,121 & 2,013,570 & 118,741 \\
\# CVD Events & 79,121 (6.4\%) & -- & 118,741 (5.9\%) & -- \\
\midrule
Race & & & & \\
\shortstack[r]{Unknown/\\Missing} & 674,148 (54.8\%) & 40,381 (51.0\%) & 468,879 (23.3\%) & 17,507 (14.7\%) \\
White & 410,681 (33.4\%) & 28,278 (35.7\%) & 1,185,929 (58.9\%) & 80,849 (68.1\%) \\
Black & 101,190 (8.2\%) & 8,807 (11.1\%) & 221,855 (11.0\%) & 14,479 (12.2\%) \\
Asian & 28,531 (2.3\%) & 1,028 (1.3\%) & 122,832 (6.1\%) & 5,213 (4.4\%) \\
\shortstack[r]{Native American/\\Pacific Islander} & 16,130 (1.3\%) & 627 (0.8\%) & 14,075 (0.7\%) & 693 (0.6\%) \\
\midrule
Ethnicity & & & & \\
\shortstack[r]{Unknown/\\Missing} & 644,024 (52.3\%) & 35,991 (45.5\%) & 1,750,731 (86.9\%) & 91,607 (77.1\%) \\
\shortstack[r]{Not Hispanic\\or Latino} & 388,495 (31.6\%) & 25,781 (32.6\%) & 236,922 (11.8\%) & 24,924 (21.0\%) \\
\shortstack[r]{Hispanic\\or Latino} & 198,161 (16.1\%) & 17,349 (21.9\%) & 25,917 (1.3\%) & 2,210 (1.9\%) \\
\midrule
Sex & & & & \\
Female & 791,561 (64.3\%) & 44,593 (56.4\%) & 1,228,682 (61.0\%) & 60,061 (50.6\%) \\
Male & 438,802 (35.7\%) & 34,503 (43.6\%) & 784,153 (38.9\%) & 58,661 (49.4\%) \\
\shortstack[r]{Unknown/\\Missing} & 317 (0.0\%) & 25 (0.0\%) & 735 (0.0\%) & 19 (0.0\%) \\
\midrule
Age (years) & 44.2 $\pm$ 18.6 & 56.6 $\pm$ 17.4 & 50.0 $\pm$ 18.2 & 66.1 $\pm$ 14.3 \\
\midrule
Age Groups & & & & \\
{[18, 30)} & 354,974 (28.8\%) & 7,094 (9.0\%) & 357,745 (17.8\%) & 2,337 (2.0\%) \\
{[30, 40)} & 230,771 (18.8\%) & 8,107 (10.2\%) & 305,065 (15.2\%) & 3,944 (3.3\%) \\
{[40, 50)} & 181,382 (14.7\%) & 11,285 (14.3\%) & 314,484 (15.6\%) & 9,042 (7.6\%) \\
{[50, 60)} & 176,542 (14.3\%) & 15,012 (19.0\%) & 383,976 (19.1\%) & 20,432 (17.2\%) \\
{[60, 70)} & 154,931 (12.6\%) & 18,358 (23.2\%) & 352,997 (17.5\%) & 32,163 (27.1\%) \\
{[70, 80)} & 94,739 (7.7\%) & 13,434 (17.0\%) & 208,172 (10.3\%) & 31,059 (26.2\%) \\
80+ & 37,341 (3.0\%) & 5,831 (7.4\%) & 91,131 (4.5\%) & 19,764 (16.6\%) \\
\bottomrule
\end{tabular}
\end{table}

\begin{table}[t]
\centering
\caption{\textbf{Total CVD Cohort Dataset Characteristics.} Demographic characteristics across all month-level data points (patient visits) and data points belonging to patients who subsequently experience a total CVD event (positive cases). Patients are split 90\%/5\%/5\% into training, validation, and test sets, with validation and test sets consisting of one random visit per patient. Age at visit is reported as mean $\pm$ SD.}
\label{tab:totalcvd_dataset}
\begin{tabular}{r ll ll}
\toprule
 & \multicolumn{2}{c}{CUIMC} & \multicolumn{2}{c}{NYULH} \\
\cmidrule(lr){2-3}\cmidrule(lr){4-5}
 & All & Positive Cases & All & Positive Cases \\
\midrule
\# Data Points & 17,715,254 & 1,888,036 & 34,012,070 & 2,499,578 \\
\# Positive Data Points & 1,888,036 (10.7\%) & -- & 2,499,578 (7.3\%) & -- \\
\midrule
Race & & & & \\
\shortstack[r]{Unknown/\\Missing} & 8,632,378 (48.7\%) & 1,022,594 (54.2\%) & 6,475,310 (19.0\%) & 323,242 (12.9\%) \\
White & 6,804,812 (38.4\%) & 606,122 (32.1\%) & 21,756,357 (64.0\%) & 1,778,969 (71.2\%) \\
Black & 1,696,100 (9.6\%) & 223,127 (11.8\%) & 3,706,073 (10.9\%) & 284,695 (11.4\%) \\
Asian & 417,333 (2.4\%) & 22,603 (1.2\%) & 1,856,676 (5.5\%) & 99,107 (4.0\%) \\
\shortstack[r]{Native American/\\Pacific Islander} & 164,631 (0.9\%) & 13,590 (0.7\%) & 217,654 (0.6\%) & 13,565 (0.5\%) \\
\midrule
Ethnicity & & & & \\
\shortstack[r]{Unknown/\\Missing} & 7,019,333 (39.6\%) & 757,867 (40.1\%) & 27,486,300 (80.8\%) & 1,759,545 (70.4\%) \\
\shortstack[r]{Not Hispanic\\or Latino} & 6,626,151 (37.4\%) & 555,497 (29.4\%) & 5,912,267 (17.4\%) & 681,707 (27.3\%) \\
\shortstack[r]{Hispanic\\or Latino} & 4,069,770 (23.0\%) & 574,672 (30.4\%) & 613,503 (1.8\%) & 58,326 (2.3\%) \\
\midrule
Sex & & & & \\
Female & 12,199,561 (68.9\%) & 1,207,229 (63.9\%) & 21,250,573 (62.5\%) & 1,326,972 (53.1\%) \\
Male & 5,512,374 (31.1\%) & 680,383 (36.0\%) & 12,751,442 (37.5\%) & 1,172,211 (46.9\%) \\
\shortstack[r]{Unknown/\\Missing} & 3,319 (0.0\%) & 424 (0.0\%) & 10,055 (0.0\%) & 395 (0.0\%) \\
\midrule
Age (years) & 51.7 $\pm$ 18.7 & 62.1 $\pm$ 16.4 & 56.2 $\pm$ 17.6 & 69.4 $\pm$ 13.6 \\
\midrule
Age Groups & & & & \\
{[18, 30)} & 2,707,696 (15.3\%) & 81,168 (4.3\%) & 3,173,459 (9.3\%) & 28,243 (1.1\%) \\
{[30, 40)} & 2,953,528 (16.7\%) & 126,784 (6.7\%) & 4,078,505 (12.0\%) & 55,230 (2.2\%) \\
{[40, 50)} & 2,673,554 (15.1\%) & 222,178 (11.8\%) & 4,622,136 (13.6\%) & 128,589 (5.1\%) \\
{[50, 60)} & 2,944,454 (16.6\%) & 343,205 (18.2\%) & 6,533,068 (19.2\%) & 340,456 (13.6\%) \\
{[60, 70)} & 2,998,776 (16.9\%) & 441,917 (23.4\%) & 7,404,945 (21.8\%) & 634,268 (25.4\%) \\
{[70, 80)} & 2,299,400 (13.0\%) & 423,497 (22.4\%) & 5,510,652 (16.2\%) & 747,162 (29.9\%) \\
80+ & 1,137,846 (6.4\%) & 249,287 (13.2\%) & 2,689,305 (7.9\%) & 565,630 (22.6\%) \\
\bottomrule
\end{tabular}
\end{table}

\begin{table}[h!]
    \caption[Demographic Mapping]{\textbf{Demographic Mapping.} Race, ethnicity, and sex were encoded in the following way.}
    \vspace{0.4cm}
    \centering
    \begin{tabular}{ccc}
    \hline
    \multicolumn{3}{c}{Race Encoding}                                  \\ \hline
    concept\_id & concept name                              & encoding \\ \hline
    8527        & White                                     & 0        \\
    8516        & Black or African American                 & 1        \\
    8515        & Asian                                     & 2        \\
    8557        & Native Hawaiian or Other Pacific Islander & 3        \\
    8657        & American Indian or Alaska Native          & 3        \\
    38003610    & Polynesian                                & 3        \\
    38003613    & Other Pacific Islander                    & 3        \\
    8552        & Unknown                                   & 4        \\
    0           & No matching concept                       & 4        \\
    44814653    & Unknown                                   & 4        \\ \hline
    \multicolumn{3}{c}{Ethnicity}                                      \\ \hline
    38003564    & Not Hispanic or Latino                    & 0        \\
    38003563    & Hispanic or Latino                        & 1        \\
    0           & No Matching Concept                       & 2        \\
    -1          & Unknown                                   & 2        \\
    8552        & Unknown                                   & 2        \\ \hline
    \multicolumn{3}{c}{Sex}                                         \\ \hline
    8507        & Male                                      & 0        \\
    8532        & Female                                    & 1        \\
    0           & No Matching Concept                       & 2        \\
    -1          & Unknown                                   & 2        \\
    8522        & Unknown                                   & 2        \\ \hline
    \end{tabular}
    \label{tab:demo_encoding}
    \end{table}

\begin{table}[h!]
    \caption[Smoking Mapping]{\textbf{Smoking Status Encoding.} We identified shared higher-level categories to map existing concepts to categorical encodings.}
    \centering
    \fontsize{8pt}{8pt}\selectfont
    \begin{tabular}{p{0.5in}p{2.2in}p{0.5in}p{1in}}
    \toprule
     concept\_id &                                           concept\_name &  encoding &   smoking status \\
    \midrule
        4184633 &                                         Passive smoker &         0 &      non smoker \\
        4144272 &                                   Never smoked tobacco &         0 &      non smoker \\
        4022662 &                        Non-smoker for personal reasons &         0 &      non smoker \\
       37018706 &                           At risk from passive smoking &         0 &      non smoker \\
        4222303 &                                             Non-smoker &         0 &      non smoker \\
         764104 &                  Cigarette smoker (1-4 cigarettes/day) &         1 &    light smoker \\
        4042037 &                                 Light cigarette smoker &         1 &    light smoker \\
        4044775 &                            Occasional cigarette smoker &         1 &    light smoker \\
       37395605 &                              Occasional tobacco smoker &         1 &    light smoker \\
        4144273 & Trivial cigarette smoker ($\leq 1$  cigarette/day) &         1 &    light smoker \\
        4052029 &                  Light cigarette smoker (1-9 cigs/day) &         1 &    light smoker \\
         762498 &                                   Light tobacco smoker &         1 &    light smoker \\
        4209585 &                   Moderate smoker (20 or less per day) &         2 & moderate smoker \\
        4190573 &                        Thinking about stopping smoking &         2 & moderate smoker \\
        4246415 &                                           Cigar smoker &         2 & moderate smoker \\
        4269997 &                  Tobacco smoking consumption - finding &         2 & moderate smoker \\
        4215409 &                                  Ready to stop smoking &         2 & moderate smoker \\
        4275495 &                     Tobacco smoking behavior - finding &         2 & moderate smoker \\
        4276526 &                                       Cigarette smoker &         2 & moderate smoker \\
        4298794 &                                                 Smoker &         2 & moderate smoker \\
        4218917 &                                            Pipe smoker &         2 & moderate smoker \\
        4216174 &                     Not interested in stopping smoking &         2 & moderate smoker \\
       44784248 &                                     Hookah pipe smoker &         2 & moderate smoker \\
       42709996 &                                   Smokes tobacco daily &         2 & moderate smoker \\
        4052030 &             Moderate cigarette smoker (10-19 cigs/day) &         2 & moderate smoker \\
        4046886 &                                        Smoking reduced &         2 & moderate smoker \\
        4058137 &                              Trying to give up smoking &         2 & moderate smoker \\
        4044776 &                              Moderate cigarette smoker &         2 & moderate smoker \\
         762499 &                                   Heavy tobacco smoker &         3 &    heavy smoker \\
        4209006 &                         Heavy smoker (over 20 per day) &         3 &    heavy smoker \\
        4041511 &                                 Heavy cigarette smoker &         3 &    heavy smoker \\
        4044777 &                            Very heavy cigarette smoker &         3 &    heavy smoker \\
        4044778 &                                           Chain smoker &         3 &    heavy smoker \\
        4052947 &                Heavy cigarette smoker (20-39 cigs/day) &         3 &    heavy smoker \\
        4058136 &             Very heavy cigarette smoker (40+ cigs/day) &         3 &    heavy smoker \\
       42536346 &                         Ex-smoker for less than 1 year &         4 &       ex-smoker \\
       40486721 &                       Stopped smoking during pregnancy &         4 &       ex-smoker \\
        4310250 &                                              Ex-smoker &         4 &       ex-smoker \\
        4232375 &                                   Aggressive ex-smoker &         4 &       ex-smoker \\
        4145798 &                    Ex-light cigarette smoker (1-9/day) &         4 &       ex-smoker \\
        4148416 &                     Ex-cigarette smoker amount unknown &         4 &       ex-smoker \\
         762500 &                            Former heavy tobacco smoker &         4 &       ex-smoker \\
         762501 &                            Former light tobacco smoker &         4 &       ex-smoker \\
        4052032 &                                        Stopped smoking &         4 &       ex-smoker \\
        4052465 &                                         Ex-pipe smoker &         4 &       ex-smoker \\
        4052949 &                                        Ex-cigar smoker &         4 &       ex-smoker \\
        4207221 &                                     Tolerant ex-smoker &         4 &       ex-smoker \\
        4092281 &                                    Ex-cigarette smoker &         4 &       ex-smoker \\
        4141783 &                  Ex-heavy cigarette smoker (20-39/day) &         4 &       ex-smoker \\
        4141784 &               Ex-very heavy cigarette smoker (40+/day) &         4 &       ex-smoker \\
        4148415 &                   Ex-trivial cigarette smoker (<1/day) &         4 &       ex-smoker \\
        4141782 &               Ex-moderate cigarette smoker (10-19/day) &         4 &       ex-smoker \\
       46270534 &                         Ex-smoker for more than 1 year &         4 &       ex-smoker \\
        4141786 &                    Tobacco smoking consumption unknown &         5 &         unknown \\
       44814653 &                                                Unknown &         5 &         unknown \\
        4233486 &    Current non-smoker but history unknown &         5 &         unknown \\
       44814650 &                                         No information &         5 &         unknown \\
    \bottomrule
    \label{tab:smoking_encoding}
    \end{tabular}
\end{table}
\begin{table}[h!]
    \caption[Laboratory Measurements]{\textbf{Lab Measurements.} We included the following key lab measurements for risk assessment.}
    \vspace{0.4cm}
    \centering
    \fontsize{8pt}{8pt}\selectfont
    \begin{tabular}{p{3.9in}p{0.5in}}
        \toprule
                Lab Test Name &  concept\_id  \\
        \midrule
                                                 MCHC [Mass/volume] by Automated count &     3009744 \\
                                                      Chloride [Moles/volume] in Blood &     3018572 \\
                                              Hemoglobin A1c/Hemoglobin.total in Blood &     3004410 \\
                                      Bilirubin.total [Mass/volume] in Serum or Plasma &     3024128 \\
             Aspartate aminotransferase [Enzymatic activity/volume] in Serum or Plasma &     3013721 \\
                               Carbon dioxide, total [Moles/volume] in Serum or Plasma &     3015632 \\
                                                     Hemoglobin [Mass/volume] in Blood &     3000963 \\
                   Alkaline phosphatase [Enzymatic activity/volume] in Serum or Plasma &     3035995 \\
                             Erythrocyte distribution width [Ratio] by Automated count &     3019897 \\
                                           Potassium [Moles/volume] in Serum or Plasma &     3023103 \\
                                   C reactive protein [Mass/volume] in Serum or Plasma &     3020460 \\
                                                  Bicarbonate [Moles/volume] in Plasma &     3015473 \\
                                                 Sodium [Moles/volume] in Venous blood &     3041473 \\
                                   Cholesterol in LDL [Mass/volume] in Serum or Plasma &     3028437 \\
                                   Cholesterol in HDL [Mass/volume] in Serum or Plasma &     3007070 \\
                                               MCV [Entitic volume] by Automated count &     3023599 \\
                                                        Glucose [Mass/volume] in Blood &     3000483 \\
                                                  Urea nitrogen [Mass/volume] in Blood &     3004295 \\
                                        Platelet mean volume [Entitic volume] in Blood &     3001123 \\
                                                        Sodium [Moles/volume] in Blood &     3000285 \\
                                            Chloride [Moles/volume] in Serum or Plasma &     3014576 \\
                                               Sodium [Moles/volume] in Arterial blood &     3043706 \\
                                              Glucose [Mass/volume] in Serum or Plasma &     3004501 \\
                                      Platelets [\#/volume] in Blood by Automated count &     3024929 \\
                           Albumin [Mass/volume] in Serum or Plasma by Electrophoresis &     3028286 \\
                                          Cholesterol [Mass/volume] in Serum or Plasma &     3027114 \\
                                                                 Prothrombin time (PT) &     3034426 \\
                                      INR in Platelet poor plasma by Coagulation assay &     3022217 \\
                                                     Creatinine [Mass/volume] in Blood &     3051825 \\
                                                 MCH [Entitic mass] by Automated count &     3012030 \\
                                         Triglyceride [Mass/volume] in Serum or Plasma &     3022192 \\
                                        Urea nitrogen [Mass/volume] in Serum or Plasma &     3013682 \\
                                          Bicarbonate [Moles/volume] in Arterial blood &     3008152 \\
                                     aPTT in Platelet poor plasma by Coagulation assay &     3018677 \\
        C reactive protein [Mass/volume] in Serum or Plasma by High sensitivity method &     3010156 \\
                 Fibrinogen [Mass/volume] in Platelet poor plasma by Coagulation assay &     3016407 \\
                                   Erythrocytes [\#/volume] in Blood by Automated count &     3020416 \\
                                             Chloride [Moles/volume] in Arterial blood &     3031248 \\
                                            Bicarbonate [Moles/volume] in Venous blood &     3027273 \\
                                           Creatinine [Mass/volume] in Serum or Plasma &     3016723 \\
                                              Albumin [Mass/volume] in Serum or Plasma &     3024561 \\
                              Hematocrit [Volume Fraction] of Blood by Automated count &     3023314 \\
                                     Leukocytes [\#/volume] in Blood by Automated count &     3000905 \\
                                              Calcium [Mass/volume] in Serum or Plasma &     3006906 \\
               Alanine aminotransferase [Enzymatic activity/volume] in Serum or Plasma &     3006923 \\
                                               Chloride [Moles/volume] in Venous blood &     3035285 \\
                                                 Hematocrit [Volume Fraction] of Blood &     3009542 \\
                                              Sodium [Moles/volume] in Serum or Plasma &     3019550 \\
                                              Protein [Mass/volume] in Serum or Plasma &     3020630 \\
        \bottomrule
    \end{tabular}
    \label{tab:lab_tests}
    \end{table}

\begin{table}[h!]
    \caption[Clipping Ranges for Labs and Vitals]{\textbf{Clipping Ranges for Labs and Vitals.} We clip a subset of labs and vitals to clinically observable values to mitigate effects of possible data entry issues.}
    \vspace{0.4cm}
    \centering
    \fontsize{8pt}{8pt}\selectfont
    \begin{tabular}{
    p{3.2in}p{0.5in}
    p{0.3in}p{0.3in}
    }
        \toprule
                Measurement Name &  concept\_id  & low & high\\
        \midrule
Alanine aminotransferase [Enzymatic activity/volume] in Serum or Plasma & 3006923 & 1.0 & 10000 \\
Albumin [Mass/volume] in Serum or Plasma & 3024561 & 1.0 & 20 \\
Albumin [Mass/volume] in Serum or Plasma by Electrophoresis & 3028286 & 1.0 & 20 \\
Alkaline phosphatase [Enzymatic activity/volume] in Serum or Plasma & 3035995 & 5.0 & 10000 \\
aPTT in Platelet poor plasma by Coagulation assay & 3018677 & 10.0 & 180 \\
Aspartate aminotransferase [Enzymatic activity/volume] in Serum or Plasma & 3013721 & 1.0 & 10000 \\
Bicarbonate [Moles/volume] in Arterial blood & 3008152 & 2.0 & 100 \\
Bicarbonate [Moles/volume] in Plasma & 3015473 & 2.0 & 100 \\
Bicarbonate [Moles/volume] in Venous blood & 3027273 & 2.0 & 100 \\
Body temperature & 3020891 & 75.0 & 110 \\
C reactive protein [Mass/volume] in Serum or Plasma & 3020460 & 0.0 & 300 \\
C reactive protein [Mass/volume] in Serum or Plasma by High sensitivity method & 3010156 & 0.0 & 300 \\
Calcium [Mass/volume] in Serum or Plasma & 3006906 & 4.0 & 20 \\
Carbon dioxide, total [Moles/volume] in Serum or Plasma & 3015632 & 4.0 & 130 \\
Chloride [Moles/volume] in Arterial blood & 3031248 & 85.0 & 120 \\
Chloride [Moles/volume] in Blood & 3018572 & 85.0 & 120 \\
Chloride [Moles/volume] in Serum or Plasma & 3014576 & 85.0 & 120 \\
Chloride [Moles/volume] in Venous blood & 3035285 & 85.0 & 120 \\
Cholesterol [Mass/volume] in Serum or Plasma & 3027114 & 50.0 & 500 \\
Cholesterol in HDL [Mass/volume] in Serum or Plasma & 3007070 & 0.0 & 150 \\
Cholesterol in LDL [Mass/volume] in Serum or Plasma & 3028437 & 0.0 & 400 \\
Creatinine [Mass/volume] in Blood & 3051825 & 0.1 & 15 \\
Creatinine [Mass/volume] in Serum or Plasma & 3016723 & 0.1 & 15 \\
Diastolic blood pressure & 3012888 & 20.0 & 180 \\
Erythrocytes [\#/volume] in Blood by Automated count & 3020416 & 1.0 & 8 \\
Fibrinogen [Mass/volume] in Platelet poor plasma by Coagulation assay & 3016407 & 10.0 & 1000 \\
Glucose [Mass/volume] in Blood & 3000483 & 10.0 & 1500 \\
Glucose [Mass/volume] in Serum or Plasma & 3004501 & 10.0 & 1500 \\
Heart rate & 3027018 & 25.0 & 250 \\
Hematocrit [Volume Fraction] of Blood & 3009542 & 15.0 & 60 \\
Hematocrit [Volume Fraction] of Blood by Automated count & 3023314 & 15.0 & 60 \\
Hemoglobin [Mass/volume] in Blood & 3000963 & 2.5 & 19 \\
Hemoglobin A1c/Hemoglobin.total in Blood & 3004410 & 2.0 & 25 \\
INR in Platelet poor plasma by Coagulation assay & 3022217 & 0.1 & 15 \\
Platelets [\#/volume] in Blood by Automated count & 3024929 & 0.0 & 2000 \\
Potassium [Moles/volume] in Serum or Plasma & 3023103 & 2.5 & 7 \\
Protein [Mass/volume] in Serum or Plasma & 3020630 & 2.0 & 10 \\
Prothrombin time (PT) & 3034426 & 5.0 & 50 \\
Sodium [Moles/volume] in Serum or Plasma & 3019550 & 100.0 & 180 \\
Respiratory rate & 3024171 & 5.0 & 100 \\
Sodium [Moles/volume] in Arterial blood & 3043706 & 100.0 & 180 \\
Sodium [Moles/volume] in Blood & 3000285 & 100.0 & 180 \\
Sodium [Moles/volume] in Venous blood & 3041473 & 100.0 & 180 \\
Systolic blood pressure & 3004249 & 40.0 & 300 \\
Triglyceride [Mass/volume] in Serum or Plasma & 3022192 & 15.0 & 1500 \\
Urea nitrogen [Mass/volume] in Blood & 3004295 & 2.0 & 130 \\
Urea nitrogen [Mass/volume] in Serum or Plasma & 3013682 & 2.0 & 130 \\
Leukocytes [\#/volume] in Blood by Automated count & 3000905 & 0.0 & 500 \\
Platelet mean volume [Entitic volume] in Blood & 3001123 & 0.0 & 16 \\
MCHC [Mass/volume] by Automated count & 3009744 & 0.0 & 45 \\
MCH [Entitic mass] by Automated count & 3012030 & 10.0 & 50 \\
Erythrocyte distribution width [Ratio] by Automated count & 3019897 & 0.0 & 40 \\
MCV [Entitic volume] by Automated count & 3023599 & 50.0 & 140 \\
Bilirubin.total [Mass/volume] in Serum or Plasma & 3024128 & 0.0 & 50 \\
Age &  & 0.0 & 120 \\
\bottomrule
    \end{tabular}
    \label{tab:clipping_ranges}
    \end{table}
    
\begin{table}[h!]
    \caption[Vital Signs]{\textbf{Vital Signs.} We included the following key vital signs for risk assessment.}
    \vspace{0.4cm}
    \centering

\begin{tabular}{lr}
    \toprule
                                        Vital Sign &  concept\_id \\
    \midrule
                              Diastolic blood pressure &     3012888 \\
                                      Respiratory rate &     3024171 \\
                                            Heart rate &     3027018 \\
                               Systolic blood pressure &     3004249 \\
                                      Body temperature &     3020891 \\
    \bottomrule
    \end{tabular}
    \label{tab:vital_signs}
\end{table}

\begin{table}[h!]
    \caption[Conditions]{\textbf{Conditions.} We included 669 conditions for risk assessment.
    This table includes the top 25 occurring conditions at NYULH. Both NYULH and CUIMC use the same total set of conditions.}
    \vspace{0.4cm}
    \centering

\begin{tabular}{lr}
\toprule
                                      Condition Name &  concept\_id \\
\midrule
                            Essential hypertension &      320128 \\
                                    Hyperlipidemia &      432867 \\
                              Vitamin D deficiency &      436070 \\
                                           Dyspnea &      312437 \\
                                Preoperative state &     4216244 \\
                                             Cough &      254761 \\
                                        Chest pain &       77670 \\
                         Idiopathic osteoarthritis &     4035439 \\
Gastroesophageal reflux disease without esophag... &     4144111 \\
                                           Obesity &      433736 \\
                  Inconclusive mammography finding &    37108814 \\
                        Electrocardiogram abnormal &      320536 \\
                               Postoperative state &      438485 \\
                                      Chronic pain &      436096 \\
                                           Fatigue &     4223659 \\
                         Pure hypercholesterolemia &      437827 \\
                                     Low back pain &      194133 \\
                              Mixed hyperlipidemia &      438720 \\
                                    Abdominal pain &      200219 \\
                           Dizziness and giddiness &      433316 \\
                                  Anxiety disorder &      442077 \\
                                    Hypothyroidism &      140673 \\
                                            Anemia &      439777 \\
                      Postprocedural state finding &      444239 \\
                          Blood chemistry abnormal &      436230 \\
\bottomrule
    \end{tabular}
    \label{tab:conditions_list}
\end{table}

\begin{table}[h!]
    \caption[Medications]
    {\textbf{Medications (brands).} We include 452 drug ingredients and 2507 drug brands for risk assessment. This table lists the 11 most frequent drug brands at NYULH, each with a distinct ingredient. Both NYULH and CUIMC use the same total set of medications.}
    \vspace{0.4cm}
    \centering
\begin{tabular}{lr}
\toprule
          Medication name &  concept\_id \\
\midrule
           Acetaminophen 325 MG Oral Tablet [Tylenol] &      19041324 \\
           Ibuprofen 600 MG Oral Tablet [Ibu] &     19033921 \\
         NDA020983 200 ACTUAT albuterol 0.09 MG/ACTUAT Metered Dose Inhaler [Ventolin] &      40163900 \\
	Esomeprazole 40 MG Delayed Release Oral Capsule [Nexium] &    19123106 \\
    Atorvastatin 10 MG Oral Tablet [Lipitor] &      1545998 \\
    Mometasone furoate 0.05 MG/ACTUAT Metered Dose Nasal Spray [Nasonex] &    36250102 \\
    Tamsulosin hydrochloride 0.4 MG Oral Capsule [Flomax] &    40166541 \\
    Rosuvastatin calcium 10 MG Oral Tablet [Crestor] &     1000560 \\
    Docusate sodium 100 MG Oral Capsule [Colace] &     42708658 \\
    Cetirizine hydrochloride 10 MG Oral Tablet [Zyrtec] &     40228216 \\
    Levothyroxine sodium 0.137 MG Oral Tablet [Synthroid] &      40175034 \\
\bottomrule
    \end{tabular}
    \label{tab:drugs_list}
\end{table}

\clearpage 
\newpage 

\section{Critical Appraisal of AI models in cardiovascular disease}

\begin{enumerate}
    \item Is artificial intelligence needed to solve the targeted medical problem?
    \textbf{The AI prediction replaces the prediction from existing risk scores. See \cref{sec:intro}.}

    \item How does the artificial intelligence prediction model fit in the existing clinical workflow?

    \textbf{It replaces the existing risk scores in the clinical workflow to produce a risk estimate for CHD. See \cref{sec:intro}.}

    \item Are the data for prediction model development and testing representative for the targeted patient population and intended use?

    \textbf{Yes, point of study is to build a cardiovascular risk score for use in broad hospital cohorts. We test the model on held out data 
    at the hospital of training, as well as study the model's performance on data from an external 
    hospital, adding confidence about model performance in and beyond the target population.}

    \item  Is the (time)point of prediction clear and aligned with the feature measurements?

    \textbf{Yes, survival approach with risk assessed at multiple points in time. More specifically, predictions are made at the level of bins of a few months (defined carefully in the main text).}

    \item Is the outcome variable labelling procedure reliable, replicable, and independent?

    \textbf{Yes, we used OMOP and a replicable, rule-based phenotype. See \cref{sec:methods}.}

    \item Was the sample size sufficient for artificial intelligence prediction model development and testing?

    \textbf{Yes. At each institution, we use more than 1 million patients for training (leading to over 18 million individual time points at CUIMC and over 30 million at NYULH) and 5\% of patients at each site for testing (one random visit per patient).}    

    \item  Is optimism of predictive performance of the artificial intelligence prediction model avoided?

    \textbf{Yes, we evaluate on held-out test set at the hospital of training, as well as a test set at second hospital. At this scale of data, cross validation is not needed. We also report confidence intervals built from bootstrap estimates.}    

    \item Was the artificial intelligence model’s performance evaluated beyond simple classification statistics?

    \textbf{Yes, we evaluate on calibration and inverse-weighted metrics. We account for competing risks in the model building and evaluation, which helps the model performance line up more closely with the task that it should solve at time of deployment.}    

    \item Were the relevant reporting guidelines for artificial intelligence prediction model studies followed?

    \textbf{Yes, we used the Tripod guidelines. See answers to Tripod guidelines below.}  

    \item Is algorithmic (un)fairness considered and appropriately addressed?

    \textbf{Yes, we look at subpopulation performance, transportability, and calibration. We provided discussion of trade-offs between the proposed model and existing scores with respect to specific subpopulations.}    

    \item Is the developed artificial intelligence prediction model open for further testing, critical appraisal, updating, and use in daily practice?

    \textbf{No. We do not release models as part of the submission.}    

    \item Are presented relations between individual features and the outcome not over-interpreted?

    \textbf{We do not interpret the correlations that the model learns. We only report objective performance metrics resulting from different choices of features and model training.}
    
\end{enumerate}

\section{Tripod guidelines}

\begin{enumerate}
    \item \textbf{TITLE}
    \begin{enumerate}
        \item Identify the study as developing and/or validating a multivariable prediction model, the target population, and the outcome to be predicted.
        \textbf{Title includes risk model, CHD population.}
    \end{enumerate}
    \item \textbf{ABSTRACT}
    \begin{enumerate}
        \item Provide a summary of objectives, study design, setting, participants, sample size, predictors, outcome, statistical analysis, results, and conclusions.
        \textbf{Summary was provided.}
    \end{enumerate}    
    \item \textbf{INTRODUCTION}
    \begin{enumerate}
        \item Explain the medical context (including whether diagnostic or prognostic) and rationale for developing or validating the multivariable prediction model, including references to existing models.
        \textbf{Prognostic model, which is clear from the long-term risk assessment task; see also \citep{goff20142013}}
        \item Specify the objectives, including whether the study describes the development or validation of the model or both. 
        \textbf{Clear from title and contents, development and internal/external validation of a model.}
    \end{enumerate}
    \item \textbf{METHODS}
    \begin{enumerate}
        \item Describe the study design or source of data (e.g., randomized trial, cohort, or registry data), separately for the development and validation data sets, if applicable.
        \textbf{Cohort study described in \cref{sec:methods}.}
        \item Specify the key study dates, including start of accrual; end of accrual; and, if applicable, end of follow-up.  
        \textbf{Our study used retrospective data from a production EHR system, so there was no specific start date. The end date was December 2024.}
        \item Specify key elements of the study setting (e.g., primary care, secondary care, general population) including number and location of centres.
        \textbf{We take patients from all care settings; see \cref{sec:methods}.}
        \item Describe eligibility criteria for participants.
        \textbf{Clear from the methods.}
        \item Give details of treatments received, if relevant.
        \textbf{Not applicable.} 
        \item Clearly define the outcome that is predicted by the prediction model, including how and when assessed. 
        \textbf{Clear from methods.}
        \item Report any actions to blind assessment of the outcome to be predicted.
        \textbf{Not applicable.}        
        \item Clearly define all predictors used in developing or validating the multivariable prediction model, including how and when they were measured.
        \textbf{We defined all the predictors used. We list some of the instantiations of the predictors in \cref{tab:conditions_list}, \cref{tab:drugs_list}, and \cref{tab:smoking_encoding}.}
        \item Report any actions to blind assessment of predictors for the outcome and other predictors. 
		\textbf{Each predictor (input) was included if it met a threshold of counts in the entire cohort across the two populations, without regard to the outcome or other predictors.}        
        \item Explain how the study size was arrived at.
        \textbf{Clear from methods.}        
        \item Describe how missing data were handled (e.g., complete-case analysis, single imputation, multiple imputation) with details of any imputation.
        \textbf{Clear from methods.}                
        \item Describe how predictors were handled in the analyses. 
        \textbf{Clear from methods.}                        
        \item Specify type of model, all model-building procedures (including any predictor selection), and method for
        internal validation.
        \textbf{Clear from methods.}                       
        \item Specify all measures used to assess model performance and, if relevant, to compare multiple models.
        \textbf{Clear from methods and appendix which has all the relevant metrics listed.}        
        \item Provide details on how risk groups were created, if done. 
        \textbf{Not applicable.}
    \end{enumerate}
    \item \textbf{RESULTS}
    \begin{enumerate}
        \item Describe the flow of participants through the study, including the number of participants with and without the outcome and, if applicable, a summary of the follow-up time. A diagram may be helpful.
        \textbf{Our study is retrospective and we take all patients in the two EHR systems that fit the cohort definition in \cref{sec:methods_data_cohort}.}
        \item Describe the characteristics of the participants (basic demographics, clinical features, available predictors), including the number of participants with missing data for predictors and outcome. 
        \textbf{Described in \cref{tab:hardchd_patient,tab:hardchd_dataset,tab:totalcvd_patient,tab:totalcvd_dataset}.}
        \item Specify the number of participants and outcome events in each analysis.
        \textbf{We report cohort sizes, train/validation/test split fractions, and outcome prevalence in our cohort tables} (\Cref{tab:hardchd_patient,tab:hardchd_dataset,tab:totalcvd_patient,tab:totalcvd_dataset}).
        \item If done, report the un-adjusted association between each candidate predictor and outcome.
        \textbf{Difficult to do for deep models.}
        \item Present the full prediction model to allow predictions for individuals (i.e., all regression coefficients, and model intercept or baseline survival at a given time point).
        \textbf{This is not straightforward to do and is an active research question for deep transformer-based models.}
        \item Explain how to use the prediction model.
        \textbf{This is clear from the intro/discussion.}   
        \item Report performance measures (with CIs) for the prediction model
        \textbf{We report the confidence intervals for the metrics we report.}
    \end{enumerate}
    \item \textbf{DISCUSSION}
    \begin{enumerate}
        \item Discuss any limitations of the study (such as nonrepresentative sample, few events per predictor, missing data).
        \textbf{Limitations are discussed in \Cref{sec:discussion}.}
        \item Give an overall interpretation of the results, considering objectives, limitations, and
results from similar studies, and other relevant evidence.
        \textbf{Discussion accomplishes this.}
        \item Discuss the potential clinical use of the model and implications for future research
        \textbf{Discussion accomplishes this.}        
    \end{enumerate}
    \item \textbf{OTHER INFO}
    \begin{enumerate}
        \item Provide information about the availability of supplementary resources, such as study protocol, Web calculator, and data sets.
        \textbf{Not Applicable.}
        \item Give the source of funding and the role of the funders for the present study. 
        \textbf{Yes.}
    \end{enumerate}
\end{enumerate}

\section{Training details and Evaluation Metrics \label{appsec:train-and-metrics}}

\subsection{Training details}
With $x_i$ as features, $t_i$ as the possible time-to-event or
time-to-death, and $c_i$ as the possibly observed censoring time, 
we define $u_i=\min(t_i,c_i)$ as the observed time and $\delta_i$ as an indicator that is $1$ if $u_i=t_i$ and $0$ if $u_i=c_i$. 
We let $J_i$ be an indicator of CHD or death.
We use the convention that $J_i=0$ means censoring (in which case $\delta_i=0$ and $u_i=c_i)$, $J_i=1$ means CHD (in which case $\delta_i=1$ and $u_i=t_i$), and $J_i=2$ means non-CHD death (in which case also $\delta_i=1$ and $u_i=t_i$).
The observed survival data is then $\{x_i, u_i, \delta_i, J_i\}_{i=1}^{N}$.

The statistical object of interest is $p(t, J \mid x)$, the conditional probability mass function of the time to event $J$ given the input features.
We estimate $p(t, J \mid x)$ by minimizing a loss built from the survival likelihood; \cref{appsec:equal_learning} gives the loss.
Under conditionally independent censoring  ($t_i$ independent of $c_i$ given $x_i$) and noninformative censoring (the censoring distribution is free of event parameters $\theta$), the likelihood for model $p_\theta$ is
\cite{andersen2012statistical}:
\begin{align}
    L(\theta) = \prod_{i=1}^{N} p_\theta(T=u_i, J = J_i \mid x_i)^{\delta_i} S_\theta(u_i \mid x_i)^{(1- \delta_i)},
    \label{eq:survival_likelihood}
\end{align}
where the overall survival distribution function $S_\theta$ is defined as follows
\[S_\theta(t \mid x_i) = 1 - p_\theta(T \leq t \mid x_i) = 1 - \sum_j p_\theta(T \leq t, J=j \mid x_i )\] 
and is acquired by summing the probability mass model $p_\theta$.

\subsection{Equal learning for survival}\label{appsec:equal_learning}

\Codet{} is not fit by maximizing \cref{eq:survival_likelihood} alone.
Maximizing that likelihood over a categorical model amounts to minimizing a cross-entropy loss, and flexible models trained with cross-entropy are biased towards maximizing the margin between the correct category and every other one.
A model can drive the loss on some samples to zero early in training by growing those margins; once it does, those samples contribute little gradient signal, so the remaining samples are fit late in training and are more susceptible to overfitting noise.
This failure mode is called \emph{unequal learning}~\citep{yang2025learning}, and it is countered by adding a term that penalizes large margins: because the two terms compete, the model must settle at a bounded, positive margin rather than race towards a maximum-margin solution, and samples are learned at more equal rates.
Enforcing uniform margins is also known to prevent shortcut learning~\citep{puli2023blame}.

We adapt the E1 loss~\citep{yang2025learning} to survival analysis.
\Codet{} parameterizes $p_\theta(t, J \mid x)$ as a categorical distribution over $V$ categories, one for each pair of a binned time-to-event and an event type.
Let $f_{i,c}$ denote the logit that \codet{} assigns to category $c$ for patient $i$.
For an uncensored patient ($\delta_i = 1$), the observed pair $(u_i, J_i)$ identifies a single correct category $k_i$, so the E1 penalty applies directly:
\begin{align}
    \Omega(\theta, x_i) = \log\left(1 + \frac{1}{V-1}\sum_{c \neq k_i} \left(f_{i,k_i} - f_{i,c}\right)^2\right).
    \label{eq:e1_penalty}
\end{align}
For a censored patient ($\delta_i = 0$) there is no single correct category: the likelihood contribution $S_\theta(u_i \mid x_i)$ aggregates probability mass over every bin after $u_i$.
The margin that E1 regularizes is therefore undefined for these patients, and we leave their contribution to the loss unchanged.
\Codet{} is fit by minimizing
\begin{align}
    -\log L(\theta) + \lambda \sum_{i \,:\, \delta_i = 1} \Omega(\theta, x_i),
    \label{eq:equal_learning_objective}
\end{align}
where $L(\theta)$ is the survival likelihood in \cref{eq:survival_likelihood} and $\lambda$ controls the strength of the penalty.
Setting $\lambda = 0$ recovers maximum likelihood estimation.

\subsection{Evaluation metrics}

\textit{Risk Scores.}
For several metrics, we define the risk score 
to be evaluated as the Cumulative Distribution Function (CDF) of the model, evaluated at a given horizon $\tau$,
to capture overall measure of the patient's risk of CHD. We denote this as:
\begin{align}
R_\theta(\tau, x_i)= p_\theta(J= 1, T \leq \tau \mid x_i)
\end{align}
The CDF on the right-hand side is computed using the survival model, which has explicitly been trained for the joint modeling of $T$ and $J$ (i.e., has been trained for competing risks).

\textit{Concordance.} 

To evaluate the discriminative ability of the model, concordance checks whether the predicted risk for two patients with CHD is ordered correctly with respect to their observed times of event (risk should be higher if the event is sooner). 
This ordering is known for all pairs $(i,j)$ where $u_i$ is uncensored and $u_j > u_i$.
Formally, concordance computed at horizon $\tau$ is computed as follows:
\begin{align}
     C_\tau = 
     \frac{\sum_{i=1}^{N} \sum_{j=1}^{N} \mathbf{1}(R_\theta(\tau, x_i)  >R_\theta(\tau, x_j) ) \mathbf{1}(u_i < u_j, J_i=1)}{
         \sum_{i=1}^{N} \sum_{j=1}^{N} \left[\mathbf{1}(u_i < u_j, J_i=1) \right] }
\end{align}
We compute concordance at $\tau$ set to 5 years and 10 years. 
We chose these horizons because they are key choices over which risk is often estimated for cardiovascular disease  \cite{lloyd2010cardiovascular}.

\textit{Concordance given time-to-event is above 1 year}
\newcommand{\E}{\mathbb{E}}
Formally, the quantity to estimate is the concordance after restricting the left time-to-event to be above 12 months: with $T_1, X_1$ being identically distributed to $T_2, X_2$,
\[p(r(X_1) > r(X_2) \mid T_1 < T_2, T_1 > 12)\]
We first express this quantity as a ratio of two terms that will be estimated separately with the IPCW trick:
\begin{align}
    p(r(X_1) > r(X_2) \mid T_1 < T_2, T_1 > 12)  & = \frac{p(r(X_1) > r(X_2), T_1 < T_2, T_1 > 12)}{p(T_1 < T_2, T_1 > 12)}
\\
    & = \frac{\E_{X_1, T_1}\E_{X_2, T_2}1[r(X_1) > r(X_2)] 1[T_1 < T_2] 1[T_1 > 12]}{\E_{X_1, T_1}\E_{X_2, T_2}1[T_1 < T_2]1[T_1 > 12]}
 \end{align}
Let's focus on the numerator, as the denominator will follow the same computation but with one less indicator function.
Assuming that censoring is independent, and defining $U_i = \min(T_i, C_i)$ and $\Delta_i = 1[T_i < C_i]$,
\begin{align}
    & \E_{X_1, T_1}\E_{X_2, T_2}1[r(X_1) > r(X_2)] 1[T_1 < T_2] 1[T_1 > 12]  
\\ & = 
    \E_{X_1}\E_{X_2}1[r(X_1) > r(X_2)] \E_{T_1 \mid X_1}\E_{T_2\mid  X_2}1[T_1 < T_2] 1[T_1 > 12]
\\
    & = 
    \E_{X_1}\E_{X_2}1[r(X_1) > r(X_2)] \E_{T_1 \mid X_1}\E_{T_2\mid  X_2} \left( 1[T_1 < T_2] 1[T_1 > 12] \frac{G(C_1 > T_1 \mid X_1) G(C_2 > T_1 \mid X_2)}{G(C_1 > T_1 \mid X_1) G(C_2 > T_1 \mid X_2)} \right)
\\
    & = 
    \E_{X_1, C_1}\E_{X_2, C_2}1[r(X_1) > r(X_2)] \E_{T_1 \mid X_1}\E_{T_2\mid  X_2} \left( 1[T_1 < T_2] 1[T_1 > 12] \frac{1[C_1 > T_1] 1[C_2 > T_1]}{G(C_1 > T_1 \mid X_1) G(C_2 > T_1 \mid X_2)} \right)
\\
    & = 
    \E_{X_1, C_1}\E_{X_2, C_2}1[r(X_1) > r(X_2)] \E_{T_1 \mid X_1}\E_{T_2\mid  X_2}  \frac{\Delta_1 1[T_1 > 12] \left(1[T_1 < T_2] 1[C_2 > T_1]\right)}{G(C_1 > T_1 \mid X_1)G(C_2 > T_1 \mid X_2)}
\\
    & = 
    \E_{X_1, C_1}\E_{X_2, C_2}1[r(X_1) > r(X_2)] \E_{T_1 \mid X_1}\E_{T_2\mid  X_2}  \frac{\Delta_1 1[T_1 > 12] 1[T_1 < U_2]}{G(C_1 > T_1 \mid X_1)G(C_2 > T_1 \mid X_2)}
\\
 & \qquad \qquad \text{here, we used that $1[C_2 > T_1] 1[T_1 < T_2] \Leftrightarrow 1[T_1 < U_2]$}
\\
 & =
    \E_{X_1, C_1}\E_{X_2, C_2}1[r(X_1) > r(X_2)] \E_{T_1 \mid X_1}\E_{T_2\mid  X_2}  \frac{\Delta_1 1[U_1 > 12]1[U_1 < U_2]}{G(C_1 > U_1 \mid X_1)G(C_2 > U_1 \mid X_2)}
\\
 & \qquad \qquad \text{here, we used that $\Delta_1 h(T_1, \cdots) = \Delta_1 h(U_1, \cdots)$ for any function $h$ with other arguments fixed.}
\\
 & =
    \E_{X_1, U_1, \Delta_1}\E_{X_2, U_2, \Delta_2}1[r(X_1) > r(X_2)] \frac{\Delta_1 1[U_1 > 12]1[U_1 < U_2]}{G(C_1 > U_1 \mid X_1)G(C_2 > U_1 \mid X_2)},
\end{align}
where the last step absorbs the conditionals $T_1\mid X_1$ and $T_2 \mid X_2$ into the outer expectation, and then uses the law of the unconscious statistician to replace expectations over $T, C$ with expectations over $U, \Delta$.

The exact same trick can be done for the denominator in the term above, which does the same computation as we just did but without the $1[r(X_1) > r(X_2)]$ term.

\textit{Brier Score.} For one measure of calibration, we compute the inverse-weighted Brier score \citep{gerds2006consistent}.
This metric checks the overall fit of
CDF $F_\theta$, which assesses calibration.
To compute the reweighted Brier Score, adjusted for competing events, 
we follow the computation described in 
section 6.3.1 of supplement 4 of
\citep{van2022validation}.
The primary event indicator is $\mathbf{1}(T \leq \tau, J=1)$
and let $G(\tau, x_i) := p(C > \tau \mid x_i)$ denote censoring probabilities.
An IPCW estimator is given by:

\begin{align}
BS_\tau
=
    \frac{1}{N}
    \sum_i     
    \Big(\mathbf{1}(u_i\leq \tau, J_i=1) - R_\theta(\tau, x_i)\Big)^2\left(\frac{\mathbf{1}(u_i \leq \tau, J_i\in \{1,2\})}{G(u_i, x_i)} + \frac{\mathbf{1}(u_i > \tau)}{G(\tau, x_i)}\right).
\end{align}

The IPCW reweighting technique \citep{robins1993information, gerds2006consistent, dong2020inverse, han2021inverse}, weights certain terms in the metric by censoring probabilities $G$.
The adjustment for both censoring and death is similar to the usual IPCW adjustment, except that both events and deaths that occur before $\tau$ are up-weighted (as opposed to just $J=1$), and  produces an unbiased estimator of the competing Brier Score under no censoring.

In practice, $G$ must be approximated by training time-to-censoring models; this mirrors the training of time-to-event models, but where now  the target time is the censoring time, which is censored by observed event times.
The censoring model uses all features.
To evaluate the CUIMC-trained risk score at the external site, NYULH, we also train a censoring model at NYULH; we use NYULH's censoring model to evaluate all models on NYULH's data, and vice versa for CUIMC.

\textit{Calibration Curve.} Calibration curves are commonly computed in binary classification tasks. This curve provides some understanding of how well the predicted risk corresponds to the true risk. The predicted risks are discretized into bins and within each bin, the frequency of data points which correspond to positive cases is computed. For each bin, this frequency should match the mean of the bin if the model is properly calibrated. In the case of survival analysis, we can use the CDF value evaluated at some $\tau$ as the risk of the event. Then, we can assign this risk to bins (predicted risk in $[0,.1], [.1,.2]$, etc...) and then count the number of uncensored data points in the bin where the event has happened before $\tau$. This count is reweighted for censoring and then divided by the total number of bin members. The following is an estimate of the risk inside the bin $B = [b_1, b_2]$ at time $\tau$.  
\newcommand{\ind}{\mathbf{1}}
\begin{align}
   CC_{\tau}  = \frac{\sum_{i}W(u_i,x_i)\ind[R_\theta(\tau, x_i)\in B ]\ind[u_i\leq \tau,J_i=1]}{\sum_{i}\ind[R_\theta(\tau, x_i)\in B]}
\end{align}
\begin{align}
    W(u,x) = \frac{1}{p(C \geq u\mid X = x)}.
\end{align}
Note that the weight does not appear in the denominator because the predicted risk is only a function of $X$ and model parameters, and the risk does not depend on $U$ or $\Delta$.

\section{Surrogate \codet{} model and feature selection\label{appsec:surrogate}}
We train a surrogate model to select informative conditions.
The surrogate is a \codet{} model that is trained to predict CHD from subsets of conditions.
The training procedure is the same as that of \codet{} in \cref{sec:methods_training}, but each condition feature for each datapoint has a $50\%$ chance of being removed~\citep{jethani2021have,puli2024explanations}.
Formally, letting $X$ be the full set of conditions in the datapoints, and $S$ being a random subset to predict from, we model
\[p(\text{time to CHD} \mid \text{demographics}, \text{smoking indicators}, \{x_i\}_{x_i\in X, i\in S}).\]
This is a standard method used to produce, for example, the EVAL-X model~\citep{jethani2021have}.
Once the surrogate model is trained, we perform greedy selection over features on the training data.
Starting from an empty set, we grow it by adding the one condition that maximally improves concordance when included, and we repeat this until $20$ conditions are selected.
We then re-rank the selected features on the test data to mitigate the sensitivity of the interpretation to double dipping during training and selection.
We report the smallest top-ranked subset whose concordance matches that of the surrogate given all conditions, \todaychange{to the nearest percentage point}, which results in $11$ conditions being selected. \revfix{Because the final re-ranking and prefix cutoff are determined on the test data, the resulting subset concordance is an exploratory post-selection summary rather than an independent test evaluation.}

\section{Baselines \label{appsec:baselines}}

\paragraph{The PREVENT Score.}

This model uses similar features to the Framingham and Pooled Cohort Equations risk score, including cholesterol, blood pressure, smoking status, diabetes status, age and sex. 
The PREVENT score additionally includes estimated Glomerular Filtration Rate (eGFR) as a measurement of kidney function and the usage of anti-hypertensive and statin medication, but does not include race indicators.
We use the reported parameters from \cite{khan2024development} for the CHD-specific model to estimate 10-year risk for the main results and the Total CVD model to estimate 10-year risk for the results in \cref{appsec:totalcvd}.

\section{Model Optimization Details}  \label{appsec:model_opt} The models are trained using stochastic gradient descent with the AdamW optimizer and the following hyperparameters: (dropout rate: 0.1, weight decay: $10^{-2}$, embedding size: 64, equal-learning penalty $\lambda$: 0.1).
The learning rate is selected per model from $\{10^{-4}, 3\times 10^{-4}\}$.  The following bin boundaries in months are used for the categorical version of the model: [0, 1, 3, 6, 9, 12, 15, 18, 21, 24, 27, 30, 33, 36, 39, 42, 45, 48, 51, 54, 57, 60, 63, 66, 69, 72, 75, 78, 81, 84, 87, 90, 93, 96, 99, 102, 105, 108, 111, 114, 117, 120, 132, 144, 156, 168, 180, 192, 204, 216, 228, 240]. The bins are more granular up until the tenth year, but then we specify larger intervals for each bin beyond ten years. 
The per institution linear layer refit considered different weight decay values: $\{0, 10^{-4}, 10^{-3}, 10^{-2}\}$.

\end{appendices}
\end{document}